\documentclass[10pt,twocolumn,letterpaper]{article}

\usepackage[pagenumbers]{cvpr} %

\renewcommand{\paragraph}[1]{\vspace{.5em}\noindent\textbf{#1}}

\usepackage{xspace}
\newcommand{\method}{T3ssera\xspace}

\usepackage{colortbl}
\newcommand{\suppref}[1]{Sec.~\ref{#1}}
\newcommand{\maketitleappendix}{%
  \newpage
  \twocolumn[\centering\Large\textbf{\thetitle}\\\vspace{0.5em}Appendix\\\vspace{1.0em}]}

\definecolor{cvprblue}{rgb}{0.21,0.49,0.74}
\usepackage[pagebackref,breaklinks,colorlinks,allcolors=cvprblue]{hyperref}

\def\confName{CVPR}
\def\confYear{2027}

\title{\texorpdfstring{T3ssera\,\raisebox{-0.15em}{\includegraphics[height=1em]{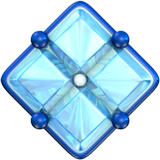}}}{T3ssera}: Generative Low-Poly Semantic Scene Reconstruction from Images}

\author{Atsuhiro Noguchi$^{1*}$\quad Yiming Liang$^{1*}$\quad Tianhan Xu$^{1*}$\quad Yuta Kikuchi$^{1}$\\
Masahiro Ishiyama$^{1}$\quad Shintaro Takagi$^{2}$\quad Hitoshi Murai$^{2}$\quad Eiichi Matsumoto$^{1}$\\
$^{1}$Preferred Networks, Inc.\quad $^{2}$The University of Tokyo
}

\begin{document}
\twocolumn[{%
\renewcommand\twocolumn[1][]{#1}%
\maketitle
\begin{center}
  \includegraphics[width=\textwidth]{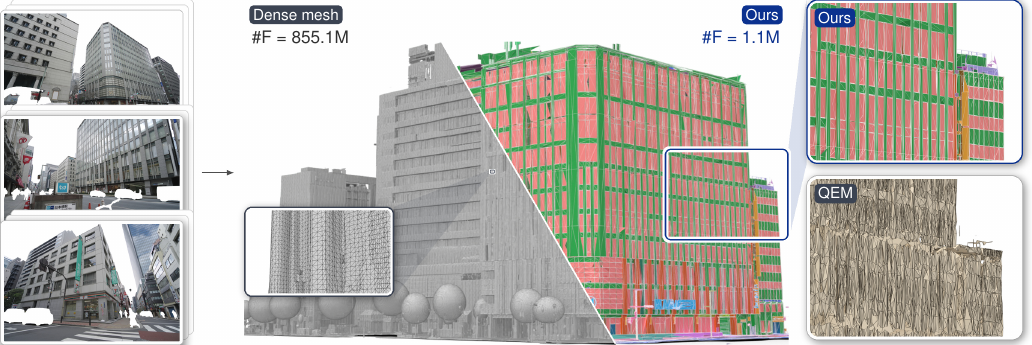}
  \captionof{figure}{\textbf{A low-poly mesh of a whole city block, generated directly from images.} Left: input photos (sky, people and cars masked). Middle: the city block as a dense mesh reconstructed from the images by generative scene reconstruction~\cite{noguchi2026t3lescope} (lower left, with a close-up of its triangles) and as ours (upper right). Right: close-ups of the boxed region, ours and the dense mesh simplified with QEM to the same face count (cell by cell). Our mesh is colored by the predicted class of each face.}
  \label{fig:teaser}
\end{center}

}]
{\renewcommand{\thefootnote}{\fnsymbol{footnote}}\footnotetext[1]{Equal contribution.}}
\begin{abstract}
We aim to reconstruct scene-scale low-poly meshes with semantics from posed multi-view images.
Existing low-poly mesh generators take a point cloud or a single image of an object, and extending them to multi-view scenes requires multi-stage pipelines or slow mesh extraction.
Labeling the generated meshes with existing 2D or 3D segmentation methods can accumulate errors, since the labels may not follow the low-poly faces.
We propose \method, which directly generates the vertices and edges of a low-poly mesh and the semantics of its faces from images.
A variational autoencoder compresses a low-poly mesh into a latent on sparse voxels, and a flow matching model generates this latent from the images.
For scenes, the flow runs on overlapping cells with MultiDiffusion, and the decoder joins adjacent cells by sharing boundary vertices.
For segmentation, a second flow trained on low-poly meshes generates a semantic latent on the same voxels.
Its decoded features follow the low-poly faces and are text-aligned, so the faces can be segmented with any text query.
On Toys4K objects, \method reconstructs low-poly meshes with accuracy competitive with pipelines that simplify dense reconstructions and extracts the mesh an order of magnitude faster than field-based methods.
On indoor scenes from ScanNet++ and on city blocks, it reconstructs scene-scale low-poly meshes on par with or better than these pipelines, and outperforms existing methods in semantic segmentation.
Project page: {\color[RGB]{0,102,204}\url{https://pfnet-research.github.io/t3ssera/}}
\end{abstract}
    
\section{Introduction}
\label{sec:intro}

Reconstructing 3D meshes of real-world scenes from multi-view images has applications in augmented reality, physical simulation~\cite{biljecki2015applications}, and robot navigation. These applications favor low-poly meshes, since a mesh with few polygons allows efficient storage, real-time rendering, and fast collision detection. Many of them also require the semantics of the surfaces, such as the objects they belong to. Since the categories they need depend on the application, segmenting the surfaces from text queries is beneficial.

Image-based reconstruction recovers scene geometry by per-scene optimization~\cite{wang2021neus,huang20242dgs, kerbl20233dgs}, feed-forward prediction~\cite{wang2024dust3r,lin2026depth, wang2025vggt}, or generative models~\cite{xiang2026native,schmid2026genrecon,noguchi2026t3lescope,lee2026scaling}. However, these methods output dense geometry, such as point maps or iso-surfaces extracted on fine voxel grids~\cite{ju2002dual}, so a low-poly mesh requires a separate conversion. Mesh simplification such as QEM~\cite{garland1997surface} greedily collapses the edges with the smallest local error and cannot choose where to spend the vertices, so under aggressive reduction it flattens sharp edges and removes thin parts (\cref{fig:teaser}). Learned low-poly mesh generators~\cite{chen2025meshanything,weng2025scaling,lionar2025treemeshgpt,song2025silksong,zhao2026lato,li2026meshflow,long2026lato2,song2026meshbdf,li2026triflow} produce meshes of single objects with at most tens of thousands of faces~\cite{zhao2025deepmesh,hao2024meshtron}, whereas a scene-scale low-poly mesh can have more than one million vertices~\cite{noguchi2026t3lescope}. They also take a point cloud, a signed distance field, or a single image as input, and none of them takes multi-view images. For the semantics, 3D segmentation methods label dense point clouds~\cite{wu2024ptv3,wu2025sonata} or semantic fields fitted to the images~\cite{siddiqui2023panoptic}. To our knowledge, no method directly generates a scene-scale low-poly mesh from multi-view images and estimates the semantics of its faces.

Generative reconstruction of dense meshes already scales to scenes with MultiDiffusion~\cite{bartal2023multidiffusion,schmid2026genrecon,noguchi2026t3lescope}. These methods encode the surface with a VAE into a latent on sparse voxels and generate this latent from the images with flow matching. MultiDiffusion splits the voxels into overlapping cells and, at every flow step, averages the predictions of the cells where they overlap, so the cells join without seams.

We bring MultiDiffusion to low-poly meshes with \method, which generates a scene-scale low-poly mesh from posed multi-view images and predicts a semantic feature for each face. 
To apply MultiDiffusion, our low-poly VAE encodes the vertices and edges of a mesh into one compact latent on the same sparse voxels.
A single image-conditioned flow then generates both the vertices and the edges of the whole scene.
To scale to large scenes, the decoder predicts the vertices and edges from coarse to fine instead of checking every pair of vertices for an edge.
To decode a single mesh from the latent of the whole scene, the decoder also predicts stitch vertices where the mesh edges cross the boundaries between adjacent cells, and these vertices connect the vertices of the two cells. 
For the semantics, a semantic VAE encodes the text embeddings of the object names on the faces into a second latent on the same voxels, and a second image-conditioned flow generates this latent with MultiDiffusion.
The decoded features lie in the space of text embeddings, so the faces can be segmented from any text query (\cref{fig:seg-qual}).

On Toys4K objects~\cite{stojanov2021toys4k}, \method reconstructs low-poly meshes with accuracy competitive with two-stage pipelines that convert a dense reconstruction into a low-poly mesh. On ScanNet++ scenes~\cite{yeshwanth2023scannetpp} and city blocks with building information models (BIM)~\cite{noguchi2026t3lescope}, it reconstructs each scene as a single low-poly mesh with accuracy on par with or better than these pipelines. On both datasets, it also outperforms existing methods in semantic segmentation. Our contributions are as follows:
\begin{itemize}
\item To our knowledge, the first method that generates low-poly meshes with per-face semantics directly from posed multi-view images.
\item A vertex--edge VAE with a coarse-to-fine decoder of vertices and edges, together with stitch vertices on the cell faces that join separately decoded cells into a single mesh, enabling a single image-conditioned flow with MultiDiffusion to generate a scene-scale low-poly mesh.
\item A semantic VAE and flow on the same sparse voxels that generate a text-aligned feature for each face, enabling open-vocabulary segmentation with arbitrary text queries.
\item Experiments showing that \method scales from objects to indoor scenes and city blocks, with accuracy competitive with two-stage pipelines, an order of magnitude faster mesh extraction than field-based methods on objects, and better semantic segmentation than existing methods on scenes.
\end{itemize}

\section{Related Work}
\label{sec:related}
\begin{figure*}[t]
  \centering
  \includegraphics[width=\textwidth]{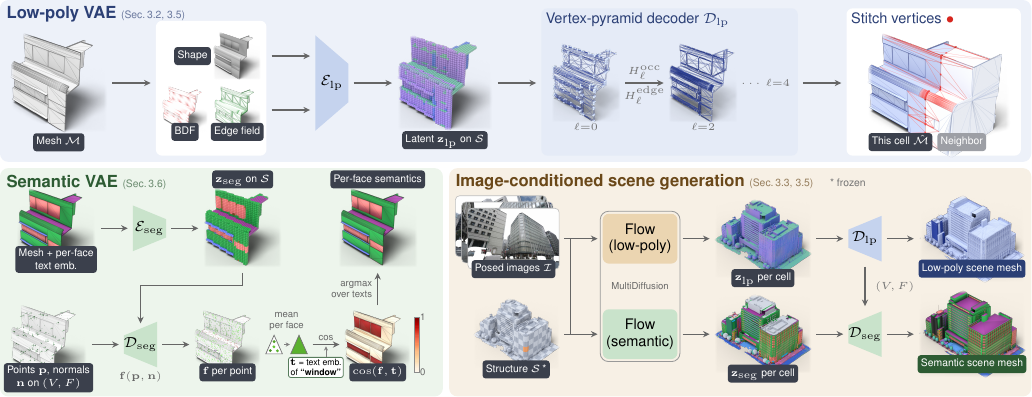}
  \caption{\textbf{Overview of \method.} Top: the low-poly VAE encodes the shape features, BDF, and edge field of a mesh into a latent $\mathbf{z}_{\mathrm{lp}}$ on the sparse structure $\mathcal{S}$, and $\mathcal{D}_{\mathrm{lp}}$ decodes the vertices and edges on a vertex pyramid, with stitch vertices joining adjacent cells. Bottom left: the semantic VAE encodes a text embedding per face into $\mathbf{z}_{\mathrm{seg}}$, and $\mathcal{D}_{\mathrm{seg}}$ maps points $\mathbf{p}$ with normals $\mathbf{n}$ on a mesh $(V,F)$ to features, averaged per face and matched to texts by cosine similarity. Bottom right: from posed images $\mathcal{I}$ and $\mathcal{S}$, two flows generate $\mathbf{z}_{\mathrm{lp}}$ and $\mathbf{z}_{\mathrm{seg}}$ on overlapping cells with MultiDiffusion, and the VAE decoders turn them into a low-poly mesh with per-face semantics.}
  \label{fig:overview}
\end{figure*}

\subsection{3D Scene Reconstruction}
\label{sec:related-recon}
Multi-view scene reconstruction has moved from per-scene optimization to learned priors.
Optimization-based methods fit a neural field or Gaussians to each scene~\cite{mildenhall2020nerf,wang2021neus,yu2022monosdf,kerbl20233dgs,huang20242dgs,guedon2025milo}.
Feed-forward methods instead predict the geometry in a single forward pass with priors learned from large 3D datasets~\cite{wang2024dust3r,wang2025vggt,keetha2026mapanything,lin2026depth,chen2024mvsplat,sun2021neuralrecon}.
Generative methods learn a distribution over 3D shapes by adapting object-level generative models~\cite{zhang20233dshape2vecset,xiang2025trellis,xiang2026native} to scenes~\cite{ren2024scube,schmid2026genrecon,zhang2026worldrecon,lee2026scaling,noguchi2026t3lescope}.
Many of these methods encode the scene with a VAE into a latent on sparse voxels.
To reconstruct large scenes, GenRecon~\cite{schmid2026genrecon} and T3lescope~\cite{noguchi2026t3lescope} split the voxels into overlapping cells and sample the latent with MultiDiffusion~\cite{bartal2023multidiffusion}, and T3lescope also proceeds from coarse to fine.
All of these methods output dense geometry, such as point maps or meshes extracted on fine voxel grids.
We instead generate low-poly meshes directly on the sparse voxels predicted by these generative methods.

\subsection{Low-Poly Mesh Generation}
\label{sec:related-mesh}
Autoregressive mesh generators produce low-poly meshes with artist-like topology as sequences of vertex and face tokens~\cite{nash2020polygen,siddiqui2024meshgpt, chen2025meshanythingv1}.
Subsequent work scales them to more faces~\cite{chen2025meshanything,tang2025edgerunner,weng2025scaling,lionar2025treemeshgpt,song2025silksong,hao2024meshtron} and improves their topology and speed~\cite{zhao2025deepmesh,kim2026fastmesh}.
PixARMesh~\cite{zhang2026pixarmesh} extends autoregressive generation to indoor scenes but produces a separate mesh for each object from a single image.
The sequence length still limits these generators to tens of thousands of faces~\cite{zhao2025deepmesh,hao2024meshtron}.
Most of them are conditioned on point clouds, often with normals, so their outputs depend on the quality of the input geometry (\cref{sec:exp-object}).
Flow-based methods do not serialize the mesh into tokens~\cite{he2025meshcraft,zhao2026lato,li2026meshflow,long2026lato2,song2026meshbdf,li2026triflow}, so the sequence length does not limit them.
In some of them, the flow matching model generates a field on the surface, and slow heuristics extract the vertices and the connectivity from this field.
MeshBDF~\cite{song2026meshbdf} flood-fills a barycentric field, and TriFlow~\cite{li2026triflow} segments a nearest-vertex field.
In the others, the flow generates the vertices and edges themselves.
LATO~\cite{zhao2026lato} and LATO.2~\cite{long2026lato2} generate the vertices and score all pairs of them for the edges, at a cost quadratic in the number of vertices, and LATO.2 generates the connectivity with a second flow conditioned only on the generated vertices and a coarse structure.
In concurrent work, MeshOctave~\cite{lin2026meshoctave} samples the vertices and their connectivity together with discrete diffusion, one level of a resolution hierarchy at a time from coarse to fine.
All of these methods take a point cloud, a signed distance field, or a single image as input, and all but PixARMesh are designed for object-scale shapes.
For buildings, abstraction methods recover low-poly LoD and BIM models from point clouds~\cite{nan2017polyfit,bauchet2020kinetic,huang2022city3d,sulzer2024concise,liu2024point2building,huang2025arcpro,hua2026buildanypoint}, dense meshes~\cite{verdie2015lod,gao2022lowpoly,he2025visualhull}, or images~\cite{xiao2009streetside,kelly2017bigsur,pantojarosero2022lod3,li2024monocularbuilding}.
They are specific to buildings and do not reconstruct the other objects of a scene, such as trees and vehicles.
We instead encode the vertices and edges in one latent on sparse voxels, decode them from coarse to fine, and generate this latent from multi-view images with MultiDiffusion.

\subsection{3D Semantic Segmentation}
\label{sec:related-seg}
Semantic segmentation methods for 3D scenes label the dense representations that reconstruction produces.
Point cloud networks~\cite{wu2024ptv3,wu2025sonata} segment scanned or reconstructed point clouds.
Other methods lift 2D predictions to 3D, either masks from image segmentation models~\cite{kirillov2023segment,carion2026sam3} or language-aligned features~\cite{li2022lseg,peng2023openscene}.
Panoptic Lifting~\cite{siddiqui2023panoptic} fuses the panoptic masks of all views into a neural field optimized for each scene, and Dr.~Splat~\cite{jun2025drsplat} registers language embeddings directly to the 3D Gaussians of a scene.
Feed-forward methods predict the semantics together with the geometry from unposed images.
PanSt3R~\cite{zust2025panst3r} predicts panoptic masks with point maps, PE3R~\cite{hu2025pe3r} and IGGT~\cite{li2025iggt} predict semantic or instance features with point maps, and LSM~\cite{fan2024lsm} predicts Gaussians with semantic features.
All of these methods label points, Gaussians, or fields, so to obtain the semantics for each face of a low-poly mesh, we need a separate transfer, such as voting.
We instead generate an open-vocabulary semantic feature for each face of the low-poly mesh with a second flow on the same sparse voxels.

\section{Method}
\label{sec:method}
Given posed images $\mathcal{I}=\{(I_i,K_i,T_i)\}_{i=1}^{N}$ of a scene, with intrinsics $K_i$ and camera pose $T_i$ for each image $I_i$, our goal is to generate a scene-scale low-poly mesh with a semantic feature for each face. \cref{fig:overview} gives an overview. We review generative scene reconstruction (\cref{sec:method-prelim}) and then describe the VAE (\cref{sec:method-vae}), the flow (\cref{sec:method-flow}), the post-processing (\cref{sec:method-post}), the scene-scale generation (\cref{sec:method-scene}), and the segmentation (\cref{sec:method-seg}).

\subsection{Preliminaries}
\label{sec:method-prelim}
Our method builds on T3lescope~\cite{noguchi2026t3lescope}, which extends TRELLIS.2~\cite{xiang2026native} from objects to scenes. Conditioned on the posed images $\mathcal{I}$, a first flow model generates a sparse structure $\mathcal{S}$, the voxels occupied by the surface, and a second flow model generates a latent $\mathbf{z}_{\mathrm{dense}}$ on $\mathcal{S}$, which a decoder $\mathcal{D}_{\mathrm{dense}}$ turns into a dense mesh. For large scenes, both flows run on overlapping cells with MultiDiffusion~\cite{bartal2023multidiffusion,schmid2026genrecon}. We take $\mathcal{S}$ predicted by T3lescope as input and replace $\mathbf{z}_{\mathrm{dense}}$ and $\mathcal{D}_{\mathrm{dense}}$ with a latent $\mathbf{z}_{\mathrm{lp}}$ and a decoder $\mathcal{D}_{\mathrm{lp}}$ of a low-poly mesh.

\subsection{Vertex--Edge VAE}
\label{sec:method-vae}
We encode a low-poly mesh into a latent $\mathbf{z}_{\mathrm{lp}}$ on $\mathcal{S}$ with a VAE of an encoder $\mathcal{E}_{\mathrm{lp}}$ and a decoder $\mathcal{D}_{\mathrm{lp}}$ that recovers both the vertices and the edges. A single flow therefore generates the whole mesh (\cref{sec:method-flow}), and the decoded edges need no heuristic extraction of the connectivity (\cref{sec:method-post}).

\paragraph{Encoder.}
To generate the latent of the whole scene on overlapping cells with MultiDiffusion, $\mathcal{E}_{\mathrm{lp}}$ takes only local features of the surface. The latent has to describe where the vertices lie and how they are connected. In addition to the shape features of TRELLIS.2, we therefore encode two fields on the surface, both computed from the barycentric coordinates $(w_1,w_2,w_3)$ of each surface point $\mathbf{p}$ in its triangle. The barycentric dominance field (BDF)~\cite{song2026meshbdf} $B(\mathbf{p})=\max(w_1,w_2,w_3)$ peaks at the vertices and falls to $1/3$ at the face centroids, and it locates the vertices. The edge field $\Phi(\mathbf{p})=1-3\min(w_1,w_2,w_3)$ is 1 on the edges and 0 at the face centroids, and it locates the edges (\cref{fig:overview}, top). It also marks the crossings of the edges with the cell faces, where the stitch vertices are placed (\cref{sec:method-scene}). $\mathcal{E}_{\mathrm{lp}}$ encodes the shape features and the two fields with two sparse convolutional encoders initialized from the shape encoder of TRELLIS.2 and concatenates their 32-channel outputs into the 64-channel $\mathbf{z}_{\mathrm{lp}}$.

\paragraph{Decoder.}
$\mathcal{D}_{\mathrm{lp}}$ predicts the vertices of a cell and scores pairs of them as edges. A cell of a scene has up to tens of thousands of vertices, and the decoder outputs even more vertices before duplicates are removed (\cref{sec:method-post}), so scoring all pairs is impractical. We therefore decode the mesh from coarse to fine on a pyramid of vertex voxels and edges. Since each coarser level merges the vertices in the same voxel, an edge of a finer level joins either two children of one coarse voxel or the children of the two ends of a coarse edge. The decoder scores only these pairs.

To build the pyramid, we normalize a cell to $[0,1)^3$ and quantize the vertices of a low-poly mesh $\mathcal{M}=(V,E,F)$ in it on grids of resolution $R_\ell=2^{\ell}R_0$, $\ell=0,\dots,4$, where $R_0$ is the resolution of the latent. A vertex $\mathbf{v}$ falls in the voxel $q_\ell(\mathbf{v})=\lfloor R_\ell\mathbf{v}\rfloor$ at level $\ell$. Level $\ell$ keeps the voxels that contain vertices, $V_\ell=\{q_\ell(\mathbf{v})\mid\mathbf{v}\in V\}$, and the edges between them, $E_\ell=\{\{q_\ell(\mathbf{u}),q_\ell(\mathbf{v})\}\mid\{\mathbf{u},\mathbf{v}\}\in E,\ q_\ell(\mathbf{u})\neq q_\ell(\mathbf{v})\}$. At the finest level, each vertex voxel holds one vertex at its center. With $\pi(a)$ the parent of a voxel $a$ of level $\ell+1$, an edge $\{a,b\}\in E_{\ell+1}$ is removed if $\pi(a)=\pi(b)$ and is otherwise merged into the edge $\{\pi(a),\pi(b)\}\in E_\ell$.

$\mathcal{D}_{\mathrm{lp}}$ is a Transformer that recovers the pyramid level by level, starting from the voxels of $\mathcal{S}$ at level 0. Since the edges of large faces connect distant vertices, it uses full attention over the voxels of a cell. At each level $\ell$, two heads follow the Transformer blocks. An occupancy head $H^{\mathrm{occ}}_\ell$ predicts which of the eight children of each voxel contain vertices, and these children are the voxels of level $\ell+1$. An edge head $H^{\mathrm{edge}}_\ell$ scores candidate pairs of voxels $u$ and $v$ with a logit $s_{uv}=H^{\mathrm{edge}}_\ell(u,v)$, and the pairs with a positive logit form the predicted edges $\hat{E}_\ell$. At level 0, the candidates are all pairs of the voxels that contain vertices, which is affordable since $\mathcal{S}$ is coarse. At each later level, the candidates reverse the merging: the pairs $\{u,v\}$ with $\pi(u)=\pi(v)$ recover the removed edges, and those with $\{\pi(u),\pi(v)\}\in\hat{E}_{\ell-1}$ recover the merged ones (\suppref{sec:suppl-impl}). At the finest level, a triangle $(u,v,w)$ of scored pairs becomes a face if $p_{uvw}=\sigma(s_{uv})\,\sigma(s_{vw})\,\sigma(s_{uw})\geq\tau_f$.

\paragraph{Training.}
The VAE is trained with
\begin{equation}
\mathcal{L}=\sum_{\ell}\big(\mathcal{L}^{\mathrm{occ}}_{\ell}+\mathcal{L}^{\mathrm{edge}}_{\ell}\big)+\lambda_f\mathcal{L}^{\mathrm{face}}+\lambda_{\mathrm{KL}}\mathcal{L}^{\mathrm{KL}},
\end{equation}
where $\mathcal{L}^{\mathrm{occ}}_{\ell}$ and $\mathcal{L}^{\mathrm{edge}}_{\ell}$ combine a balanced binary cross-entropy (BCE) and a Lovász hinge~\cite{berman2018lovasz} on the children and on the candidate pairs, and $\mathcal{L}^{\mathrm{face}}$ is a BCE on the candidate triangles. The face score $p_{uvw}$ has no parameters of its own, so the face loss constrains the edge logits to form the faces of the mesh. \suppref{sec:suppl-impl} gives the architecture and training details.

\subsection{Image-Conditioned Flow}
\label{sec:method-flow}
We fine-tune the shape flow of T3lescope~\cite{noguchi2026t3lescope}, which generates $\mathbf{z}_{\mathrm{dense}}$, to generate $\mathbf{z}_{\mathrm{lp}}$ from the posed images $\mathcal{I}$ with conditional flow matching~\cite{lipman2023flowmatching,liu2023rectifiedflow}. Only the input and output layers are extended from the 32 channels of the latent of T3lescope to the 64 channels of $\mathbf{z}_{\mathrm{lp}}$. \suppref{sec:suppl-impl} gives the training details.

\subsection{Post-processing}
\label{sec:method-post}
The decoded vertices can include duplicates in adjacent voxels. We suppress them by greedy non-maximum suppression (NMS) on the predicted vertex voxels, ranked by their occupancy probabilities, within Chebyshev distance 1 and decode $\mathbf{z}_{\mathrm{lp}}$ again with the kept vertices and their ancestors as the tokens of each level in place of the predictions of the occupancy head, so that the decoder predicts the edges for these vertices directly. The output of this second decoding is the result without post-processing in our experiments (Ours (w/o post-proc.) in \cref{tab:main-toys4k}).

The second decoding yields a compact mesh but can leave holes and edges shared by more than two faces. Our post-processing fills such holes, removes the faces outside $\mathcal{S}$, and repairs these edges without changing the exterior shape. Since the vertices and edges are explicit, all these steps are local operations on the predicted graph (\suppref{sec:suppl-postproc}).

\subsection{Scene-Scale Generation}
\label{sec:method-scene}
A scene is larger than the input of the flow, so, following T3lescope, we generate the latent of the whole scene on $\mathcal{S}$ with MultiDiffusion~\cite{bartal2023multidiffusion,schmid2026genrecon}. Cells overlap by half, and at every flow step the velocity at each voxel $\mathbf{x}$ is the average of the predictions of the cells $c$ that contain it, weighted by a Hann window $w_c$: $\mathbf{u}_t(\mathbf{x})=\sum_c w_c(\mathbf{x})\,\mathbf{u}_{t,c}(\mathbf{x})/\sum_c w_c(\mathbf{x})$.

\paragraph{Stitch vertices.}
Decoding the latent of the whole scene at once is too costly, since the decoder uses full attention and a scene has about a million vertices. We therefore partition the scene into cells and decode each cell separately. Where an edge of the mesh crosses a cell face, the meshes of the two adjacent cells join only if they cut the edge at the same point. We call this point a stitch vertex and fine-tune the VAE so that the decoder also predicts the stitch vertices on the faces of each cell.

For this prediction, the input cell is extended by one latent on each side to include the surface beyond the cell faces, and the decoder is conditioned on a learnable embedding that marks the voxels next to the cell faces at every level. Like the other vertices, a stitch vertex is represented by a vertex voxel at the finest level. Since it lies on a cell face, its voxel is one of the voxels that touch the face. An additional head predicts which of these voxels hold stitch vertices. It is trained with a balanced BCE, with the voxels where the mesh edges cross the cell faces as positives.

Since the decoder predicts the stitch vertices of each cell separately, the two cells on a cell face can yield different stitch vertices. At inference, we therefore decode each cell twice. The first pass decodes every cell, and NMS in world coordinates merges the stitch vertices predicted by all cells. A stitch vertex missed by one cell is thus supplied by the other. The second pass decodes each cell again with its own vertices and the merged stitch vertices fixed, as in \cref{sec:method-post}. We then apply the post-processing of \cref{sec:method-post} to each cell, keep the faces inside the cell, and join all cells into a single mesh.

\subsection{Segmentation}
\label{sec:method-seg}
We represent scene semantics as a field of text embeddings on the surface and generate it as a second latent $\mathbf{z}_{\mathrm{seg}}$ on the same sparse structure $\mathcal{S}$ as $\mathbf{z}_{\mathrm{lp}}$. Each face is assigned the dino.txt~\cite{jose2025dinotxt} embedding of its object name, projected onto a fixed 128-dimensional PCA basis. A semantic VAE, whose encoder is initialized from the texture VAE of TRELLIS.2~\cite{xiang2026native}, encodes this field into $\mathbf{z}_{\mathrm{seg}}$. Its decoder $\mathcal{D}_{\mathrm{seg}}$ is mesh-agnostic: given a query point and its normal, it predicts a 128-dimensional feature by cross-attending to the latent tokens of the cell containing the point, so that features can be decoded on arbitrary surfaces, including generated meshes. The VAE is trained with an L1 loss and an InfoNCE loss~\cite{oord2018cpc} on the embeddings. To prevent the latent from overfitting to the training vocabulary, we randomly replace object names in both the input and the target with words from a large external vocabulary. A second image-conditioned flow, initialized from a multi-view variant of the TRELLIS.2 texture flow, generates $\mathbf{z}_{\mathrm{seg}}$ on $\mathcal{S}$ without the shape latent, using MultiDiffusion as for $\mathbf{z}_{\mathrm{lp}}$ (\cref{sec:method-scene}). At inference, the feature of each face is the mean over points sampled on it, and the face is assigned the class whose text embedding has the highest cosine similarity to this feature. Since classes are represented solely by text embeddings, the label set can be changed at test time without retraining. \suppref{sec:suppl-seg} provides details.

\section{Experiments}
\label{sec:exp}

\subsection{Experimental Setup}
\label{sec:exp-setup}

\paragraph{Evaluation datasets.}
For objects, we randomly sample 500 Toys4K~\cite{stojanov2021toys4k} objects with fewer than 5,000 vertices and render 16 views of each.
For indoor scenes, we take the 10 scenes with the largest bounding-box volume among the 50 validation scenes of ScanNet++~\cite{yeshwanth2023scannetpp} used by T3lescope~\cite{noguchi2026t3lescope}, use 32 images per scene, and take their laser-scanned meshes with the labels of the top-100 semantic classes as the ground truth.
For City blocks, we take three test blocks from T3lescope~\cite{noguchi2026t3lescope} and 256 street-level images per block.
The BIM model of each block is the ground truth for both the low-poly mesh and the segmentation, with the 54 classes of its elements as labels.
\suppref{sec:suppl-data} gives the details of the data.

\paragraph{Baselines.}
Since no method generates low-poly meshes of scenes from multi-view images, we compare with two-stage pipelines.
They reconstruct a dense mesh from the same images with T3lescope~\cite{noguchi2026t3lescope} and convert it into a low-poly mesh, by QEM~\cite{garland1997surface} or by recent mesh generators including autoregressive~\cite{chen2025meshanything,weng2025scaling,lionar2025treemeshgpt,song2025silksong,kim2026fastmesh} and flow-based~\cite{li2026meshflow,song2026meshbdf,li2026triflow,long2026lato2}.
We also re-implement MeshBDF on the latent of T3lescope, so that it generates the low-poly mesh from the images without the dense mesh.
On scenes, we evaluate QEM, Mesh Silksong, MeshBDF, LATO.2, and TriFlow.
Since these methods are designed for objects, we split each scene into non-overlapping cells, run each method on every cell independently, and merge the outputs into one mesh.
QEM is matched to our face count on objects and scenes.
On objects, LATO.2 is given the ground-truth vertex count and TriFlow the ground-truth face count.
Other settings follow the official implementations.
Mesh Silksong, TriFlow, MeshBDF, and our method repair the topology of their outputs with rule-based post-processing, so we also report our output without it for a fair comparison with methods without post-processing.
For segmentation, we compare with methods that lift 2D predictions to 3D and with methods that take unposed images.
SAM~3 + voting votes the per-view labels of SAM~3~\cite{carion2026sam3}, prompted with the class names, onto a given mesh, Panoptic Lifting~\cite{siddiqui2023panoptic} fits a per-scene semantic field to the same labels and queries it on that mesh, and Dr.~Splat~\cite{jun2025drsplat} registers CLIP features to 3D Gaussians optimized for each scene.
As with our method, the lifting approaches are given the camera poses.
PanSt3R~\cite{zust2025panst3r}, PE3R~\cite{hu2025pe3r}, and IGGT~\cite{li2025iggt} instead estimate point maps from the images alone, and we register their outputs to the ground truth with a similarity transform fitted to the camera centers.
IGGT yields class-agnostic instances, which we label with the SAM~3 predictions pooled within each instance (IGGT+SAM~3).

\begin{table}[t]
  \centering
  \scriptsize
  \setlength{\tabcolsep}{1.5pt}
  \definecolor{rank1}{HTML}{FFB3B3}
  \definecolor{rank2}{HTML}{FFD9B3}
  \definecolor{rank3}{HTML}{FFFFB3}
  \resizebox{\linewidth}{!}{%
  \begin{tabular}{lccccc!{\hspace{0.3em}}c!{\hspace{0.3em}}cc}
    \toprule
    Method & Heur. & CD-$\ell_1$ $\downarrow$ & CD-$\ell_2$ $\downarrow$ & HD $\downarrow$ & NC $\uparrow$ & \#F & \multicolumn{2}{c}{Time (s) $\downarrow$} \\
     & post-proc. & {\scriptsize ($\times 10^{3}$)} & {\scriptsize ($\times 10^{4}$)} & {\scriptsize ($\times 10^{2}$)} &  &  & Gen. & Mesh \\
    \midrule
    Dense mesh~\cite{noguchi2026t3lescope} &  & \phantom{0}5.76 & \phantom{00}1.47 & \phantom{0}5.56 & 0.930 & 962.1K & -- & -- \\
    QEM$^*$ &  & \phantom{0}5.88 & \phantom{00}1.49 & \phantom{0}5.74 & 0.923 & \phantom{00}2.5K & -- & 11.7 \\
    \midrule
    \rowcolor[HTML]{EBEBEB}\multicolumn{9}{l}{\textbf{Dense mesh $\rightarrow$ low-poly}} \\
    \multicolumn{9}{l}{\textit{Autoregressive}} \\
    MeshAnything V2 &  & 10.72 & \phantom{00}8.87 & 10.77 & 0.873 & \phantom{00}1.5K & 37.5 & \phantom{0}0.11 \\
    BPT &  & 37.35 & 119.77 & 24.70 & 0.837 & \phantom{00}1.0K & 85.8 & \phantom{0}0.10 \\
    TreeMeshGPT &  & 22.95 & \phantom{0}52.99 & 18.79 & 0.829 & \phantom{00}1.4K & 62.9 & \phantom{0}0.01 \\
    Mesh Silksong$^\dagger$ & \checkmark & 13.14 & \phantom{0}20.40 & 13.18 & 0.865 & \phantom{00}3.3K & 88.3 & \phantom{0}1.17 \\
    FastMesh &  & 11.16 & \phantom{00}6.22 & \phantom{0}9.14 & 0.846 & \phantom{0}19.0K & 16.0 & \phantom{0}$<$0.01 \\
    \addlinespace[3pt]
    \multicolumn{9}{l}{\textit{Flow matching}} \\
    MeshFlow &  & \phantom{0}8.24 & \phantom{00}1.99 & \cellcolor{rank3}\phantom{0}6.13 & 0.871 & \phantom{00}0.6K & \phantom{0}2.08 & \phantom{0}0.46 \\
    TriFlow$^\ddagger$ & \checkmark & \cellcolor{rank2}\phantom{0}\underline{5.77} & \cellcolor{rank1}\phantom{00}\textbf{1.46} & \cellcolor{rank1}\phantom{0}\textbf{5.54} & \cellcolor{rank1}\textbf{0.925} & \phantom{00}2.6K & \phantom{0}2.48 & 13.3 \\
    MeshBDF$^\S$ & \checkmark & \phantom{0}6.68 & \phantom{00}1.71 & \phantom{0}6.40 & 0.906 & \phantom{00}4.9K & \phantom{0}0.64 & \phantom{0}3.89 \\
    LATO.2$^{\dagger\ddagger}$ &  & \phantom{0}7.68 & \phantom{00}2.35 & \phantom{0}8.78 & 0.850 & \phantom{00}4.0K & \phantom{0}3.77 & \phantom{0}0.22 \\
    \midrule
    \rowcolor[HTML]{EBEBEB}\multicolumn{9}{l}{\textbf{Images $\rightarrow$ low-poly}} \\
    MeshBDF$^\S$ & \checkmark & \phantom{0}7.05 & \phantom{00}2.41 & \phantom{0}7.27 & 0.888 & \phantom{00}3.4K & \phantom{0}3.11 & 10.4 \\
    \textbf{Ours (w/o post-proc.)} &  & \cellcolor{rank3}\phantom{0}5.91 & \cellcolor{rank3}\phantom{00}1.70 & \phantom{0}6.72 & \cellcolor{rank2}\underline{0.917} & \phantom{00}2.1K & \phantom{0}3.28 & \phantom{0}0.27 \\
    \textbf{Ours} & \checkmark & \cellcolor{rank1}\phantom{0}\textbf{5.60} & \cellcolor{rank2}\phantom{00}\underline{1.49} & \cellcolor{rank2}\phantom{0}\underline{5.87} & \cellcolor{rank2}\underline{0.917} & \phantom{00}2.5K & \phantom{0}3.28 & \phantom{0}0.36 \\
    \bottomrule
  \end{tabular}%
  }
  \caption{\textbf{Image-conditioned generation on 500 Toys4K objects.} The first two rows are unranked references. Heur.\ post-proc.\ marks rule-based topology repair of the output. \#F is the median, and the other metrics are means over successful outputs. Time is the median per object on an H100, and Mesh covers decoding, mesh extraction, and post-processing. The autoregressive models run five objects per batch. $^*$Face count matched to ours. $^\dagger$Toys4K in training data. $^\ddagger$Given the GT vertex or face count. $^\S$Our re-implementation.}
  \label{tab:main-toys4k}
\end{table}

\ifdefined\qualgap\else\newlength{\qualgap}\fi\setlength{\qualgap}{2.0pt}
\ifdefined\qualcellw\else\newlength{\qualcellw}\fi
\providecommand{\qualfit}[2]{\sbox0{#2}\ifdim\wd0>#1\resizebox{#1}{!}{\usebox0}\else\usebox0\fi}
\begin{figure}[t]
  \centering
  \scriptsize\sffamily
  \setlength{\qualcellw}{\dimexpr(\linewidth-5\qualgap)/6\relax}
  \setlength{\tabcolsep}{0.5\qualgap}
  \renewcommand{\arraystretch}{0}
  \begin{tabular}{@{}cccccc@{}}
    \multicolumn{6}{@{}c@{}}{\includegraphics[width=\linewidth]{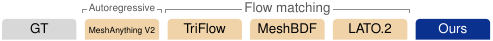}} \\[2pt]
    \includegraphics[width=\qualcellw]{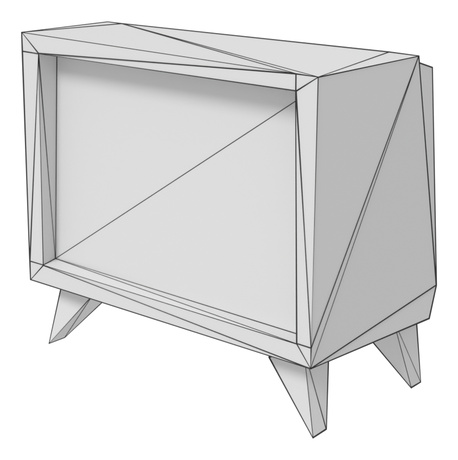} & \includegraphics[width=\qualcellw]{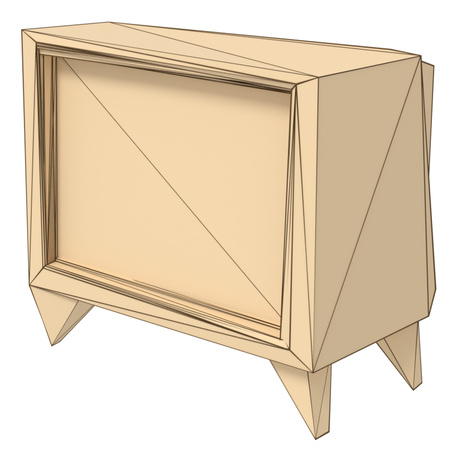} & \includegraphics[width=\qualcellw]{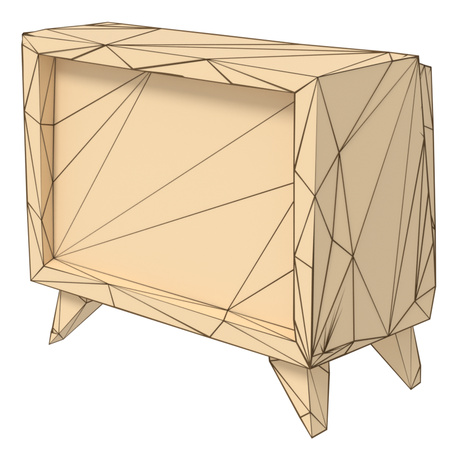} & \includegraphics[width=\qualcellw]{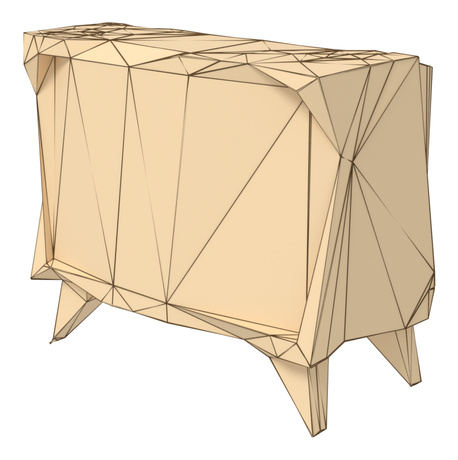} & \includegraphics[width=\qualcellw]{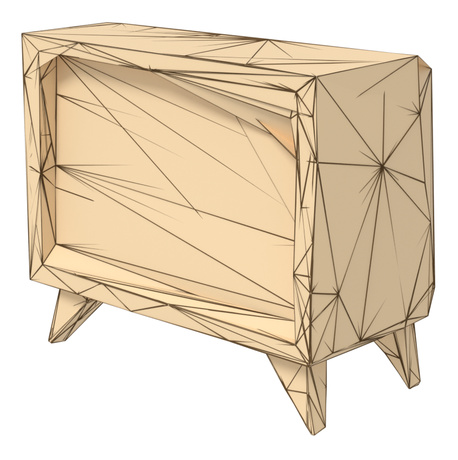} & \includegraphics[width=\qualcellw]{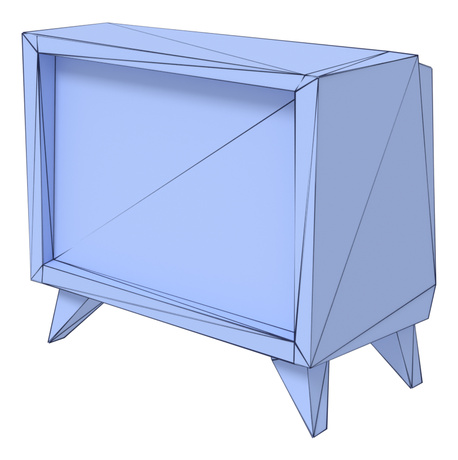} \\[1.5pt]
    \#F = 101 & \#F = 277 & \#F = 793 & \#F = 566 & \#F = 1824 & \#F = 133 \\[3pt]
    \includegraphics[width=\qualcellw]{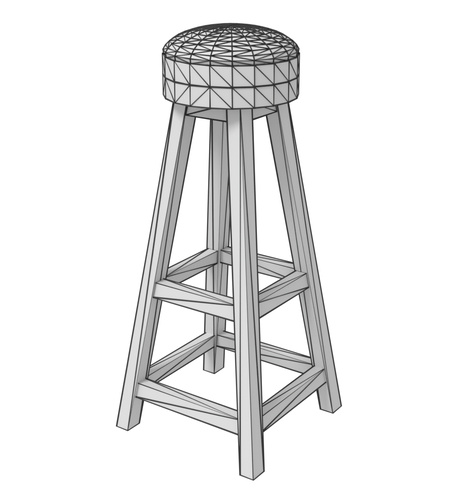} & \includegraphics[width=\qualcellw]{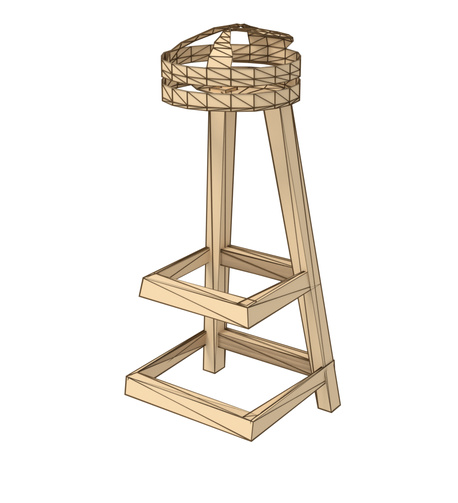} & \includegraphics[width=\qualcellw]{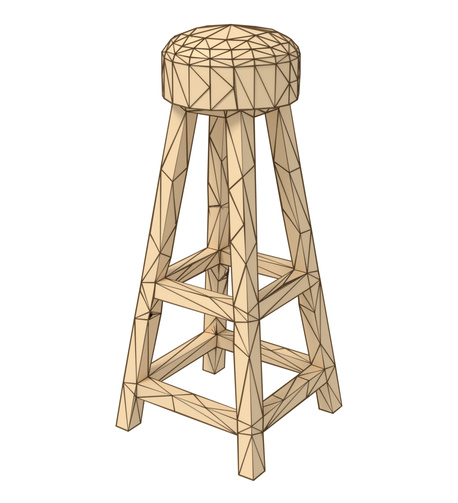} & \includegraphics[width=\qualcellw]{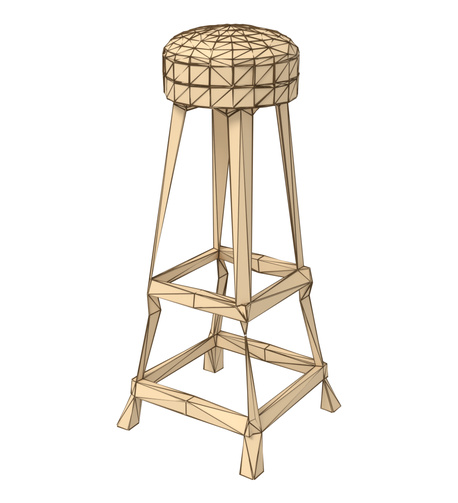} & \includegraphics[width=\qualcellw]{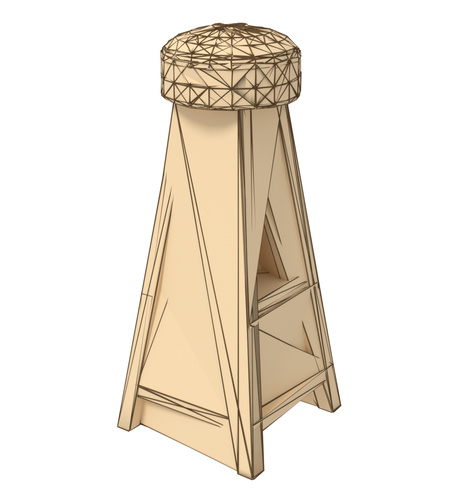} & \includegraphics[width=\qualcellw]{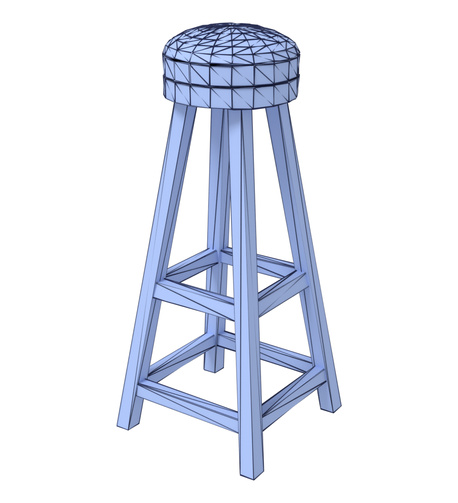} \\[1.5pt]
    \#F = 740 & \#F = 381 & \#F = 1935 & \#F = 2113 & \#F = 4877 & \#F = 626 \\[3pt]
    \includegraphics[width=\qualcellw]{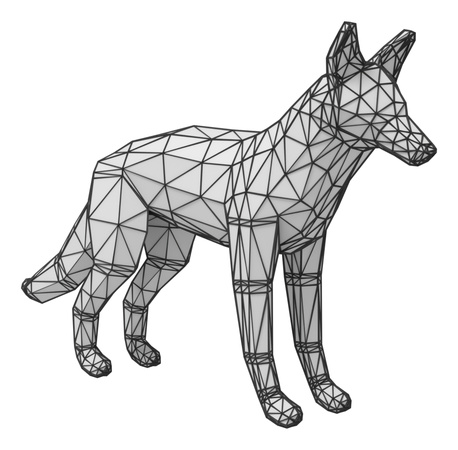} & \includegraphics[width=\qualcellw]{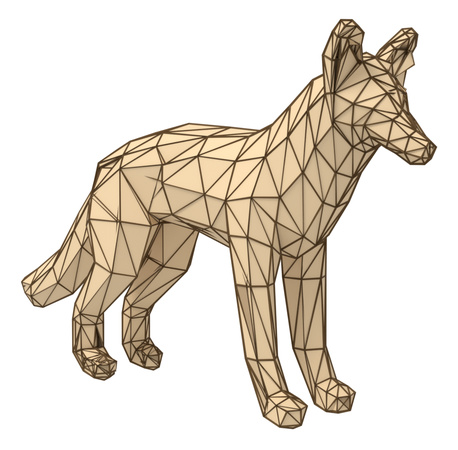} & \includegraphics[width=\qualcellw]{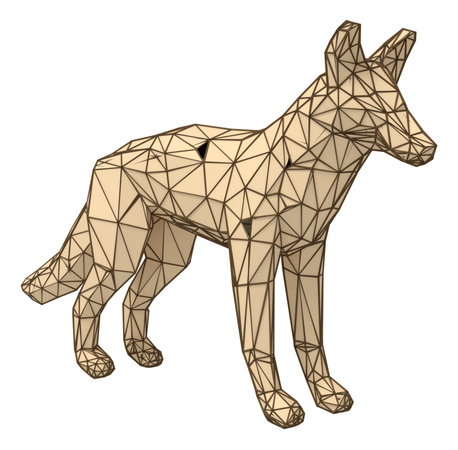} & \includegraphics[width=\qualcellw]{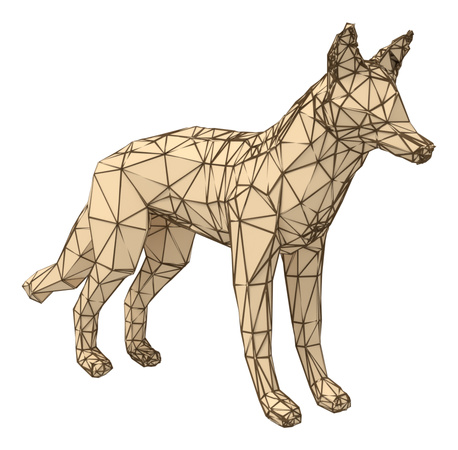} & \includegraphics[width=\qualcellw]{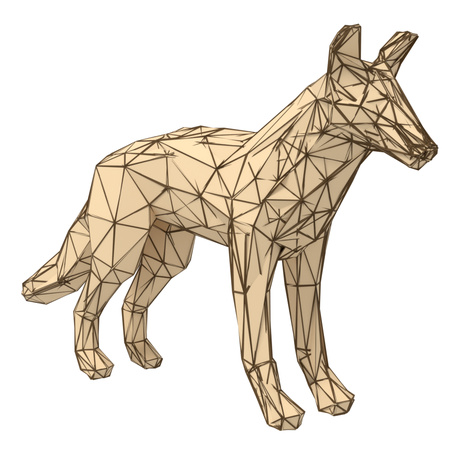} & \includegraphics[width=\qualcellw]{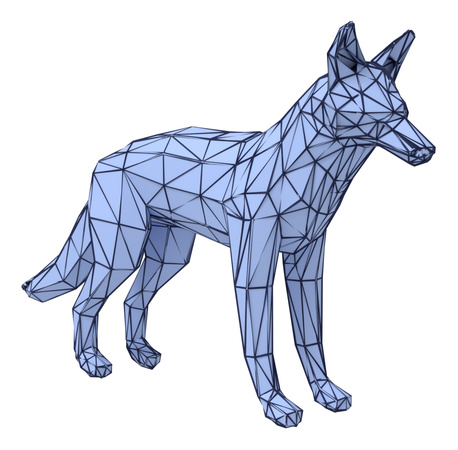} \\[1.5pt]
    \#F = 1650 & \#F = 1648 & \#F = 2195 & \#F = 1868 & \#F = 4856 & \#F = 1063 \\[3pt]
    \includegraphics[width=\qualcellw]{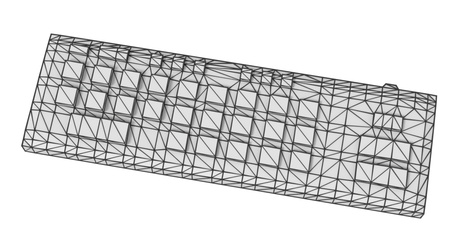} & \includegraphics[width=\qualcellw]{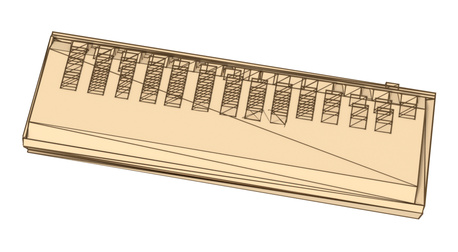} & \includegraphics[width=\qualcellw]{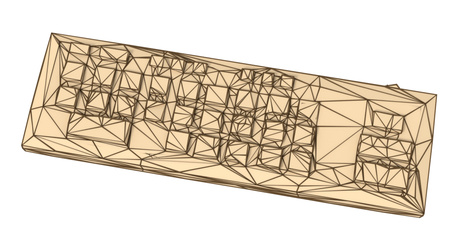} & \includegraphics[width=\qualcellw]{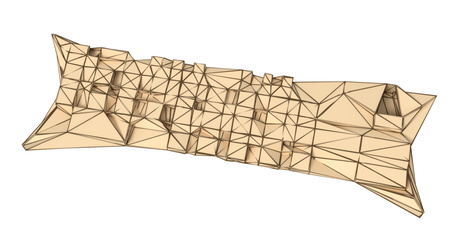} & \includegraphics[width=\qualcellw]{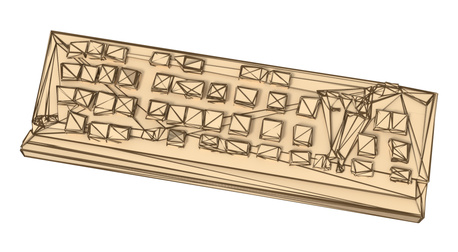} & \includegraphics[width=\qualcellw]{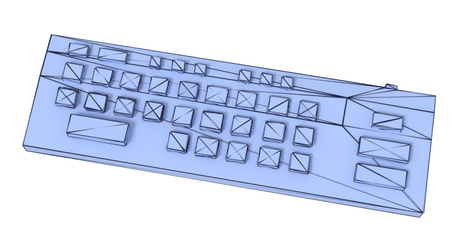} \\[1.5pt]
    \#F = 1702 & \#F = 1594 & \#F = 2810 & \#F = 1501 & \#F = 3379 & \#F = 617 \\[3pt]
    \includegraphics[width=\qualcellw]{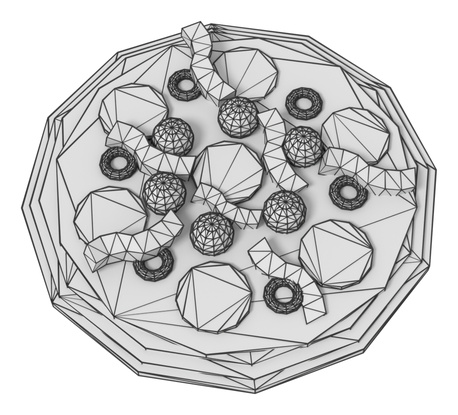} & \includegraphics[width=\qualcellw]{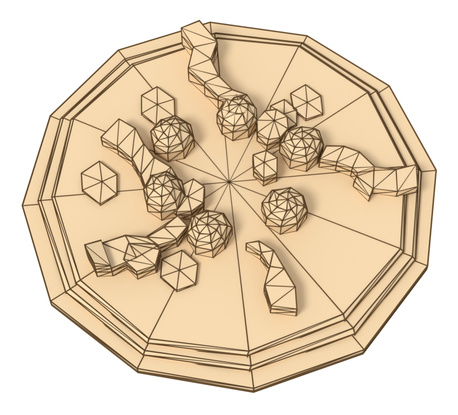} & \includegraphics[width=\qualcellw]{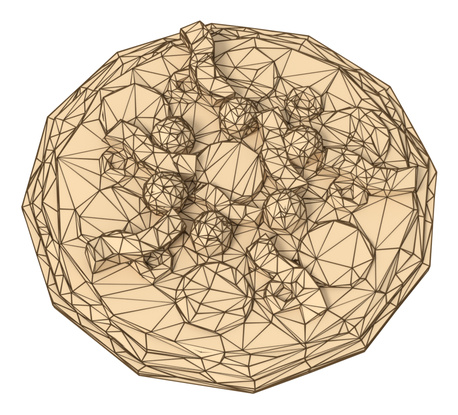} & \includegraphics[width=\qualcellw]{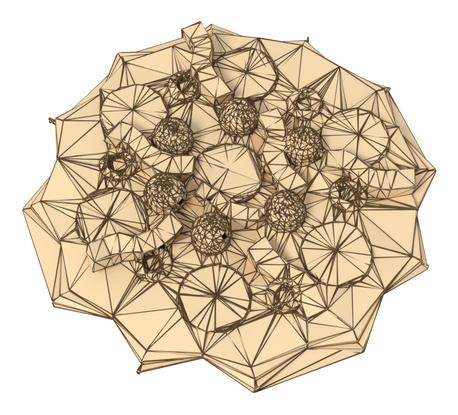} & \includegraphics[width=\qualcellw]{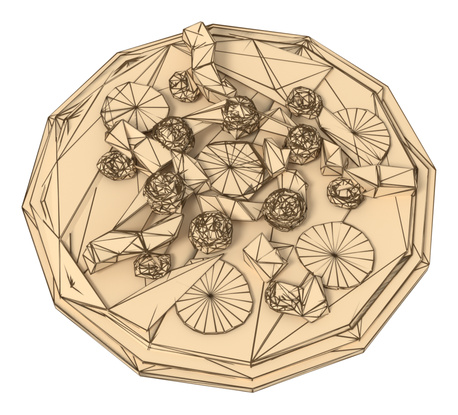} & \includegraphics[width=\qualcellw]{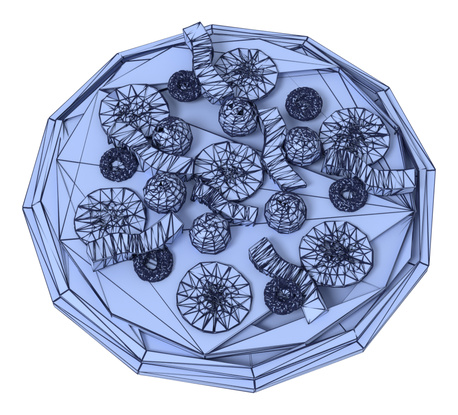} \\[1.5pt]
    \#F = 3728 & \#F = 1283 & \#F = 10623 & \#F = 32777 & \#F = 9690 & \#F = 16646 \\[3pt]
  \end{tabular}
  \caption{\textbf{Qualitative comparison on Toys4K.} MeshAnything V2, TriFlow, and LATO.2 convert the dense T3lescope mesh into a low-poly mesh, whereas MeshBDF and ours generate it from the images. Face counts are noted below each mesh.}
  \label{fig:qual-toys4k}
\end{figure}

\begin{figure*}[t]
\ifdefined\slg\else\newlength{\slg}\newlength{\sla}\newlength{\slb}\newlength{\slW}\fi
\setlength{\slg}{2pt}
\setlength{\slW}{\dimexpr\linewidth-13pt\relax}
\setlength{\sla}{\dimexpr(\slW-5\slg)/6\relax}
\setlength{\slb}{\dimexpr(\slW-6\slg)/7\relax}
\def\slcell#1#2#3#4{\vbox{\offinterlineskip\hbox{\includegraphics[width=#1,height=#2]{#3}}\kern1.5pt\hbox to#1{\hss\scriptsize\strut#4\hss}}}
\def\slimg#1#2#3{\includegraphics[width=#1,height=#2]{#3}}
\def\slrow#1#2{\hbox to13pt{\hss\vbox to#1{\vss\hbox{\rotatebox{90}{\footnotesize\bfseries#2}}\vss}\kern3pt}}
\centering\vbox{\offinterlineskip
\hbox{\slrow{0.75\slb}{ScanNet++}%
\slimg{\slb}{0.75\slb}{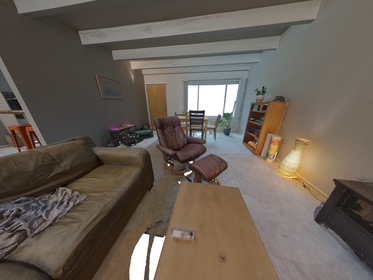}\kern\slg
\slimg{\slb}{0.75\slb}{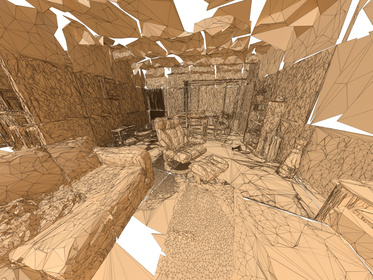}\kern\slg
\slimg{\slb}{0.75\slb}{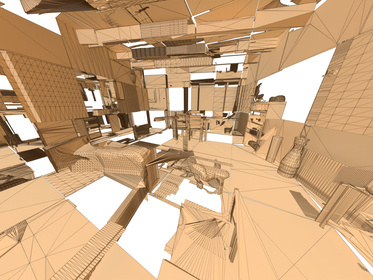}\kern\slg
\slimg{\slb}{0.75\slb}{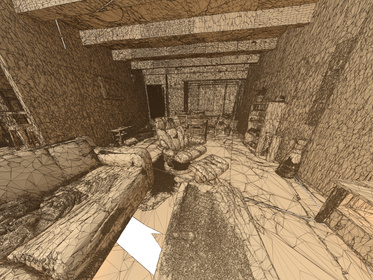}\kern\slg
\slimg{\slb}{0.75\slb}{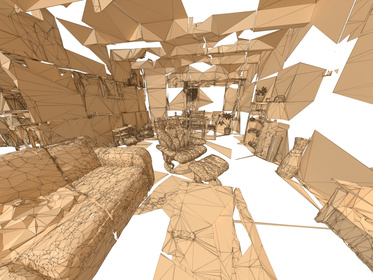}\kern\slg
\slimg{\slb}{0.75\slb}{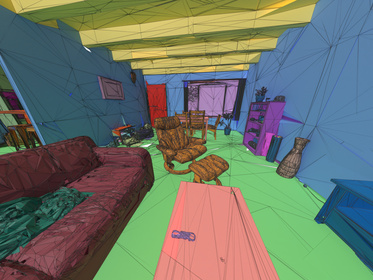}\kern\slg
\slimg{\slb}{0.75\slb}{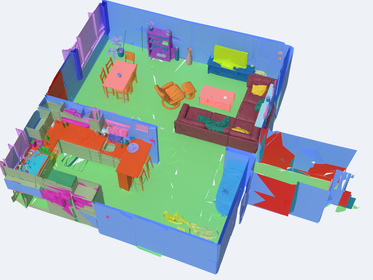}\llap{\includegraphics[width=\slW]{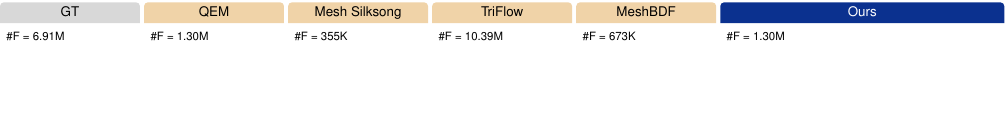}}}
\kern5pt
\hbox{\slrow{0.75\slb}{City blocks}%
\slimg{\slb}{0.75\slb}{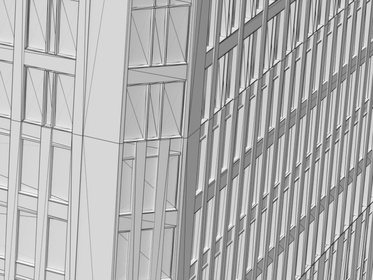}\kern\slg
\slimg{\slb}{0.75\slb}{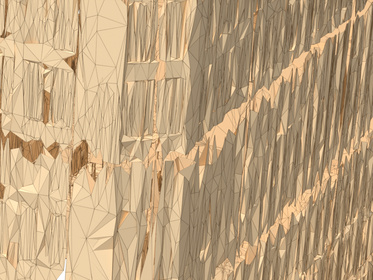}\kern\slg
\slimg{\slb}{0.75\slb}{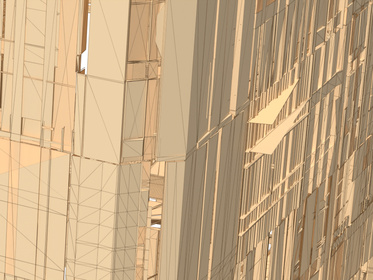}\kern\slg
\slimg{\slb}{0.75\slb}{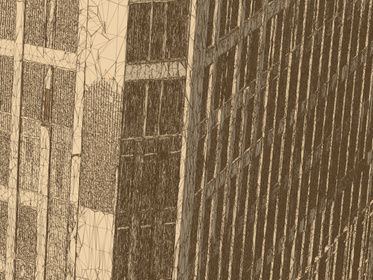}\kern\slg
\slimg{\slb}{0.75\slb}{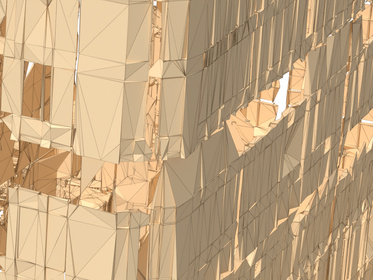}\kern\slg
\slimg{\slb}{0.75\slb}{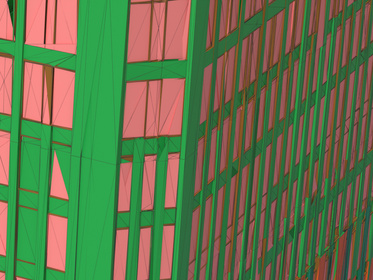}\kern\slg
\slimg{\slb}{0.75\slb}{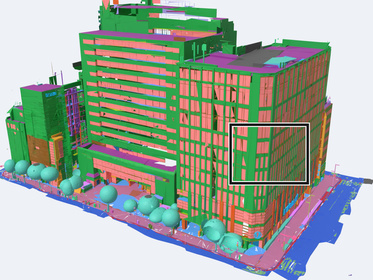}\llap{\includegraphics[width=\slW]{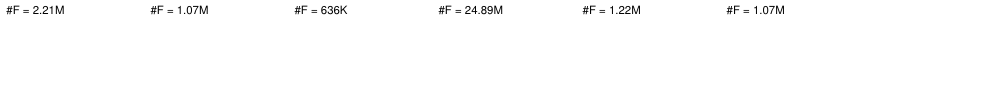}}}
}
\caption{\textbf{Qualitative comparison on scenes.} QEM, Mesh Silksong, and TriFlow convert the dense T3lescope mesh cell by cell. QEM matches our face count in each cell. MeshBDF and ours generate the mesh from the images. The last column shows our whole scene, without the ceiling on ScanNet++. On City blocks, its box marks the region shown in the other columns. Face counts are for the whole scene. Our meshes are colored by each face's predicted class (the top-100 classes on ScanNet++; the 54 element classes on City blocks).}
\label{fig:scene}
\end{figure*}

\paragraph{Evaluation metrics.}
On objects, we normalize both meshes by the ground-truth bounding box and measure the Chamfer distances (CD-$\ell_1$, CD-$\ell_2$), the Hausdorff distance (HD), and the normal consistency (NC) on 50,000 points sampled from each surface.
On scenes, we follow the protocol of T3lescope~\cite{noguchi2026t3lescope} and report the Chamfer distance (CD), the F-score at 2\,cm on ScanNet++ and 10\,cm on the city blocks (F@2, F@10), and NC on the whole scene.
We measure compactness with the number of faces (\#F), as the median over the objects and per square meter of the ground-truth surface on scenes.
For segmentation, we report the mIoU of the ground-truth vertex labels following the official ScanNet++ benchmark, computed from one confusion matrix over all scenes. On City blocks, we instead score points sampled on the ground-truth faces, weighted by area (\suppref{sec:suppl-seg-eval}). The methods label either the ground-truth mesh (GT geometry) or a reconstruction from the images (generated geometry). With generated geometry, most methods label their own reconstruction. SAM~3 + voting and Panoptic Lifting label our generated mesh instead, and so does Dr.~Splat on City blocks.
Each ground-truth vertex or sampled point then takes the label of the nearest predicted point and counts as wrong if this point is farther than 10\,cm (50\,cm on City blocks, five times larger as with the F-score).

\paragraph{Implementation details.}
We train the VAE on a mixture of Objaverse~\cite{deitke2023objaverse}, 3D-FRONT~\cite{fu20213dfront}, and City-block data~\cite{noguchi2026t3lescope} and fine-tune it with stitch vertices for scenes (\cref{sec:method-scene}).
We train one flow for each benchmark. All three are trained on 696k Objaverse meshes with at most 20,000 vertices, mixed with the BIM meshes for Toys4K and the city blocks and with 3D-FRONT for ScanNet++.
Toys4K objects are decoded with the VAE before fine-tuning, and scenes with the fine-tuned VAE.
Both are generated with 12 sampling steps and a guidance scale of 2.
The semantic VAE and flow are trained on the training scenes of ScanNet++ and, for the city blocks, on the BIM meshes. \suppref{sec:suppl-impl} gives more details.

\subsection{Object-Level Low-Poly Reconstruction}
\label{sec:exp-object}
\begin{table}[t]
  \centering
  \scriptsize
  \setlength{\tabcolsep}{2pt}
  \definecolor{rank1}{HTML}{FFB3B3}
  \definecolor{rank2}{HTML}{FFD9B3}
  \definecolor{rank3}{HTML}{FFFFB3}
  \begin{tabular}{lcccc!{\hspace{0.6em}}cccc}
    \toprule
     & \multicolumn{4}{c}{ScanNet++} & \multicolumn{4}{c}{City blocks} \\
    \cmidrule(lr){2-5}\cmidrule(lr){6-9}
    Method & CD $\downarrow$ & F@2 $\uparrow$ & NC $\uparrow$ & \#F/m$^2$ & CD $\downarrow$ & F@10 $\uparrow$ & NC $\uparrow$ & \#F/m$^2$ \\
    \midrule
    Dense mesh~\cite{noguchi2026t3lescope} & 2.27 & 0.716 & 0.930 & \phantom{0}1.7M & 0.520 & 0.439 & 0.440 & 6,119 \\
    QEM$^*$ & 2.38 & 0.701 & 0.923 & \phantom{0}4.8K & 0.549 & 0.411 & 0.441 & \phantom{0,0}10 \\
    \midrule
    \rowcolor[HTML]{EBEBEB}\multicolumn{9}{l}{\textbf{Dense mesh $\rightarrow$ low-poly}} \\
    Mesh Silksong & 4.48 & 0.558 & 0.841 & \phantom{0}2.0K & 0.727 & 0.299 & 0.341 & \phantom{0,00}5 \\
    MeshBDF$^\S$ & \cellcolor{rank2}\underline{2.38} & \cellcolor{rank3}0.696 & \cellcolor{rank2}\underline{0.922} & \phantom{0}4.2K & \cellcolor{rank2}\underline{0.541} & \cellcolor{rank3}0.406 & \cellcolor{rank2}\underline{0.428} & \phantom{0,0}19 \\
    LATO.2 & 2.42 & 0.693 & 0.911 & \phantom{0}7.2K & \cellcolor{rank2}\underline{0.541} & \cellcolor{rank2}\underline{0.417} & 0.412 & \phantom{0,0}26 \\
    TriFlow$^\dagger$ & \cellcolor{rank1}\textbf{2.23} & \cellcolor{rank1}\textbf{0.720} & \cellcolor{rank1}\textbf{0.928} & 39.6K & \cellcolor{rank1}\textbf{0.525} & 0.400 & \cellcolor{rank3}0.423 & \phantom{0,}208 \\
    \midrule
    \rowcolor[HTML]{EBEBEB}\multicolumn{9}{l}{\textbf{Images $\rightarrow$ low-poly}} \\
    MeshBDF$^\S$ & 5.24 & 0.547 & 0.839 & \phantom{0}3.7K & 0.570 & 0.370 & 0.395 & \phantom{0,0}11 \\
    \textbf{Ours} & \cellcolor{rank3}2.40 & \cellcolor{rank2}\underline{0.711} & \cellcolor{rank2}\underline{0.922} & \phantom{0}4.7K & 0.550 & \cellcolor{rank1}\textbf{0.432} & \cellcolor{rank1}\textbf{0.436} & \phantom{0,0}10 \\
    \bottomrule
  \end{tabular}
  \caption{\textbf{Scene-level low-poly generation on ScanNet++ and City blocks.} The first two rows are unranked references. The baselines run cell by cell. CD is in cm on ScanNet++ and in m on City blocks. $^*$Matched to our face count in each cell, with each collapsed vertex kept on its edge. $^\dagger$Given its default 4,000 faces per cell. $^\S$Our re-implementation.}
  \label{tab:scene}
\end{table}

On Toys4K (\cref{tab:main-toys4k}), our method is the most accurate in CD-$\ell_1$ and second only to TriFlow in the other three metrics, although TriFlow is given the dense mesh and the GT face count.
It also decodes its latent into a mesh in 0.36\,s per object, thanks to the direct decoding of edges.
Without the post-processing, its CD-$\ell_1$ increases to 5.91 and remains the third best.
The decoding then takes 0.27\,s.
In contrast, extracting the mesh from the dense surface field takes 13.3\,s per object for TriFlow and 10.4\,s for MeshBDF from the images.
The autoregressive generators are the least accurate on the reconstructed geometry, take 16 to 88\,s per object to generate, and produce 0.67 to 13 times as many faces as the ground truth.
QEM on the dense mesh at our face count reaches an accuracy close to ours on objects.
However, it leaves many thin triangles (\suppref{sec:suppl-qualitative}).
In \cref{fig:qual-toys4k}, MeshBDF grows faces over the surface by flood fill.
It therefore connects nearby vertices instead of spanning large faces and tends to collapse thin structures such as those of the TV and the keyboard.
TriFlow splits flat regions into many small triangles.
LATO.2 tends to generate redundant faces, since its edge flow does not see the images.
Ours covers flat regions with a few large faces as the GT does and keeps the thin structures.
\suppref{sec:suppl-qualitative} shows more qualitative results.

\subsection{Scene-Level Low-Poly Reconstruction}
\label{sec:exp-scene}
Among the low-poly methods on the city blocks (\cref{tab:scene}), our method has the best F@10 and NC with 10 faces per square meter.
TriFlow has the best CD but generates more than 20 times as many faces as ours.
On ScanNet++, TriFlow is the most accurate, but it generates 8.3 times as many faces as ours.
TriFlow takes the target face count as an input, and we give it its default of 4,000 faces per cell, which is close to our face count per cell. However, its output has on average 37k faces per cell on ScanNet++ and 63k on City blocks.
Of the other methods, ours has the best F@2 and is second only to MeshBDF on the dense mesh in CD.
The two methods have the same NC and a similar number of faces.
MeshBDF on the latent of T3lescope is far less accurate on ScanNet++.
QEM on the dense mesh at our face count is slightly more accurate than ours in CD and NC but less accurate in the F-score on both datasets.
On both datasets, it breaks flat surfaces such as walls, floors, and facades into thin triangles (\cref{fig:scene}).
Mesh Silksong and MeshBDF leave holes.
TriFlow fills the surfaces with tiny triangles.
Ours covers flat surfaces with a few large faces and keeps the furniture and the window frames.

\subsection{Semantic Segmentation}
\label{sec:exp-seg}
\ifdefined\segqualgrid\else\newsavebox{\segqualgrid}\newsavebox{\segqualside}\newlength{\segqualimg}\fi
\begin{figure*}[t]
  \scriptsize\sffamily
  \sbox{\segqualgrid}{\begin{minipage}[b]{0.66\textwidth}
    \centering
    \setlength{\tabcolsep}{1pt}
    \renewcommand{\arraystretch}{0.6}
    \begin{tabular}[b]{@{}cccccc@{}}
      \multicolumn{6}{@{}c@{}}{\includegraphics[width=\linewidth]{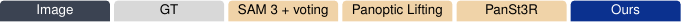}} \\[1.5pt]
      \includegraphics[width=\dimexpr(\linewidth-10pt)/6\relax]{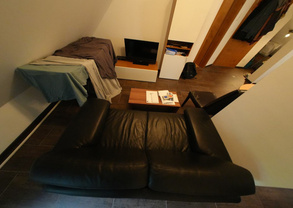}
        & \includegraphics[width=\dimexpr(\linewidth-10pt)/6\relax]{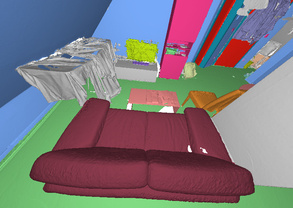}
        & \includegraphics[width=\dimexpr(\linewidth-10pt)/6\relax]{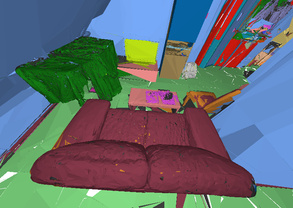}
        & \includegraphics[width=\dimexpr(\linewidth-10pt)/6\relax]{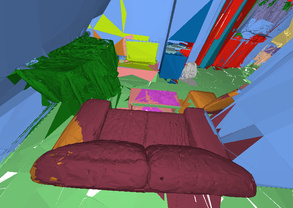}
        & \includegraphics[width=\dimexpr(\linewidth-10pt)/6\relax]{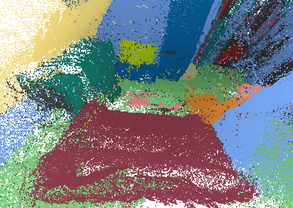}
        & \includegraphics[width=\dimexpr(\linewidth-10pt)/6\relax]{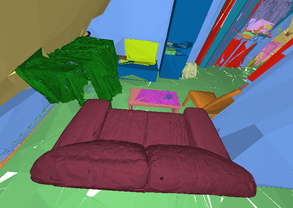} \\
      \includegraphics[width=\dimexpr(\linewidth-10pt)/6\relax]{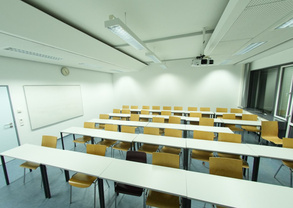}
        & \includegraphics[width=\dimexpr(\linewidth-10pt)/6\relax]{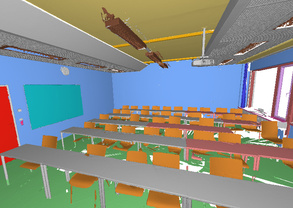}
        & \includegraphics[width=\dimexpr(\linewidth-10pt)/6\relax]{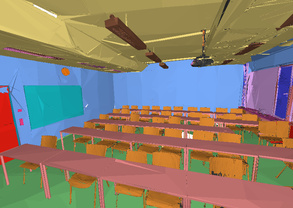}
        & \includegraphics[width=\dimexpr(\linewidth-10pt)/6\relax]{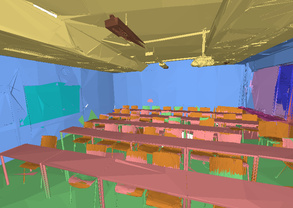}
        & \includegraphics[width=\dimexpr(\linewidth-10pt)/6\relax]{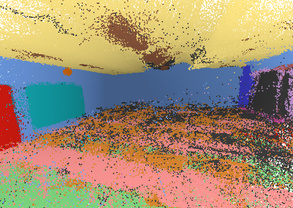}
        & \includegraphics[width=\dimexpr(\linewidth-10pt)/6\relax]{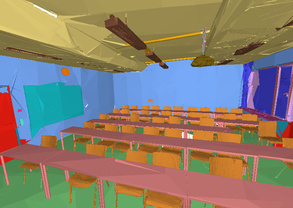} \\[2.5pt]
      \includegraphics[width=\dimexpr(\linewidth-10pt)/6\relax]{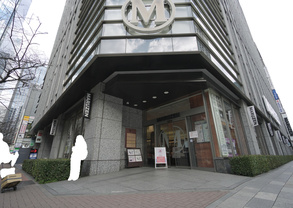}
        & \includegraphics[width=\dimexpr(\linewidth-10pt)/6\relax]{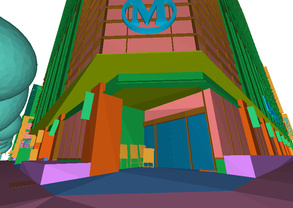}
        & \includegraphics[width=\dimexpr(\linewidth-10pt)/6\relax]{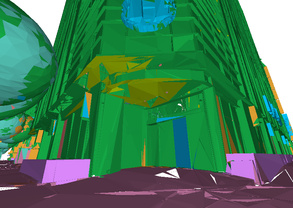}
        & \includegraphics[width=\dimexpr(\linewidth-10pt)/6\relax]{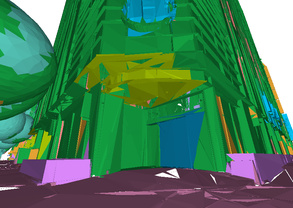}
        & \includegraphics[width=\dimexpr(\linewidth-10pt)/6\relax]{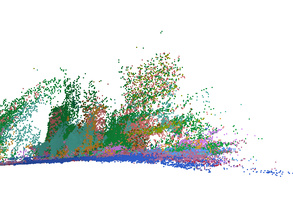}
        & \includegraphics[width=\dimexpr(\linewidth-10pt)/6\relax]{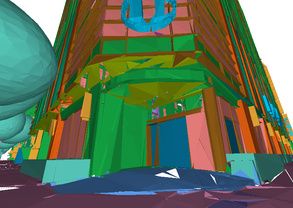} \\
      \includegraphics[width=\dimexpr(\linewidth-10pt)/6\relax]{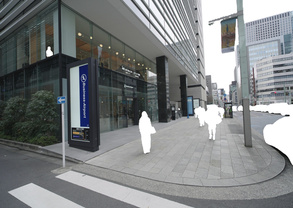}
        & \includegraphics[width=\dimexpr(\linewidth-10pt)/6\relax]{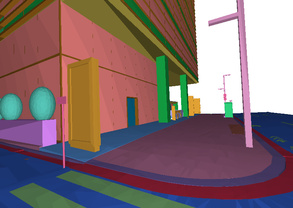}
        & \includegraphics[width=\dimexpr(\linewidth-10pt)/6\relax]{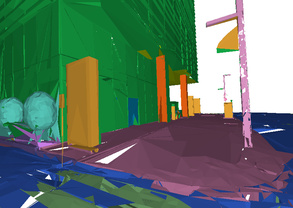}
        & \includegraphics[width=\dimexpr(\linewidth-10pt)/6\relax]{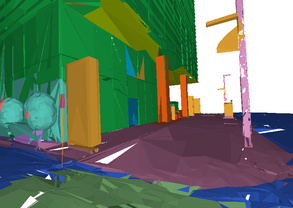}
        & \includegraphics[width=\dimexpr(\linewidth-10pt)/6\relax]{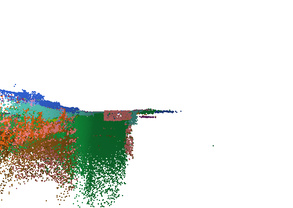}
        & \includegraphics[width=\dimexpr(\linewidth-10pt)/6\relax]{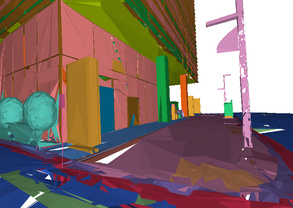}
    \end{tabular}
  \end{minipage}}%
  \def\segqualsidecontent{\begin{minipage}[b]{\dimexpr0.34\textwidth-4pt\relax}
    \parbox{\linewidth}{\raggedright \textbf{ScanNet++:}\hspace{0.5em}
  \mbox{\textcolor[HTML]{77AAF9}{\rule{0.6em}{0.6em}}\,wall}\hspace{0.5em}
  \mbox{\textcolor[HTML]{82DE84}{\rule{0.6em}{0.6em}}\,floor}\hspace{0.5em}
  \mbox{\textcolor[HTML]{FFE784}{\rule{0.6em}{0.6em}}\,ceiling}\hspace{0.5em}
  \mbox{\textcolor[HTML]{E71D11}{\rule{0.6em}{0.6em}}\,door}\hspace{0.5em}
  \mbox{\textcolor[HTML]{E0A8F1}{\rule{0.6em}{0.6em}}\,window}\hspace{0.5em}
  \mbox{\textcolor[HTML]{15BBC5}{\rule{0.6em}{0.6em}}\,whiteboard}\hspace{0.5em}
  \mbox{\textcolor[HTML]{FF9694}{\rule{0.6em}{0.6em}}\,table}\hspace{0.5em}
  \mbox{\textcolor[HTML]{DD8830}{\rule{0.6em}{0.6em}}\,chair}\hspace{0.5em}
  \mbox{\textcolor[HTML]{8D3C4E}{\rule{0.6em}{0.6em}}\,sofa}\hspace{0.5em}
  \mbox{\textcolor[HTML]{0769AC}{\rule{0.6em}{0.6em}}\,cabinet}\hspace{0.5em}
  \mbox{\textcolor[HTML]{147D70}{\rule{0.6em}{0.6em}}\,blanket}\hspace{0.5em}
  \mbox{\textcolor[HTML]{147D14}{\rule{0.6em}{0.6em}}\,cloth}\hspace{0.5em}
  \mbox{\textcolor[HTML]{F23C8A}{\rule{0.6em}{0.6em}}\,light switch}}\par\vspace{2pt}
    \parbox{\linewidth}{\raggedright \textbf{City blocks:}\hspace{0.5em}
  \mbox{\textcolor[HTML]{14A846}{\rule{0.6em}{0.6em}}\,wall}\hspace{0.5em}
  \mbox{\textcolor[HTML]{FF8A88}{\rule{0.6em}{0.6em}}\,window}\hspace{0.5em}
  \mbox{\textcolor[HTML]{905C16}{\rule{0.6em}{0.6em}}\,mullion}\hspace{0.5em}
  \mbox{\textcolor[HTML]{04729B}{\rule{0.6em}{0.6em}}\,door}\hspace{0.5em}
  \mbox{\textcolor[HTML]{E15E12}{\rule{0.6em}{0.6em}}\,column}\hspace{0.5em}
  \mbox{\textcolor[HTML]{5BA1F5}{\rule{0.6em}{0.6em}}\,floor}\hspace{0.5em}
  \mbox{\textcolor[HTML]{A3C003}{\rule{0.6em}{0.6em}}\,ceiling}\hspace{0.5em}
  \mbox{\textcolor[HTML]{B92844}{\rule{0.6em}{0.6em}}\,gutter}\hspace{0.5em}
  \mbox{\textcolor[HTML]{E4A334}{\rule{0.6em}{0.6em}}\,signboard}\hspace{0.5em}
  \mbox{\textcolor[HTML]{BA719A}{\rule{0.6em}{0.6em}}\,sidewalk}\hspace{0.5em}
  \mbox{\textcolor[HTML]{315FCF}{\rule{0.6em}{0.6em}}\,roadway}\hspace{0.5em}
  \mbox{\textcolor[HTML]{78AF72}{\rule{0.6em}{0.6em}}\,road marking}\hspace{0.5em}
  \mbox{\textcolor[HTML]{56C7B8}{\rule{0.6em}{0.6em}}\,tree}}\par\vspace{2pt}
    \centering\setlength{\tabcolsep}{0pt}\renewcommand{\arraystretch}{0.6}
    \begin{tabular}[b]{@{}c@{\hspace{1pt}}c@{}}
        \multicolumn{2}{c}{\textit{``something to sit on''}} \\[1pt]
        \includegraphics[width=\segqualimg]{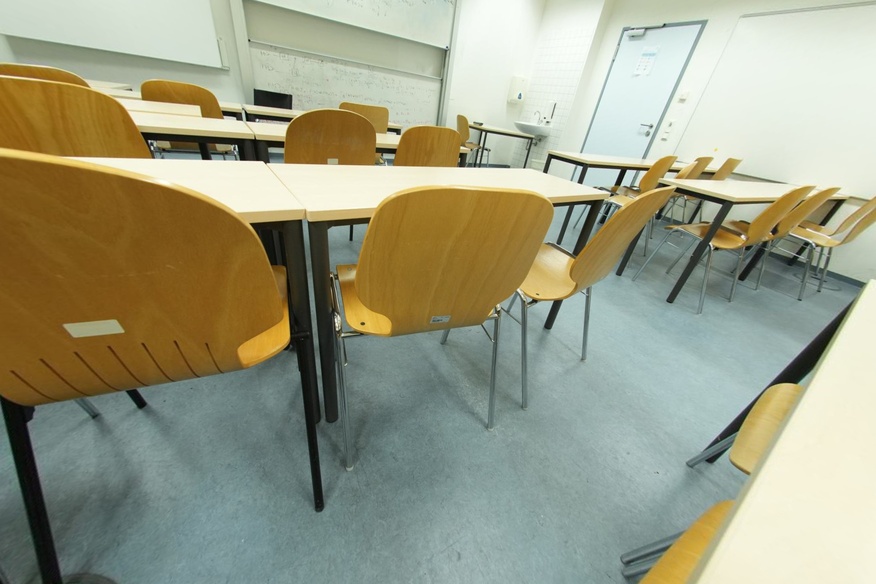} & \includegraphics[width=\segqualimg]{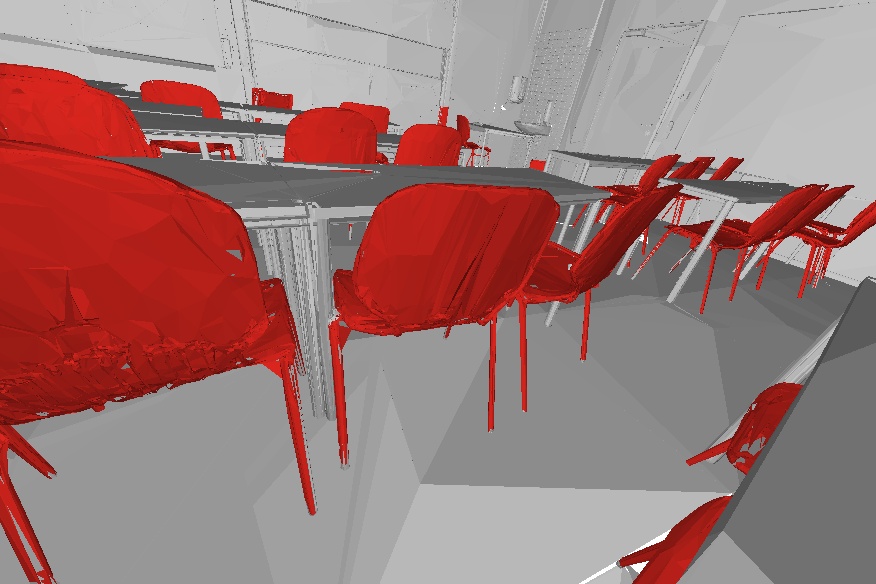} \\[3pt]
        \multicolumn{2}{c}{\textit{``an office device that duplicates printed pages''}} \\[1pt]
        \includegraphics[width=\segqualimg]{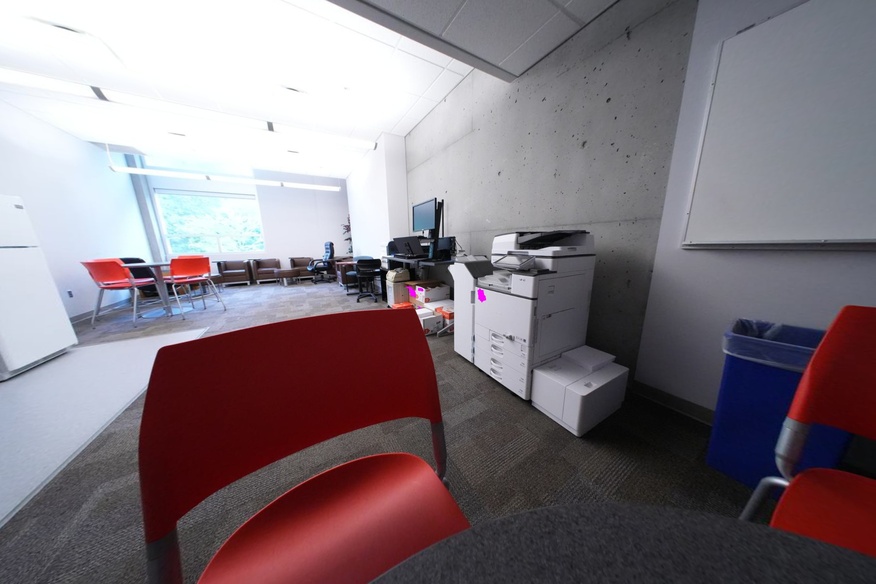} & \includegraphics[width=\segqualimg]{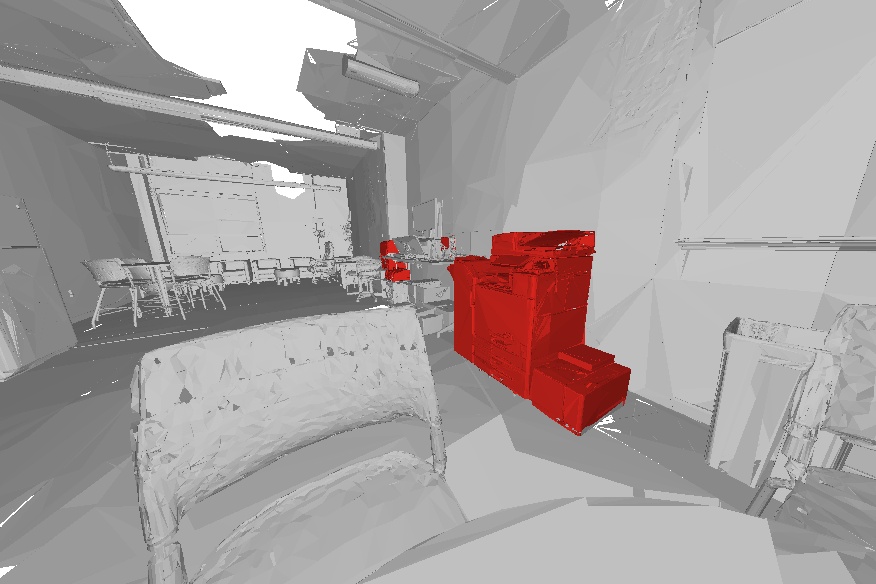}
    \end{tabular}
  \end{minipage}}%
  \setlength{\segqualimg}{50pt}%
  \sbox{\segqualside}{\segqualsidecontent}%
  \setlength{\segqualimg}{\dimexpr50pt+(\ht\segqualgrid+\dp\segqualgrid-\ht\segqualside-\dp\segqualside)*1000/1333\relax}%
  \ifdim\segqualimg>\dimexpr(\dimexpr0.34\textwidth-4pt\relax-1pt)/2\relax\setlength{\segqualimg}{\dimexpr(\dimexpr0.34\textwidth-4pt\relax-1pt)/2\relax}\fi
  \noindent\usebox{\segqualgrid}\hfill\segqualsidecontent
  \caption{\textbf{Semantic segmentation on ScanNet++ and City blocks} (left), rendered from a held-out view. SAM~3 + voting and Panoptic Lifting label our generated mesh, and PanSt3R labels its own point map. White: no geometry; light grey: unlabeled in GT; dark grey: no predicted label. \textbf{Open-vocabulary segmentation} on selected ScanNet++ scenes (bottom right). For each free-form query, a held-out photo for reference (left) and the matching faces of our generated scene in red (right). \suppref{sec:suppl-seg} gives the details of open-vocabulary segmentation.}
  \label{fig:seg-qual}\label{fig:openvocab}
\end{figure*}

Our method achieves the best mIoU in all four settings of \cref{tab:seg}.
On ScanNet++, it improves over the strongest baseline, SAM~3 + voting, by 5.6 and 3.1 points in mIoU with GT and generated geometry.
On City blocks, it more than doubles the strongest baseline in both settings (36.1 vs.\ 14.0 and 17.4 vs.\ 7.2).
PanSt3R scores only 0.1 with its own point map on City blocks, as its camera pose estimation fails at the scale of a city block (\suppref{sec:suppl-seg}).
In \cref{fig:seg-qual}, our generated mesh has clean shapes with one label per face, whereas the baselines leave unlabeled regions or noisy point labels.
The figure also shows free-form queries beyond the class names.

\subsection{Ablation and Analysis}
\label{sec:exp-analysis}
\begin{table}[t]
  \centering
  \scriptsize
  \setlength{\tabcolsep}{1.5pt}
  \definecolor{rank1}{HTML}{FFB3B3}
  \definecolor{rank2}{HTML}{FFD9B3}
  \definecolor{rank3}{HTML}{FFFFB3}
  \begin{tabular}{ll!{\hspace{0.4em}}cc!{\hspace{0.4em}}cc}
    \toprule
     &  & \multicolumn{2}{c}{ScanNet++} & \multicolumn{2}{c}{City blocks} \\
    \cmidrule(lr){3-4}\cmidrule(lr){5-6}
    Method & Geometry & GT geom. & Gen.\ geom. & GT geom. & Gen.\ geom. \\
    \midrule
    \rowcolor[HTML]{EBEBEB}\multicolumn{6}{l}{\textbf{Unposed images}} \\
    PanSt3R$^\dagger$ & point map & \cellcolor{rank3}23.6 & 19.8 & \cellcolor{rank2}\underline{14.0} & \phantom{0}0.1 \\
    PE3R & point map & \phantom{0}9.9 & \phantom{0}3.5 & OOM & OOM \\
    IGGT+SAM~3$^\dagger$ & point map & \phantom{0}7.3 & \phantom{0}4.9 & OOM & OOM \\
    \midrule
    \rowcolor[HTML]{EBEBEB}\multicolumn{6}{l}{\textbf{Posed images}} \\
    SAM~3 + voting & mesh & \cellcolor{rank2}\underline{26.4} & \cellcolor{rank2}\underline{26.6} & \cellcolor{rank3}\phantom{0}9.0 & \cellcolor{rank3}\phantom{0}6.7 \\
    Panoptic Lifting & field $\rightarrow$ mesh & 21.9 & \cellcolor{rank3}22.0 & \phantom{0}8.1 & \cellcolor{rank2}\phantom{0}\underline{7.2} \\
    Dr.~Splat & 3DGS $\rightarrow$ mesh & \phantom{0}7.4 & \phantom{0}5.5 & \phantom{0}3.4 & \phantom{0}2.8 \\
    \textbf{Ours$^\dagger$} & low-poly mesh & \cellcolor{rank1}\textbf{32.0} & \cellcolor{rank1}\textbf{29.7} & \cellcolor{rank1}\textbf{36.1} & \cellcolor{rank1}\textbf{17.4} \\
    \bottomrule
  \end{tabular}
  \caption{\textbf{Semantic segmentation on ScanNet++ and City blocks.} mIoU (\%). $^\dagger$Trained on 3D segmentation data; the others use 2D semantic models without dataset-specific training. For GT geometry, unposed methods project their per-image predictions onto the GT mesh with the GT camera poses. OOM: out of memory with 256 views.}
  \label{tab:seg}
\end{table}

\begin{table}[t]
  \centering
  \scriptsize
  \setlength{\tabcolsep}{3pt}
  \begin{tabular*}{\columnwidth}{@{\extracolsep{\fill}}llccc}
    \toprule
    \multicolumn{2}{l}{\textbf{(a) Stitch vertices}} & CD $\downarrow$ & F-score $\uparrow$ & NC $\uparrow$ \\
    \midrule
    ScanNet++ & w/o stitch vertices & 12.20 & 0.376 & 0.648 \\
     & Ours & \textbf{2.40} & \textbf{0.711} & \textbf{0.922} \\
    \midrule
    City blocks & w/o stitch vertices & 0.621 & 0.374 & 0.383 \\
     & Ours & \textbf{0.550} & \textbf{0.432} & \textbf{0.436} \\
    \bottomrule
  \end{tabular*}\\[3pt]
  \begin{tabular*}{\columnwidth}{@{\extracolsep{\fill}}lcccc}
    \toprule
    \textbf{(b) Edge hierarchy} & \#V & Hier. (s) $\downarrow$ & All pairs (s) & Ratio \\
    \midrule
    Ours & 1.45M & \textbf{22.5} & 239.9 & 10.7$\times$ \\
    \bottomrule
  \end{tabular*}
  \caption{\textbf{Ablations.} (a) Whole scenes; CD in cm and F@2cm on ScanNet++, in m and F@10cm on city blocks. (b) First decoding pass on one ScanNet++ scene.}
  \label{tab:ablation}
\end{table}

\paragraph{Stitch vertices.}
We train the decoder without the stitch vertices, decode each cell extended by 16 vertex voxels on each side, and join adjacent cells where these extended cells overlap (\suppref{sec:suppl-ablation}).
The decoder forms a face only from vertices within one extended cell.
A large face such as a wall can have its vertices in different extended cells and is then left as a hole.
This variant worsens CD, F-score, and NC on both datasets (\cref{tab:ablation}~(a)).

\paragraph{Edge hierarchy.}
We replace the candidate pairs of each level with all pairs, as in LATO.2~\cite{long2026lato2}.
We compare only the time because the decoder is not trained on all pairs.
On a ScanNet++ scene with 1.45M vertices, the first decoding pass becomes 10.7 times slower (\cref{tab:ablation}~(b)).
The edge head takes almost all of this time because the number of pairs grows quadratically with the vertices of a cell.

\section{Conclusion and Limitations}
\label{sec:conclusion}
We presented \method, which generates a scene-scale low-poly mesh and a semantic feature for each face from posed multi-view images.
Its low-poly VAE encodes the vertices and edges in one latent on sparse voxels, so that a single flow generates both.
For scenes, the flow runs with MultiDiffusion on cells, and the decoder joins adjacent cells at shared stitch vertices.
\method reconstructs objects with accuracy competitive with two-stage pipelines and scenes with accuracy on par with or better than them.
Since the decoder predicts the edges directly from coarse to fine, \method obtains the mesh of an object from its latent an order of magnitude faster than methods that derive the connectivity from a surface field.
With face features generated by a second flow, it also outperforms existing methods in semantic segmentation on ScanNet++ and City blocks.
A limitation of \method is that it cannot control the distribution of vertices over a scene, for example to spend more vertices on a region of interest.
Small holes can also remain on floors and walls along the boundaries between cells.
Finally, the semantic features are learned only from object and class names, so they do not distinguish attributes such as materials.

\section*{Acknowledgments}
This paper is based on results obtained from a project, JPNP20017, commissioned by the New
Energy and Industrial Technology Development Organization (NEDO). We would like to thank members of Preferred
Networks for their helpful discussions. We also would like to thank cluster team members for
infrastructure support.
{
    \small
    \bibliographystyle{ieeenat_fullname}
    \bibliography{main}
}

  \clearpage
\maketitleappendix
\appendix

\section{Low-poly details}
\label{sec:suppl-impl}
This section describes the low-poly mesh generation. The semantic VAE and the semantic flow of \cref{sec:method-seg} are described in \cref{sec:suppl-seg}.
\subsection{VAE}
\label{sec:suppl-vae}
The VAE of \cref{sec:method-vae} has the encoder $\mathcal{E}_{\mathrm{lp}}$ and the decoder $\mathcal{D}_{\mathrm{lp}}$. $\mathcal{E}_{\mathrm{lp}}$ consists of two encoders with the same architecture. The shape encoder encodes the flexible dual grid of TRELLIS.2~\cite{xiang2026native}, and the field encoder encodes the BDF $B$ and the edge field $\Phi$ (\cref{sec:method-vae}). Their outputs are concatenated into $\mathbf{z}_{\mathrm{lp}}$. $\mathcal{D}_{\mathrm{lp}}$ recovers the pyramid of vertex voxels and edges from $\mathbf{z}_{\mathrm{lp}}$. The experiments use two VAEs with this architecture, one for the objects and one for the scenes.

\paragraph{Encoders.}
Both encoders have the architecture of the shape encoder of TRELLIS.2, which consists of sparse ConvNeXt blocks with 64 to 1024 channels and four $2\times$ downsamplings. Both are initialized from the pretrained weights of this encoder and are trained with the decoder. The shape encoder takes the flexible dual grid as in TRELLIS.2 and outputs its posterior mean without a KL term. The field encoder takes the 6-channel concatenation of $B$ and $\Phi$ on each voxel of the dual grid. Both fields are functions of the barycentric coordinates $(w_1,w_2,w_3)$ of a surface point $\mathbf{p}$ in its triangle (\cref{sec:method-vae}). The BDF is $B(\mathbf{p})=\max(w_1,w_2,w_3)$, and the edge field is $\Phi(\mathbf{p})=1-3\min(w_1,w_2,w_3)$. Each voxel has three axis-aligned grid edges of the dual grid. For each grid edge, one channel of $B$ and one of $\Phi$ hold the field at the point where the grid edge crosses the mesh surface. The field is averaged if the grid edge crosses the mesh surface more than once and is 0 if it does not cross it. As in MeshBDF~\cite{song2026meshbdf}, $B$ is rescaled to $[0,1]$ and set to 1 on a grid edge matched to a mesh vertex. Both encoders output 32 channels. Unlike the shape encoder, the field encoder outputs the mean and the variance of its posterior and is trained with a KL term. Each output is standardized with fixed statistics before the concatenation into the 64-channel $\mathbf{z}_{\mathrm{lp}}$.

\paragraph{Decoder.}
\begin{figure*}[t]
  \centering
  \includegraphics[width=\textwidth]{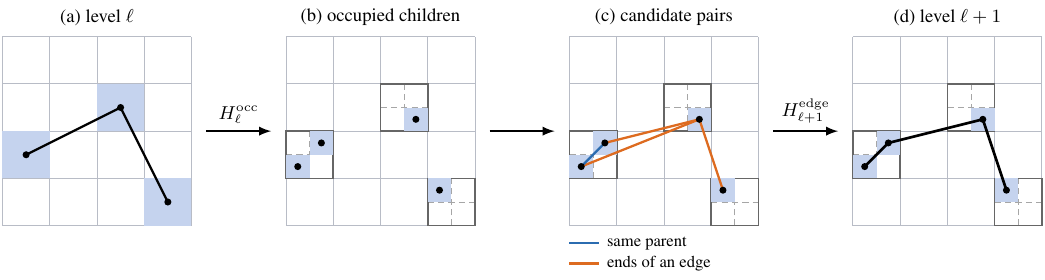}
  \caption{\textbf{One level of the coarse-to-fine decoder $\mathcal{D}_{\mathrm{lp}}$}, drawn in 2D. (a) Level $\ell$ has the voxels that contain vertices and the predicted edges $\hat{E}_\ell$. (b) $H^{\mathrm{occ}}_\ell$ predicts which children of each voxel contain vertices. (c) The candidate pairs of level $\ell+1$ join two children of one voxel (blue) or children of the two ends of an edge in $\hat{E}_\ell$ (orange). (d) $H^{\mathrm{edge}}_{\ell+1}$ keeps the candidates with a positive logit as the edges of level $\ell+1$.}
  \label{fig:supp-decoder}
\end{figure*}

$\mathcal{D}_{\mathrm{lp}}$ predicts the vertices and edges directly from $\mathbf{z}_{\mathrm{lp}}$. It reverses the construction of the pyramid in \cref{sec:method-vae}. Starting from the voxels of $\mathcal{S}$, each level subdivides the occupied voxels by $2\times$ and predicts the edges among the new voxels.
The decoder is a Transformer of width 768 with 12 heads and rotary position embeddings. The five levels of the pyramid have 16, 6, 6, 6, and 6 blocks. 
After the blocks of each level $\ell$, the edge head $H^{\mathrm{edge}}_\ell$ scores the candidate pairs of the voxels of this level, and the occupancy head $H^{\mathrm{occ}}_\ell$ predicts the children that contain vertices (\cref{fig:supp-decoder}).
The candidate pairs of level $\ell+1$ join two children of one voxel or children of the two ends of an edge in $\hat{E}_\ell$.
The edge head has width 256. It projects the token feature of each voxel $u$ to $\mathbf{s}_u$ and computes the logit of a pair of voxels $u$ and $v$ at positions $\mathbf{p}_u$ and $\mathbf{p}_v$ as
\begin{equation}
s_{uv}=\mathrm{MLP}\big(W_r\mathbf{r}_{uv}+W_1(\mathbf{s}_u+\mathbf{s}_v)+W_2(\mathbf{s}_u\odot\mathbf{s}_v)\big),
\end{equation}
where $\mathbf{r}_{uv}$ holds one rotary inner product~\cite{su2024roformer} for each of the 3 axes and 32 frequencies, which depends on the positions of $u$ and $v$ only through $\mathbf{p}_v-\mathbf{p}_u$. The logit is thus symmetric in $u$ and $v$.
To reduce missed edges, two vertices connected through two predicted edges are also added as a candidate pair. The face threshold $\tau_f$ of \cref{sec:method-vae} is 0.4 for objects and 0.2 for scenes.
In training, the ground-truth vertex voxels of each level are the targets of $H^{\mathrm{occ}}_\ell$ and are also passed to the next level in place of the predictions (teacher forcing). To bring training closer to inference, for half of the objects, the candidate pairs of each level are built from the edges that the decoder predicts at the coarser level. The vertex voxels stay the ground-truth ones.

In the scene VAE, the decoder also predicts the stitch vertices of \cref{sec:method-scene}. A stitch vertex lies in a finest-level voxel next to a cell face. To see the surface beyond the cell faces, the scene VAE takes an extended cell as input. An extended cell adds one latent, or 16 vertex voxels, to each side of the cell, so it has $34^3$ latents and $544^3$ vertex voxels. For each of these voxels, the stitch-vertex head predicts whether it holds a stitch vertex. The head is a layer normalization followed by a linear layer. This prediction needs the positions of the cell faces. The encoder sees only the local surface through the flexible dual grid, $B$, and $\Phi$, so $\mathbf{z}_{\mathrm{lp}}$ carries no information on where the cell faces are. The decoder therefore takes these positions as an additional input. Before the blocks of each level, a learned embedding is added to every token within one voxel of a cell face, on either side of the face. Each level has six embeddings, one for each of the three axes of the cell faces and each of the two sides of a face, and a token next to several faces receives their sum. The embeddings are initialized to zero, so they do not change the decoder at the start of the fine-tuning.
At inference, the second pass of \cref{sec:method-scene} decodes each cell with the merged stitch vertices fixed. To train the decoder for this input, the ground-truth stitch vertices on each cell face are given to it as ordinary vertices with probability 0.5. The decoder then learns to connect the mesh of the cell to the given stitch vertices.

\paragraph{Optimization.}
The loss weights are $\lambda_f=0.1$ and $\lambda_{\mathrm{KL}}=10^{-6}$. We train with AdamW (learning rate $10^{-4}$, weight decay 0.01) on 16 meshes per GPU and augment the meshes with random rotations and reflections from the 48 symmetries of the cube. On 16 H100 GPUs, training takes about 3.5 days for each of the two VAEs.

\paragraph{Training data.}
The VAE before the fine-tuning for stitch vertices (\cref{sec:method-scene}), which is used for the Toys4K evaluation, is trained for 80k steps on low-poly meshes of Objaverse~\cite{deitke2023objaverse} objects with at most 20,000 vertices and on City-block cells. The VAE fine-tuned for stitch vertices (\cref{sec:method-scene}) is fine-tuned from this VAE for 35k steps on extended cells of Objaverse objects, City-block cells, and 3D-FRONT~\cite{fu20213dfront} cells. 

\subsection{Flow}
The flow has the architecture of the shape flow of T3lescope~\cite{noguchi2026t3lescope} and differs only in the number of latent channels, 64 for $\mathbf{z}_{\mathrm{lp}}$ instead of 32 for $\mathbf{z}_{\mathrm{dense}}$. We train with AdamW (learning rate $5\times10^{-5}$, betas $(0.9,0.95)$, weight decay 0.01), 8 samples per GPU, uniform timesteps, and a condition dropout of 0.1 for classifier-free guidance.

We train three flows from the shape flow of T3lescope, one for the objects, one for the City blocks, and one for the indoor scenes. The object flow is fine-tuned for 105k steps on low-poly meshes of Objaverse objects and City-block cells, with the latents of the VAE before the fine-tuning for stitch vertices. The City-block flow and the indoor flow are fine-tuned from an intermediate checkpoint of this flow for 25k steps each, on objects mixed with City-block cells or 3D-FRONT cells, with the latents of the VAE fine-tuned for stitch vertices. A scene cell is encoded in its extended cell, and only the latents inside the cell are used. On 16 H100 GPUs, training takes about 2.5 days for the object flow and about 1.5 days for each scene flow.

\subsection{Post-processing}
\label{sec:suppl-postproc}
\begin{table}[t]
  \centering
  \scriptsize
  \setlength{\tabcolsep}{2pt}
  \definecolor{rank1}{HTML}{FFB3B3}
  \definecolor{rank2}{HTML}{FFD9B3}
  \definecolor{rank3}{HTML}{FFFFB3}
  \begin{tabular}{lccccc!{\hspace{0.6em}}cc}
    \toprule
    Stage & \begin{tabular}[b]{@{}c@{}}Heur.\\post-\\proc.\end{tabular} & CD-$\ell_1$ $\downarrow$ & CD-$\ell_2$ $\downarrow$ & HD $\downarrow$ & NC $\uparrow$ & \#F & \begin{tabular}[b]{@{}c@{}}F\\Ratio\end{tabular} \\
     &  & {\scriptsize ($\times 10^{3}$)} & {\scriptsize ($\times 10^{4}$)} & {\scriptsize ($\times 10^{2}$)} &  &  &  \\
    \midrule
    Decoded faces & -- & 6.44 & 1.91 & 6.75 & 0.875 & 92k & 56.13 \\
    Second decode & -- & 5.91 & 1.70 & 6.72 & \textbf{0.917} & 2102 & 1.33 \\
    Both combined & \checkmark & 5.73 & 1.66 & 6.46 & 0.913 & 3082 & 1.74 \\
    Full post-processing & \checkmark & \textbf{5.60} & \textbf{1.49} & \textbf{5.87} & \textbf{0.917} & 2458 & 1.53 \\
    \bottomrule
  \end{tabular}
  \caption{\textbf{Ablation of the post-processing} on 500 Toys4K objects, all from the same generated latents. \emph{Full post-processing} adds to \emph{both combined} the removal of faces outside $\mathcal{S}$, non-manifold repair, the occupancy threshold and gap filling. \#F and F Ratio are medians; the rest are means. The best result in each column is in bold.}
  \label{tab:ablation-postproc}
\end{table}

The decoder tends to predict duplicate vertices in adjacent voxels, which multiplies the number of faces (\#F in the first row of \cref{tab:ablation-postproc}). We therefore apply NMS to the predicted vertices. It visits them in descending order of occupancy logit and keeps a vertex unless a kept vertex lies within a Chebyshev distance of 1 vertex voxel. Since the decoder has predicted the edges on all of these vertices, including the duplicates, we move the edges of each removed vertex to the kept vertex that replaces it. We denote the set of faces on these merged edges by $F_1$. However, in training, the decoder receives the ground-truth vertices at every level through teacher forcing. The decoding above runs on the decoder's own vertices instead, and its merged edges often form duplicate faces. We therefore decode $\mathbf{z}_{\mathrm{lp}}$ again with the vertices kept by NMS given as in teacher forcing, so that their voxels exist at every level and keep their positions. We denote the set of faces of this second decoding by $F_2$. It has fewer redundant faces than $F_1$ (second row of \cref{tab:ablation-postproc}) but can leave holes. We cover these holes with faces of $F_1$, adding a face of $F_1$ only if its centroid or the midpoint of one of its edges lies farther than 1 vertex voxel from every face of $F_2$. The combined faces improve CD and HD and keep the number of faces small (third row of \cref{tab:ablation-postproc}). The resulting mesh can still extend outside $\mathcal{S}$, miss parts of $\mathcal{S}$, and contain small holes and edges shared by more than two faces. The decoder can also miss vertices. We therefore repair both the vertices and the faces of the decoded mesh, which further lowers CD and HD (last row of \cref{tab:ablation-postproc}).

\paragraph{Vertex repair.}
Since the edge head scores only pairs of predicted vertices, a missed vertex loses all its edges. To recover such vertices, the first decoding keeps a voxel at every level if its occupancy logit exceeds $-1$ instead of $0$. However, the lowered threshold also adds vertices next to existing ones. We therefore keep a vertex added by the lowered threshold only if it lies more than 16 vertex voxels away from every other vertex. Likewise, to lose fewer edges, the second decoding keeps a candidate pair at the coarse levels if its logit exceeds $-1$ instead of $0$.

\paragraph{Face repair.}
The face repair runs four steps in this order. First, since $\mathcal{S}$ bounds where the surface can be, we remove a face if more than 10\% of its area (20\% on scenes) lies outside $\mathcal{S}$ dilated by 1 vertex voxel (16 on scenes). Second, gap filling covers the voxels of $\mathcal{S}$ that have no face with faces of $F_1\cup F_2$ whose scores lie between 0.005 and $\tau_f$. Third, at each edge shared by more than two faces, the non-manifold repair keeps the two faces that best continue each other as a sheet and removes the others unless the removal opens a hole. Fourth, loop closing fills each small hole with the triangulation that maximizes the product of the face scores, using only the triangles that the decoder scores.

\subsection{Scene mesh reconstruction}
\label{sec:suppl-scene-recon}
\paragraph{Flow matching with MultiDiffusion.}
We reconstruct the low-poly mesh of a scene on the sparse structure of T3lescope~\cite{noguchi2026t3lescope}, which reconstructs a dense mesh from posed images.
We use the cells of its finest level, which are 1\,m wide on ScanNet++ and 10\,m wide on City blocks.
A cell has $32^3$ latents and $512^3$ vertex voxels, so a vertex voxel is about 2\,mm on ScanNet++ and 2\,cm on City blocks.
MultiDiffusion runs the flow on these cells, which overlap by half with a stride of 16 latents, and averages the predictions in the overlapping regions with the weights of a Hann window.
At the border of the scene, a cell has no neighbor on some sides, so its Hann window is tapered only toward the sides where another cell overlaps it.
Each cell is conditioned on at most 64 image tiles (crops of the input images~\cite{noguchi2026t3lescope}) that T3lescope assigns to it.
Flow sampling uses 12 steps, a guidance scale of 2, and timesteps rescaled with a factor of 3.

\paragraph{Mesh decoding.}
The whole scene is too large for one pass of the decoder, so we decode each cell separately.
Since the decoder also predicts the stitch vertices, the meshes of the cells join into a single mesh (\cref{sec:method-scene}).
To predict consistent vertices on the cell faces, the decoder takes the extended cell of each cell.
As for objects, we decode each cell twice, and the two passes also handle the stitch vertices.
The first pass decodes every cell with the lowered threshold and the NMS of \cref{sec:suppl-postproc} and also predicts the stitch vertices on the cell faces.
Since the two cells on a face predict their stitch vertices separately, NMS in world coordinates merges the stitch vertices of all cells.
It ranks them by their stitch-vertex logit and suppresses a stitch vertex if a kept one lies within a Chebyshev distance of 1 vertex voxel.
The second pass decodes each cell again with its own kept vertices and the merged stitch vertices on its faces given, and the rest of the post-processing of \cref{sec:suppl-postproc} runs on each cell.
We then fill the large holes that remain in each cell, guided by the dense surface decoded from the latent $\mathbf{z}_{\mathrm{dense}}$ of T3lescope.
Where this surface is farther than 8 vertex voxels from our mesh, we add faces between the existing vertices.
Each cell then keeps its own vertices, the merged stitch vertices on its faces, and the edges and faces among these vertices.
Finally, the kept parts of all cells are joined, and coincident vertices and faces are merged.

\subsection{Low-poly baselines}
To our knowledge, no method reconstructs a low-poly mesh directly from multi-view images. We therefore compare against two-stage baselines. T3lescope first reconstructs a dense mesh from the same views, at a resolution of $1024^3$ on objects, and each baseline converts this mesh into a low-poly mesh. On scenes, the dense mesh is cut into non-overlapping cells, and each baseline converts every cell separately. Each baseline normalizes a cell by its own bounding box, as in its official code. Its output is placed back into the scene without stitching, and a cell on which it fails is left empty. We use the following baselines, with the settings of their official code unless noted.
\begin{itemize}
\item \textbf{QEM}~\cite{garland1997surface} simplifies a mesh by contracting edges in the order of a quadric error metric. We use the implementation of PyMeshLab with the target face count set to ours.
\item \textbf{MeshAnything V2}~\cite{chen2025meshanything} generates the faces of a mesh autoregressively, with a tokenization that shares vertices between adjacent faces to shorten the sequence.
\item \textbf{BPT}~\cite{weng2025scaling} shortens the token sequence of a mesh by blocked and patchified tokenization, so that an autoregressive model generates meshes with more faces from a point cloud. Its fp16 logits become NaN on 35 of the 500 Toys4K objects.
\item \textbf{TreeMeshGPT}~\cite{lionar2025treemeshgpt} generates the faces autoregressively from a point cloud, in the order of a tree that grows from the last face over adjacent triangles.
\item \textbf{Mesh Silksong}~\cite{song2025silksong} orders the vertices in layers by their graph distance from a start vertex and encodes the connectivity layer by layer, which keeps the generated mesh manifold. It takes a point cloud and fails on one Toys4K object with an error in its post-processing.
\item \textbf{FastMesh}~\cite{kim2026fastmesh} generates the vertices autoregressively from a point cloud and predicts all edges at once with a bidirectional Transformer. We use its V4K model, which is trained on meshes with up to 4,000 vertices.
\item \textbf{MeshFlow}~\cite{li2026meshflow} encodes the vertices and connectivity of a mesh into a set of latent tokens with a VAE and generates this latent from a point cloud with a flow model. We use its public model, which takes no vertex count.
\item \textbf{TriFlow}~\cite{li2026triflow} generates the latent of a nearest-vertex vector field on a sparse voxel grid with a flow model and extracts the mesh by clustering this field and simplifying it to a target face count. It takes the ground-truth face count on objects and its default of 4,000 faces per cell on scenes.
\item \textbf{LATO.2}~\cite{long2026lato2} generates a vertex latent on a sparse voxel grid with one flow model and the connectivity of the decoded vertices with a second flow model conditioned on these vertices and on a target vertex count. It takes the ground-truth vertex count clipped to $[200,5000]$ on objects and its default of 2,000 vertices per cell on scenes.
\item \textbf{MeshBDF}~\cite{song2026meshbdf} generates the latent of a barycentric dominance field on the sparse voxels of TRELLIS.2 with a flow model conditioned on the images and the shape latent, takes the vertices at its local maxima, and builds the faces by flood fill. We re-implement it on the pipeline of T3lescope. A VAE encodes the BDF into a latent, and the flow takes the views as in T3lescope and is initialized from the shape flow of T3lescope. We train a flow for the domain of each benchmark: objects for Toys4K, 3D-FRONT cells for ScanNet++, and City-block cells for City blocks. MeshBDF appears in two rows of \cref{tab:main-toys4k,tab:scene}, which use the same flow but different shape latents. The row in the upper block converts the dense mesh. Its shape latent is the dense mesh of each cell encoded by the shape encoder of TRELLIS.2, and its structure is the dual grid of this mesh. The row in the lower block does not use the dense mesh. Its shape latent is the latent generated by T3lescope, and its structure is decoded from this latent by the shape decoder of TRELLIS.2. On scenes, both rows take at most 64 views per cell, as T3lescope does.
\end{itemize}

\section{Segmentation details}
\label{sec:suppl-seg}
\subsection{Semantic VAE}
\label{sec:suppl-seg-vae}
The semantic VAE of \cref{sec:method-seg} has the encoder $\mathcal{E}_{\mathrm{seg}}$ and the decoder $\mathcal{D}_{\mathrm{seg}}$. $\mathcal{E}_{\mathrm{seg}}$ encodes a field of text embeddings on the surface of a cell into $\mathbf{z}_{\mathrm{seg}}$ on the voxels of $\mathcal{S}$, and $\mathcal{D}_{\mathrm{seg}}$ predicts the feature of any surface point from $\mathbf{z}_{\mathrm{seg}}$. We train one semantic VAE for ScanNet++ and one for City blocks, with the same architecture and losses.

\paragraph{Semantic field.}
Each face of a training mesh carries the text embedding of the name of its object. On ScanNet++, this name is the instance label of the object. On City blocks, it is one English phrase for each of the 54 element classes of the BIM model, such as ``mullion'', ``tactile paving'', and ``facade panel''. A name is embedded by the text encoder of dino.txt~\cite{jose2025dinotxt} with the template ``a photo of a $\langle$name$\rangle$.'', projected onto a fixed 128-dimensional PCA basis, and normalized. The basis is fitted on the embeddings of 20,910 object type names of an external scene dataset, not on either benchmark. Class names and other text queries are embedded in the same way. For the encoder, each voxel of the dual grid takes the embedding of the nearest face that touches it, and a voxel of an unlabeled face takes zero.

\paragraph{Encoder.}
$\mathcal{E}_{\mathrm{seg}}$ is the sparse convolutional texture encoder of TRELLIS.2~\cite{xiang2026native}, initialized from its pretrained weights, with the input layer replaced for the 128-channel field. Its 32-channel posterior gives $\mathbf{z}_{\mathrm{seg}}$. Like the low-poly VAE for scenes, it encodes an extended cell (\cref{sec:suppl-vae}), a cell with a halo of 16 voxels of the $512^3$ grid on each side ($544^3$ dual grid, $34^3$ latents).

\paragraph{Decoder.}
$\mathcal{D}_{\mathrm{seg}}$ does not read the mesh. A linear layer lifts $\mathbf{z}_{\mathrm{seg}}$ of the extended cell to width 512, and 8 Transformer blocks with full self-attention and 3D rotary position embeddings process these tokens. A query point is embedded from the token of the latent voxel that contains it, a Fourier encoding of its position within this voxel, and its normal, whose sign is ignored. The point then passes through two cross-attention layers to the tokens, without attention between points, and an MLP outputs its 128-dimensional feature. Since this feature depends only on the position and normal of the point, it can be decoded on any surface, including a generated mesh and a ground-truth mesh. The feature of a face is the mean of the normalized features of up to 64 points on it. The decoder has 32.1M parameters.

\paragraph{Losses.}
In training, the decoder predicts the feature of points sampled uniformly by area on the ground-truth faces of the extended cell, at most $2^{18}$ per batch. The main loss is the L1 distance between this feature and the embedding of the face, weighted by the area of the face. Two contrastive losses, InfoNCE~\cite{oord2018cpc} with a CosFace margin~\cite{wang2018cosface} and a sigmoid loss~\cite{zhai2023siglip}, pull each feature toward its own name and away from other names, including the words of the label-swap vocabulary below. A consistency loss pulls the features of the same object (class on City blocks) toward their mean direction. These three losses use up to 4,096 points per batch. The contrastive losses have a weight of 0.1 and a temperature of 0.05, the consistency loss a weight of 1, and the KL term a weight of $10^{-6}$.

\paragraph{Label swap.}
A VAE trained only on the names of its training data can learn a codebook of these names instead of carrying an arbitrary embedding. We therefore replace the name of each group with probability 0.5 by a random word of a vocabulary of 15,181 object names, in both the input field and the target. With the replacement, the VAE carries arbitrary words instead of overfitting to the training names: when the objects of ScanNet++ scenes are given random words of the vocabulary, it recovers these words on 99\% of the surface, against 9\% without the replacement.

\paragraph{Optimization and training data.}
We train with AdamW (learning rate $10^{-4}$, no weight decay, 500 warm-up steps), an EMA of 0.9999, 4 extended cells per GPU, and random rotations and reflections from the 48 symmetries of the cube, and we use the EMA weights. The ScanNet++ VAE is trained for 40k steps on cells of the 856 training scenes, 1\,m and 1.5\,m wide and rotated about the vertical axis in steps of $15^\circ$. The City-block VAE is trained for 25k steps on cells 5, 7, 10, and 14\,m wide of the 41 training blocks of the low-poly models. On 8 H100 GPUs, the ScanNet++ VAE takes about 6.5 hours and the City-block VAE about 6 hours.

\subsection{Semantic flow}
\label{sec:suppl-seg-flow}
The semantic flow is initialized from a multi-view version of the texture flow of TRELLIS.2, pruned to 15 Transformer blocks of width 1536 and fine-tuned to attend to the DINOv3~\cite{simeoni2025dinov3} and ConvNeXt features of 16 posed views. We remove the input channels of the shape latent, so the flow takes only the noisy $\mathbf{z}_{\mathrm{seg}}$ (\cref{sec:suppl-abl-seg}). Its targets are the posterior means of $\mathcal{E}_{\mathrm{seg}}$ on the central $32^3$ latents of the extended training cells. We train with AdamW (learning rate $10^{-4}$, betas $(0.9,0.95)$, weight decay 0.01), an EMA of 0.9999, random rotations and reflections about the vertical axis, and a condition dropout of 0.1 for classifier-free guidance. Each benchmark has its own flow, trained on the training cells of its VAE: on ScanNet++ for 40k steps with 4 cells per GPU on 8 H100 GPUs (about 9.5 hours), and on City blocks for 80k steps with 8 cells per GPU on 16 H100 GPUs (about 38 hours).

\subsection{Inference}
\label{sec:suppl-seg-inference}
\paragraph{Sampling.}
The semantic flow generates $\mathbf{z}_{\mathrm{seg}}$ on the voxels of $\mathcal{S}$ that the shape flow uses, with MultiDiffusion~\cite{bartal2023multidiffusion} on cells of $32^3$ latents with a stride of 16 and Hann blending, as for $\mathbf{z}_{\mathrm{lp}}$ (\cref{sec:method-scene}). Each cell is conditioned on 16 of the images that T3lescope~\cite{noguchi2026t3lescope} assigns to it, taken from the 32 input images on ScanNet++ and from the 256 on City blocks. Sampling uses 25 steps and a guidance scale of 3.

\paragraph{Labels.}
The face features of each cell, 1\,m wide on ScanNet++ and 10\,m wide on City blocks, are decoded from $\mathbf{z}_{\mathrm{seg}}$ of its extended cell on the generated mesh. A face takes the class whose text embedding has the highest cosine similarity to its feature, among the 100 classes of ScanNet++ or the 54 classes of City blocks. Every face receives a label.

\paragraph{GT geometry.}
The GT-geometry setting uses only the geometry of the ground-truth mesh, not its labels. $\mathcal{S}$ is obtained by voxelizing this mesh inside each cell, and the flow samples $\mathbf{z}_{\mathrm{seg}}$ on these voxels with the same images. On ScanNet++, the features are decoded at the vertices of the ground-truth mesh, with the area-weighted normals of their faces. On City blocks, they are decoded on its faces as above, but with up to 4,096 points per face instead of 64, since the faces of a BIM model are much larger.

\paragraph{Open-vocabulary queries.}
For \cref{fig:openvocab}, each face is scored by the cosine similarity of its feature to the query minus its highest similarity to the canonical negatives of LERF~\cite{kerr2023lerf} (``object'', ``things'', ``stuff'', and ``texture''), which are embedded like the query.
As in LangSplat~\cite{qin2024langsplat}, the scores are min-max normalized over the scene, and the faces above 0.85 form the mask. More interactive results for open-vocabulary queries are on the \href{https://pfnet-research.github.io/t3ssera/}{project page}.

\subsection{Evaluation}
\label{sec:suppl-seg-eval}
On both datasets, we follow the official ScanNet++ benchmark and sum the confusion matrices over the scenes before the mIoU is computed.
On ScanNet++, the official evaluator scores the top-1 label of every vertex of the ground-truth mesh against its possibly multiple ground-truth labels and excludes the vertices in regions that ScanNet++ anonymizes for privacy. With GT geometry, vertices that a method leaves unlabeled take the label of the nearest labeled vertex. With generated geometry, each vertex takes the label of the nearest point with a predicted label and counts as wrong if this point is farther than 10\,cm.
On City blocks, the ground truth is the BIM mesh with one of the 54 classes on each face. Since these faces are large, we score points sampled on them instead of the vertices, one per 0.01\,m$^2$ and at least one per face, each weighted by its share of the face area. Each point takes the label of the nearest predicted face and counts as wrong if this face is farther than 50\,cm. All methods are scored on the same region, the cells of our generated scene.

\subsection{Segmentation baselines}
\label{sec:suppl-seg-baselines}
On ScanNet++ with generated geometry, SAM~3~\cite{carion2026sam3} + voting gives each face of our generated mesh the majority label over the pixels where the face is visible, and Panoptic Lifting~\cite{siddiqui2023panoptic} queries its semantic field at each face center. PanSt3R~\cite{zust2025panst3r} scores 24.7 mIoU when its 2D labels are voted onto our mesh in the same way, compared with 19.8 with its own point map. For Dr.~Splat~\cite{jun2025drsplat}, we extract a mesh from the Gaussians by TSDF fusion. IGGT~\cite{li2025iggt} was trained on the ScanNet++ validation scenes, which include our 10 evaluation scenes.

On City blocks, all methods take the same 256 views, and the mesh-based baselines label our generated mesh. With GT geometry, faces that voting leaves unlabeled take the label of the nearest labeled face, as on ScanNet++. Since many of the raw BIM class names make poor text prompts, SAM~3 and Dr.~Splat are prompted with one to three common names per class, 72 in total (\eg, \emph{door} and \emph{shutter} for doors), and a class takes the highest score over its prompts. PanSt3R~\cite{zust2025panst3r} is fine-tuned on the City-block training scenes with semantic labels only, as one segment per class in each image. Its camera pose estimation fails at this scale (camera-center error of 35--51\,m), which explains its 0.1 mIoU in \cref{tab:seg}. Voting its 2D labels onto our mesh with the ground-truth poses instead gives 9.7 mIoU. PE3R~\cite{hu2025pe3r} and IGGT run out of memory with 256 views.

\ifdefined\qualgap\else\newlength{\qualgap}\fi\setlength{\qualgap}{2.0pt}
\ifdefined\qualcellw\else\newlength{\qualcellw}\fi
\providecommand{\qualfit}[2]{\sbox0{#2}\ifdim\wd0>#1\resizebox{#1}{!}{\usebox0}\else\usebox0\fi}
\begin{figure*}[p]
  \centering
  \scriptsize\sffamily
  \setlength{\qualcellw}{\dimexpr(\linewidth-6\qualgap)/7\relax}
  \setlength{\tabcolsep}{0.5\qualgap}
  \renewcommand{\arraystretch}{0}
  \begin{tabular}{@{}ccccccc@{}}
    \multicolumn{7}{@{}c@{}}{\includegraphics[width=\linewidth]{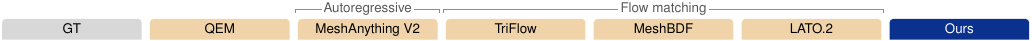}} \\[2pt]
    \includegraphics[width=\qualcellw]{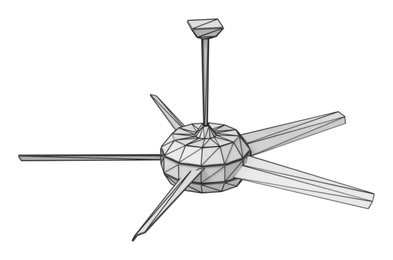} & \includegraphics[width=\qualcellw]{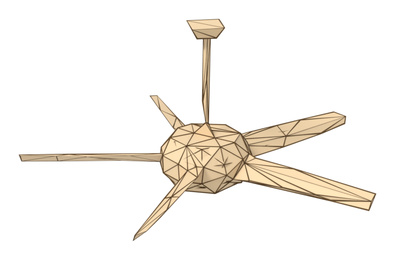} & \includegraphics[width=\qualcellw]{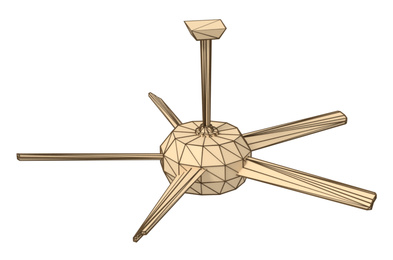} & \includegraphics[width=\qualcellw]{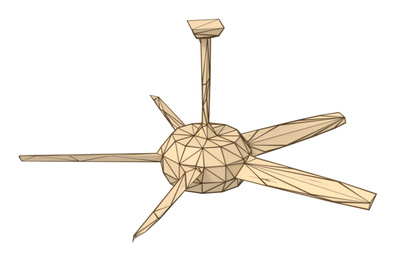} & \includegraphics[width=\qualcellw]{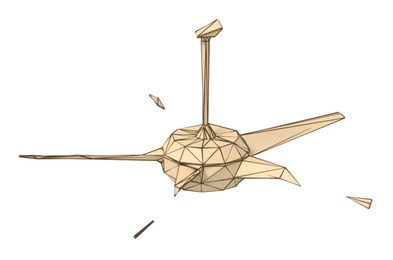} & \includegraphics[width=\qualcellw]{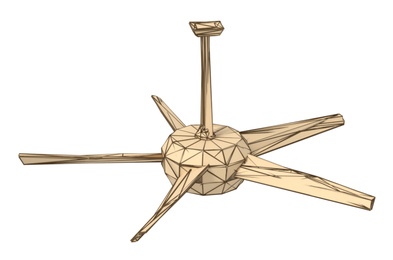} & \includegraphics[width=\qualcellw]{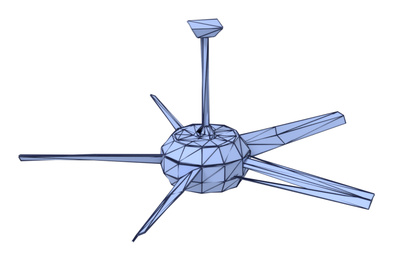} \\[1.5pt]
    \#F = 272 & \#F = 414 & \#F = 494 & \#F = 912 & \#F = 381 & \#F = 1166 & \#F = 414 \\[3pt]
    \includegraphics[width=\qualcellw]{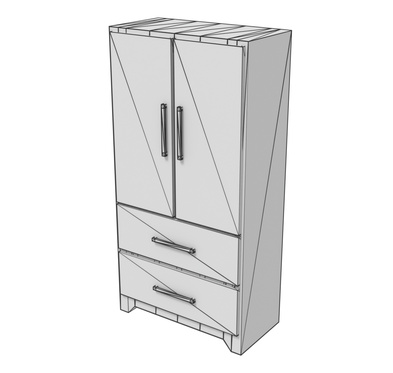} & \includegraphics[width=\qualcellw]{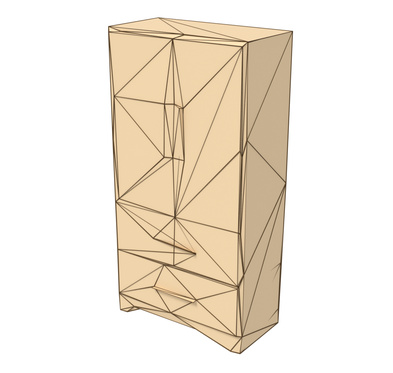} & \includegraphics[width=\qualcellw]{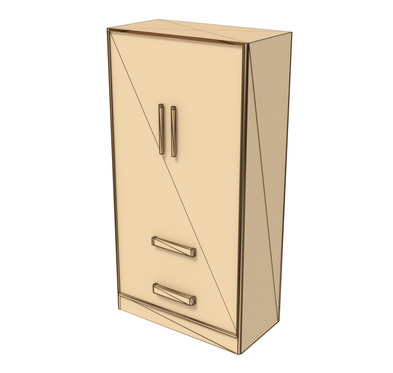} & \includegraphics[width=\qualcellw]{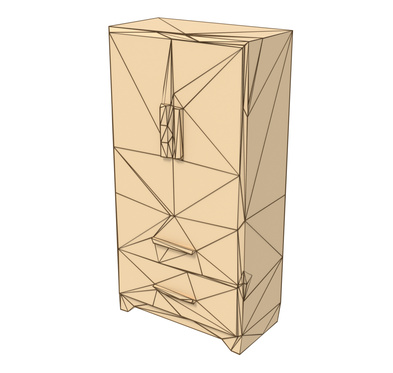} & \includegraphics[width=\qualcellw]{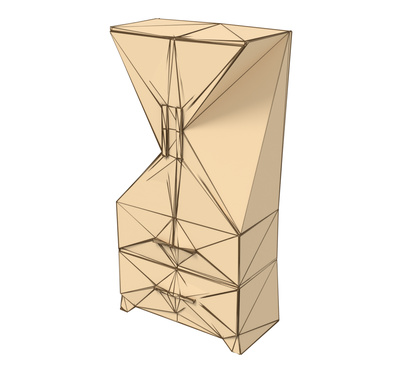} & \includegraphics[width=\qualcellw]{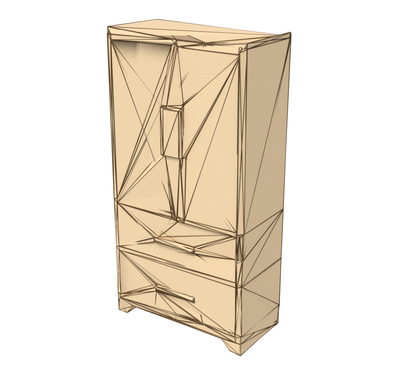} & \includegraphics[width=\qualcellw]{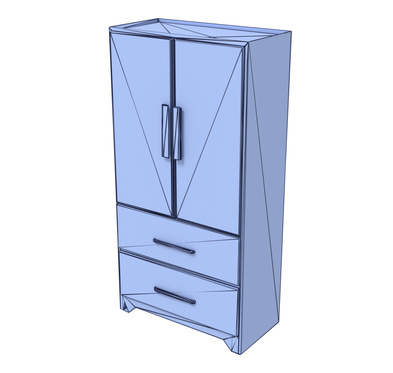} \\[1.5pt]
    \#F = 292 & \#F = 404 & \#F = 255 & \#F = 1203 & \#F = 1608 & \#F = 1785 & \#F = 405 \\[3pt]
    \includegraphics[width=\qualcellw]{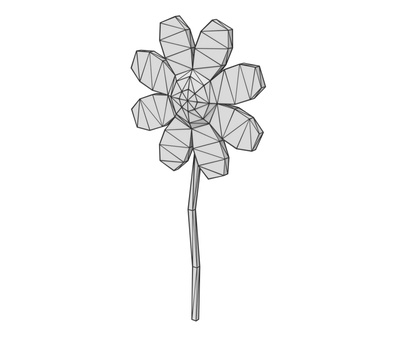} & \includegraphics[width=\qualcellw]{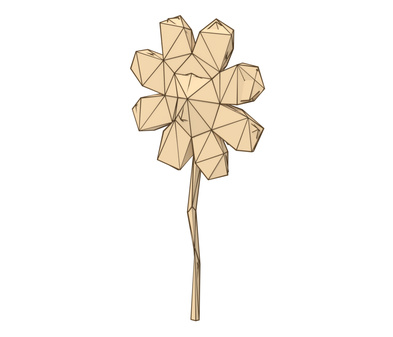} & \includegraphics[width=\qualcellw]{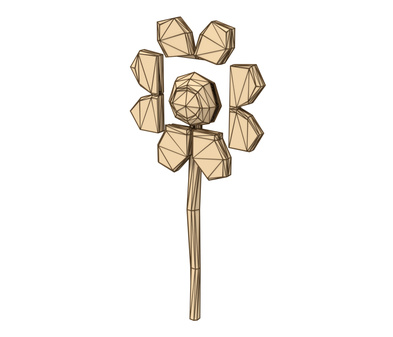} & \includegraphics[width=\qualcellw]{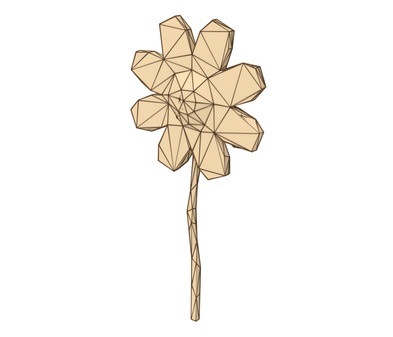} & \includegraphics[width=\qualcellw]{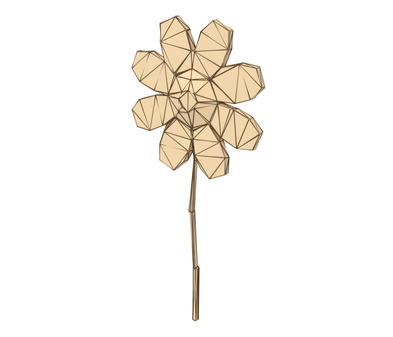} & \includegraphics[width=\qualcellw]{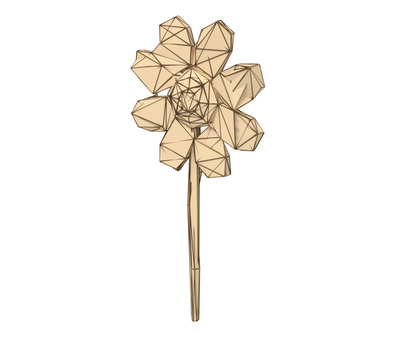} & \includegraphics[width=\qualcellw]{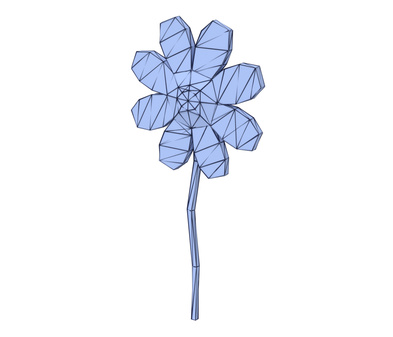} \\[1.5pt]
    \#F = 308 & \#F = 366 & \#F = 668 & \#F = 822 & \#F = 1699 & \#F = 1698 & \#F = 366 \\[3pt]
    \includegraphics[width=\qualcellw]{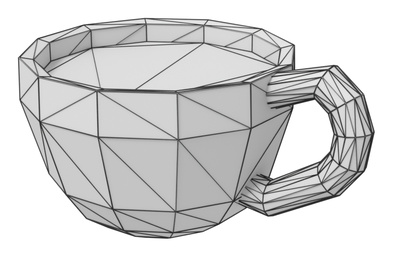} & \includegraphics[width=\qualcellw]{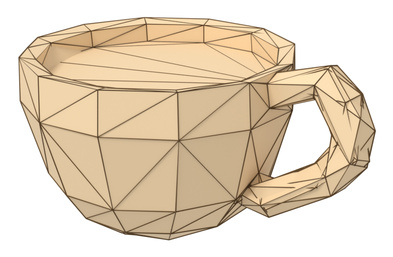} & \includegraphics[width=\qualcellw]{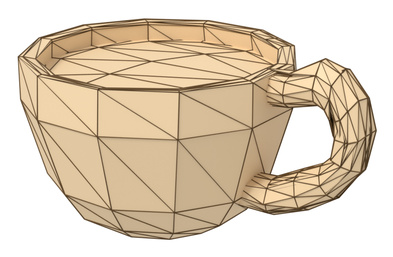} & \includegraphics[width=\qualcellw]{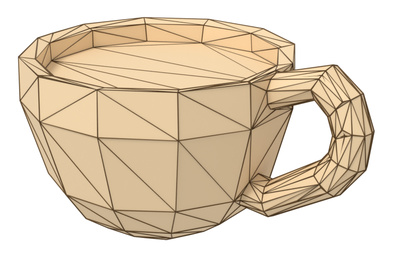} & \includegraphics[width=\qualcellw]{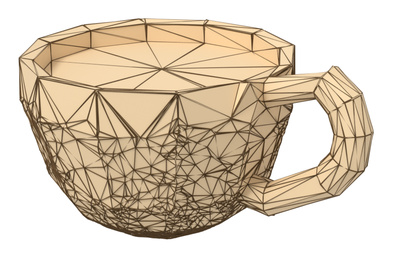} & \includegraphics[width=\qualcellw]{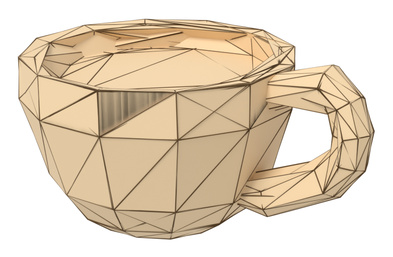} & \includegraphics[width=\qualcellw]{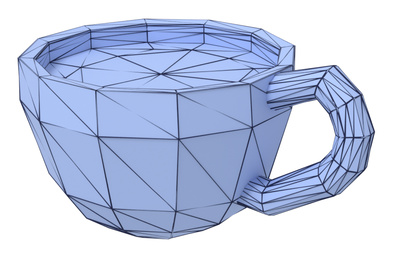} \\[1.5pt]
    \#F = 484 & \#F = 438 & \#F = 1326 & \#F = 886 & \#F = 6792 & \#F = 1287 & \#F = 438 \\[3pt]
    \includegraphics[width=\qualcellw]{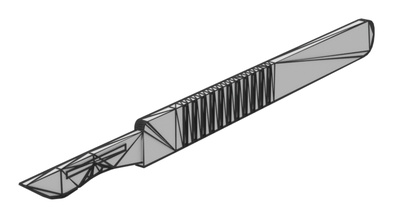} & \includegraphics[width=\qualcellw]{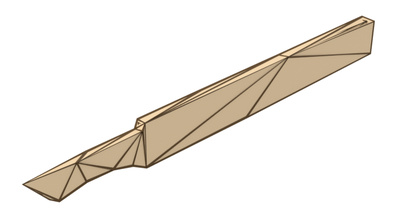} & \includegraphics[width=\qualcellw]{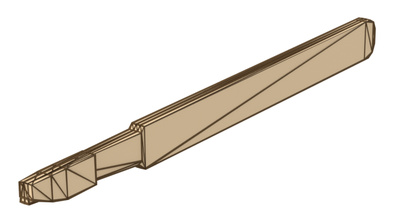} & \includegraphics[width=\qualcellw]{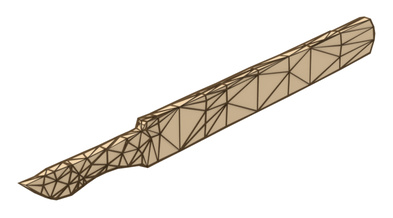} & \includegraphics[width=\qualcellw]{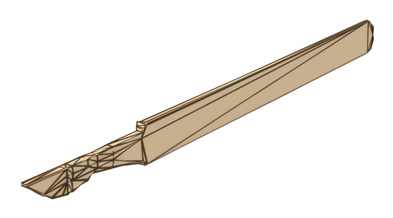} & \includegraphics[width=\qualcellw]{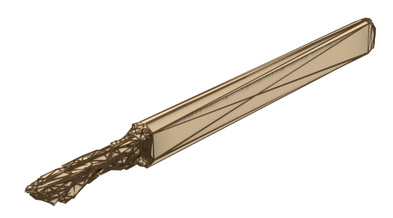} & \includegraphics[width=\qualcellw]{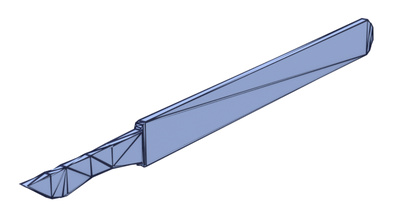} \\[1.5pt]
    \#F = 596 & \#F = 94 & \#F = 140 & \#F = 596 & \#F = 153 & \#F = 1751 & \#F = 94 \\[3pt]
    \includegraphics[width=\qualcellw]{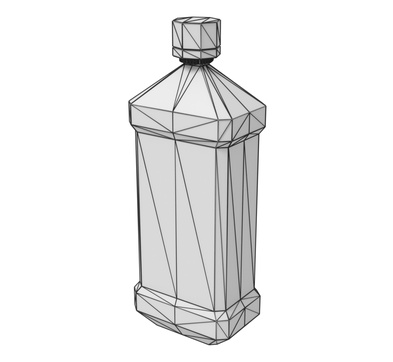} & \includegraphics[width=\qualcellw]{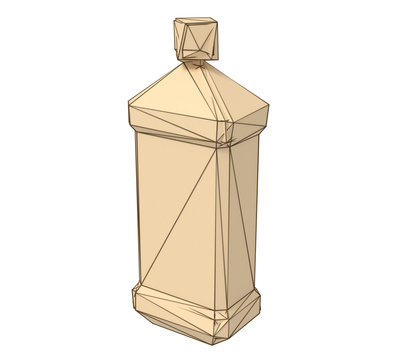} & \includegraphics[width=\qualcellw]{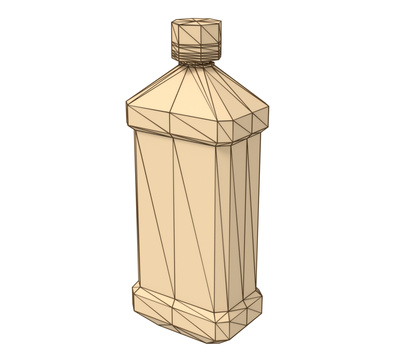} & \includegraphics[width=\qualcellw]{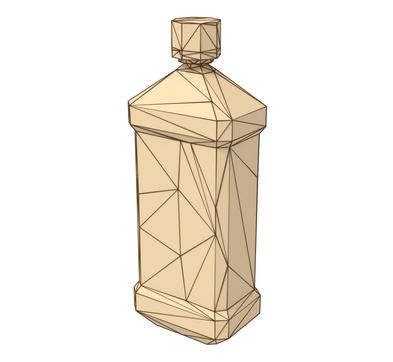} & \includegraphics[width=\qualcellw]{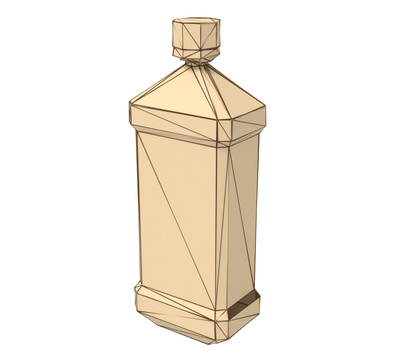} & \includegraphics[width=\qualcellw]{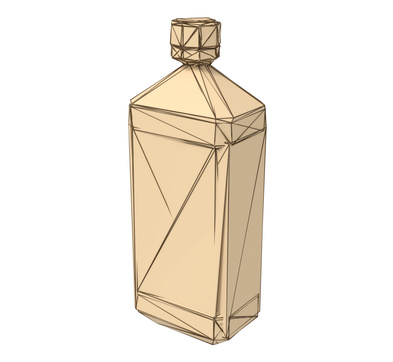} & \includegraphics[width=\qualcellw]{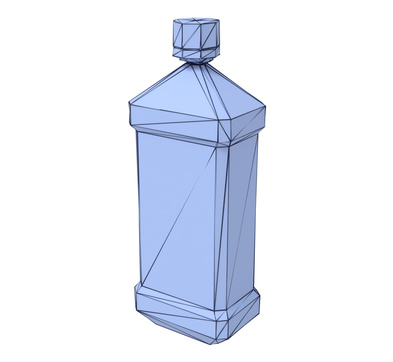} \\[1.5pt]
    \#F = 706 & \#F = 238 & \#F = 1050 & \#F = 706 & \#F = 482 & \#F = 2966 & \#F = 238 \\[3pt]
    \includegraphics[width=\qualcellw]{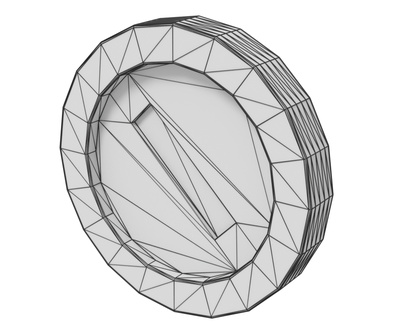} & \includegraphics[width=\qualcellw]{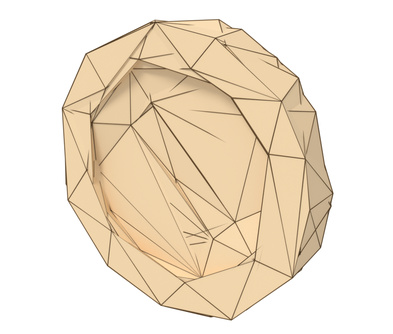} & \includegraphics[width=\qualcellw]{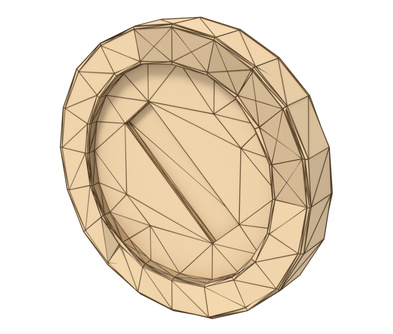} & \includegraphics[width=\qualcellw]{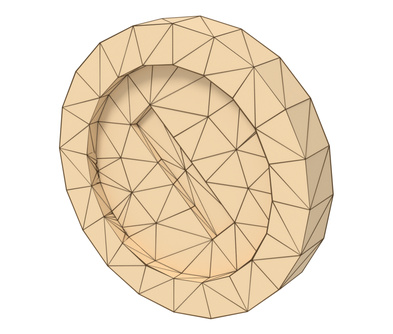} & \includegraphics[width=\qualcellw]{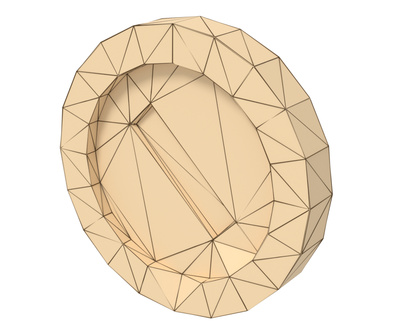} & \includegraphics[width=\qualcellw]{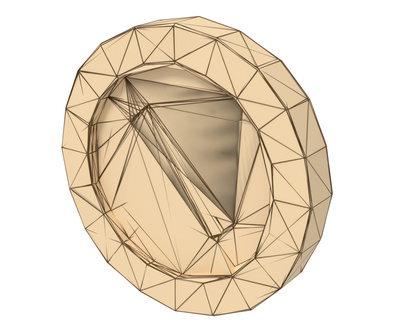} & \includegraphics[width=\qualcellw]{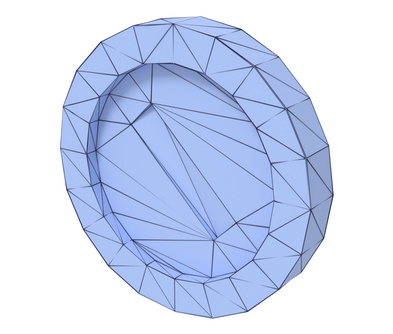} \\[1.5pt]
    \#F = 748 & \#F = 270 & \#F = 1043 & \#F = 914 & \#F = 593 & \#F = 2118 & \#F = 271 \\[3pt]
    \includegraphics[width=\qualcellw]{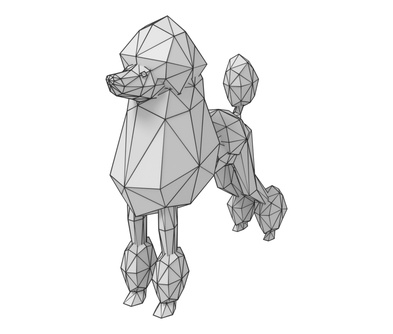} & \includegraphics[width=\qualcellw]{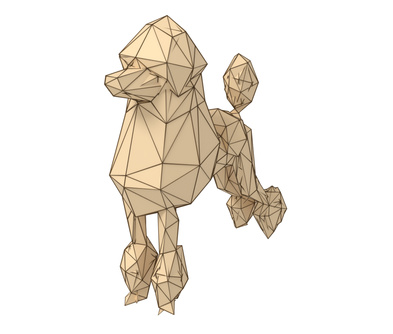} & \includegraphics[width=\qualcellw]{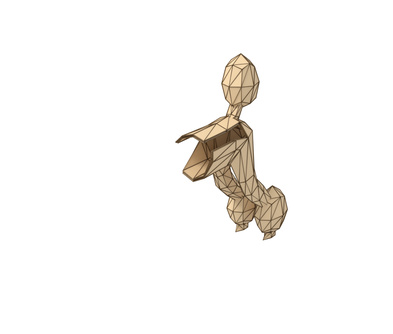} & \includegraphics[width=\qualcellw]{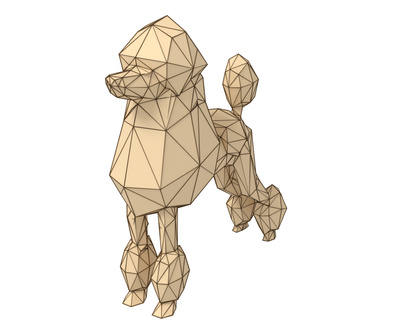} & \includegraphics[width=\qualcellw]{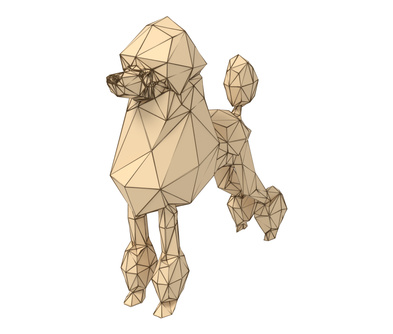} & \includegraphics[width=\qualcellw]{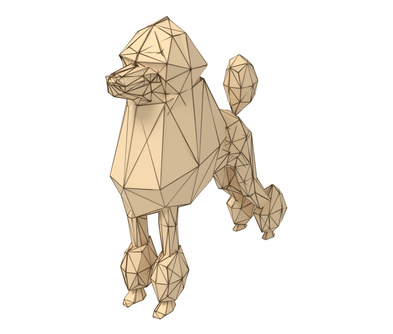} & \includegraphics[width=\qualcellw]{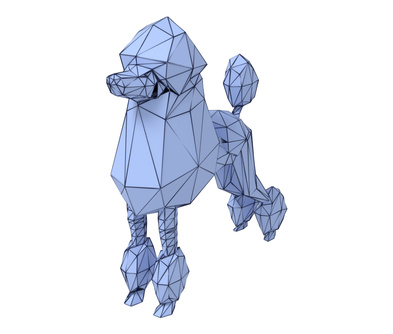} \\[1.5pt]
    \#F = 852 & \#F = 1006 & \#F = 769 & \#F = 2333 & \#F = 2519 & \#F = 2162 & \#F = 1006 \\[3pt]
  \end{tabular}
  \caption{\textbf{More qualitative comparisons on Toys4K.} MeshAnything V2, TriFlow, and LATO.2 convert the dense T3lescope mesh into a low-poly mesh, and QEM simplifies it to our face count. MeshBDF and ours generate the mesh from the images. Face counts are noted below each mesh.}
  \label{fig:qual-toys4k-random}
\end{figure*}
\begin{figure*}[p]
  \centering
  \scriptsize\sffamily
  \setlength{\qualcellw}{\dimexpr(\linewidth-6\qualgap)/7\relax}
  \setlength{\tabcolsep}{0.5\qualgap}
  \renewcommand{\arraystretch}{0}
  \begin{tabular}{@{}ccccccc@{}}
    \multicolumn{7}{@{}c@{}}{\includegraphics[width=\linewidth]{imgs/qual_toys4k_random/header.pdf}} \\[2pt]
    \includegraphics[width=\qualcellw]{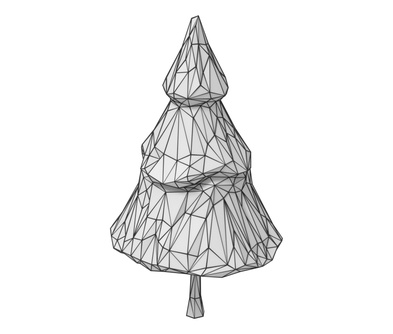} & \includegraphics[width=\qualcellw]{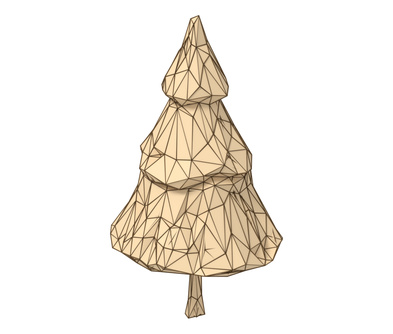} & \includegraphics[width=\qualcellw]{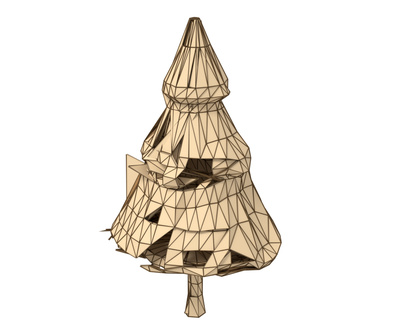} & \includegraphics[width=\qualcellw]{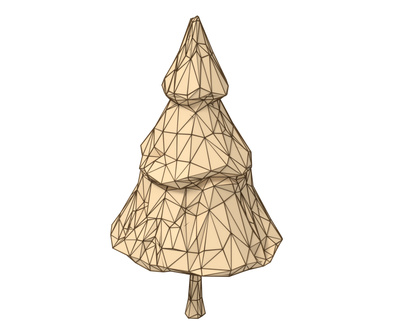} & \includegraphics[width=\qualcellw]{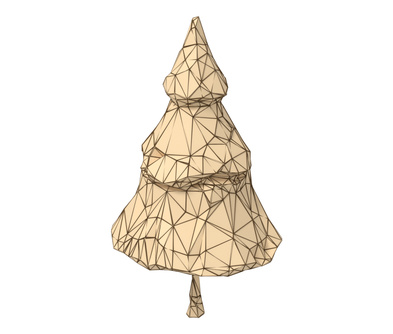} & \includegraphics[width=\qualcellw]{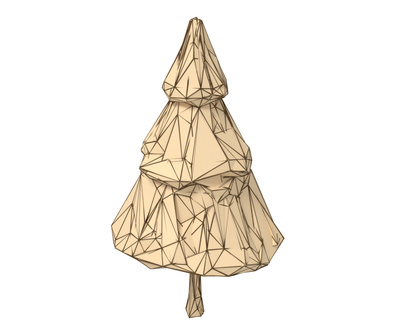} & \includegraphics[width=\qualcellw]{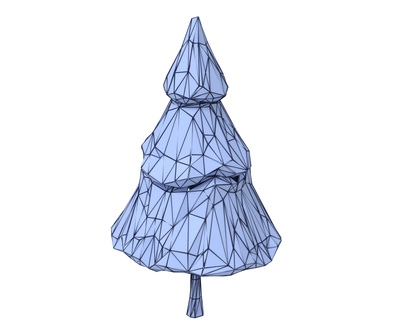} \\[1.5pt]
    \#F = 976 & \#F = 1582 & \#F = 2155 & \#F = 2222 & \#F = 2163 & \#F = 3263 & \#F = 1583 \\[3pt]
    \includegraphics[width=\qualcellw]{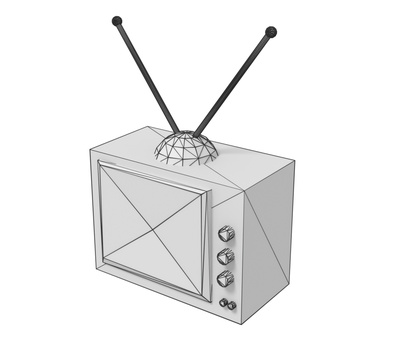} & \includegraphics[width=\qualcellw]{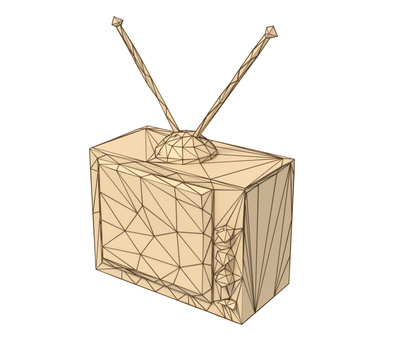} & \includegraphics[width=\qualcellw]{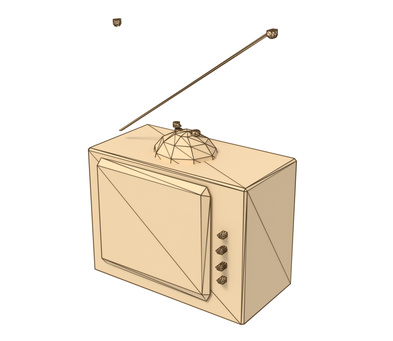} & \includegraphics[width=\qualcellw]{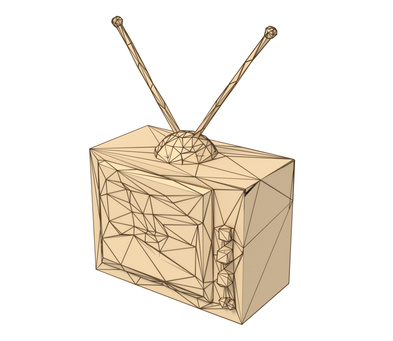} & \includegraphics[width=\qualcellw]{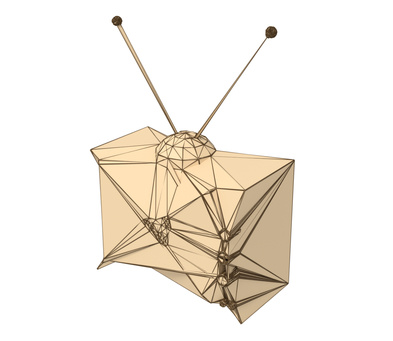} & \includegraphics[width=\qualcellw]{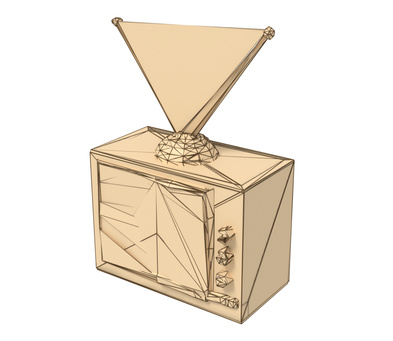} & \includegraphics[width=\qualcellw]{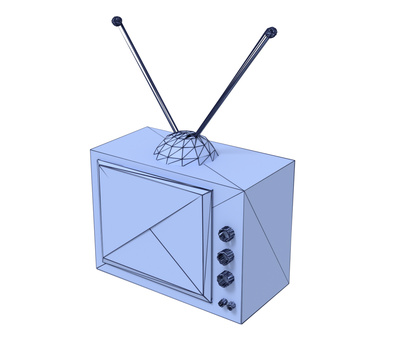} \\[1.5pt]
    \#F = 978 & \#F = 1740 & \#F = 898 & \#F = 1765 & \#F = 8779 & \#F = 1952 & \#F = 1741 \\[3pt]
    \includegraphics[width=\qualcellw]{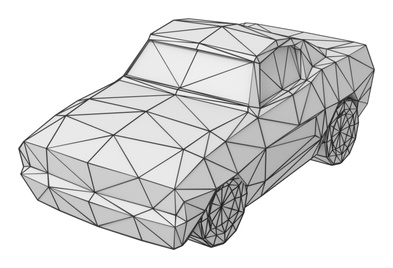} & \includegraphics[width=\qualcellw]{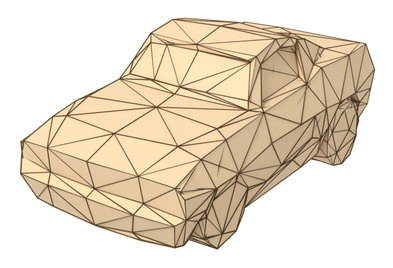} & \includegraphics[width=\qualcellw]{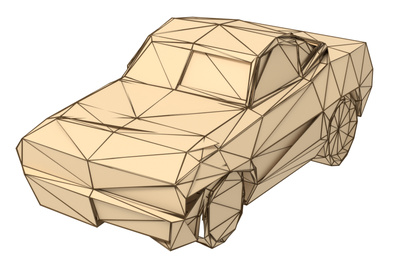} & \includegraphics[width=\qualcellw]{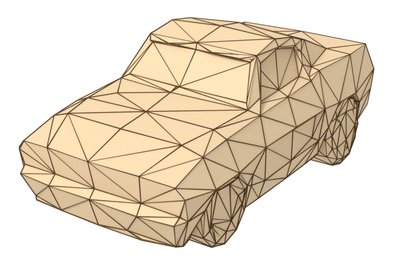} & \includegraphics[width=\qualcellw]{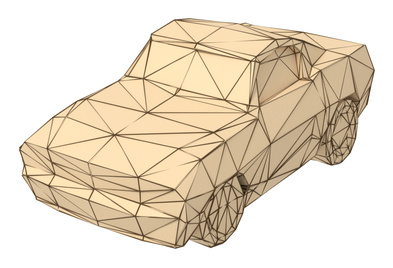} & \includegraphics[width=\qualcellw]{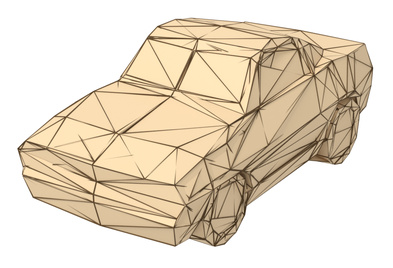} & \includegraphics[width=\qualcellw]{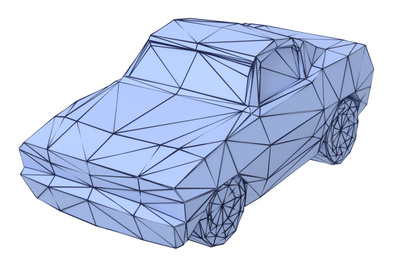} \\[1.5pt]
    \#F = 1014 & \#F = 1248 & \#F = 1867 & \#F = 1755 & \#F = 1093 & \#F = 2567 & \#F = 1248 \\[3pt]
    \includegraphics[width=\qualcellw]{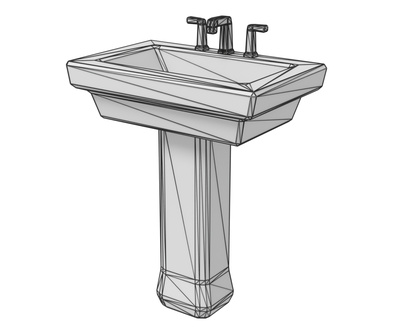} & \includegraphics[width=\qualcellw]{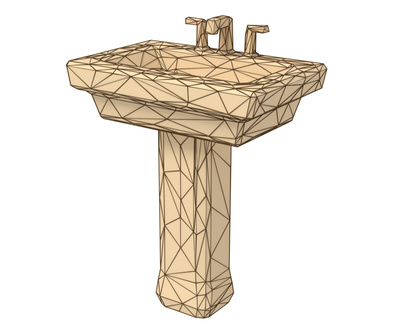} & \includegraphics[width=\qualcellw]{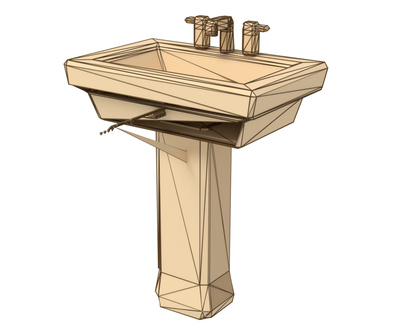} & \includegraphics[width=\qualcellw]{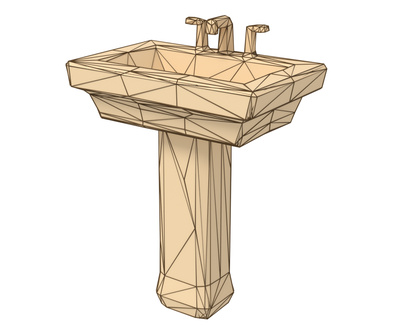} & \includegraphics[width=\qualcellw]{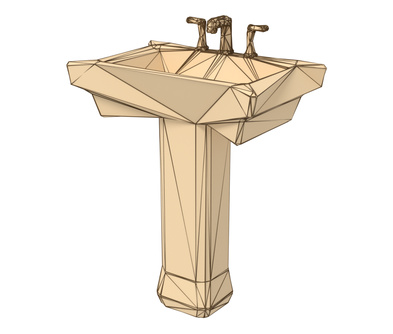} & \includegraphics[width=\qualcellw]{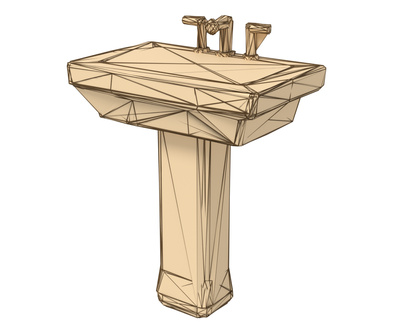} & \includegraphics[width=\qualcellw]{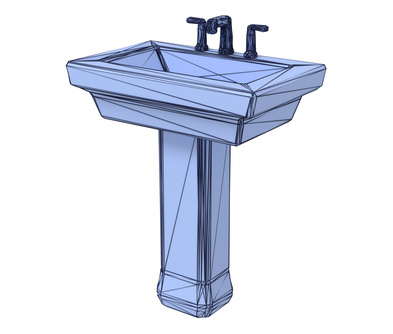} \\[1.5pt]
    \#F = 1070 & \#F = 2556 & \#F = 1596 & \#F = 1164 & \#F = 3396 & \#F = 3213 & \#F = 2556 \\[3pt]
    \includegraphics[width=\qualcellw]{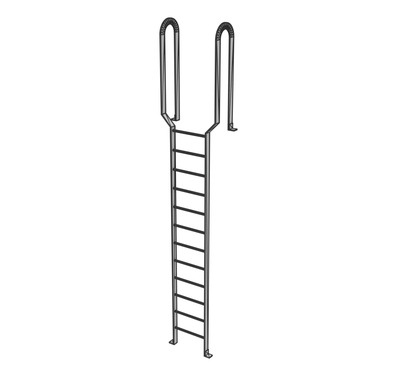} & \includegraphics[width=\qualcellw]{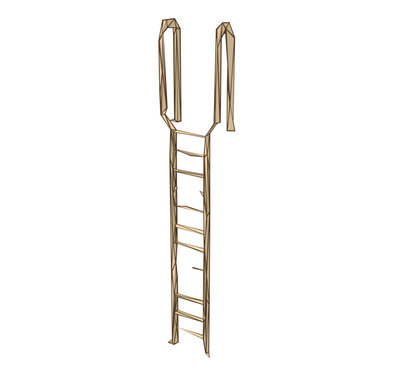} & \includegraphics[width=\qualcellw]{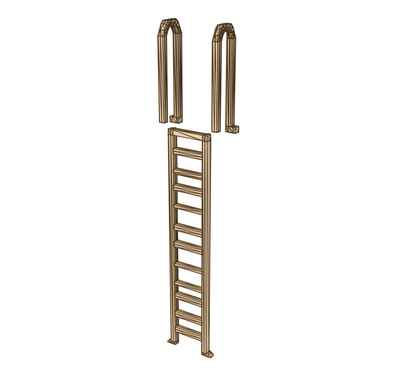} & \includegraphics[width=\qualcellw]{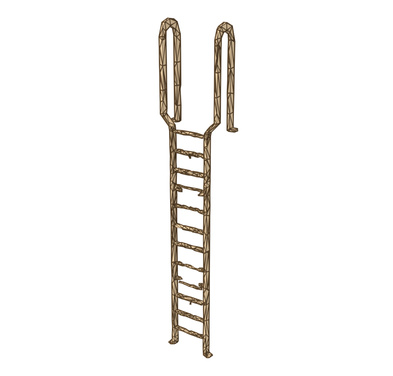} & \includegraphics[width=\qualcellw]{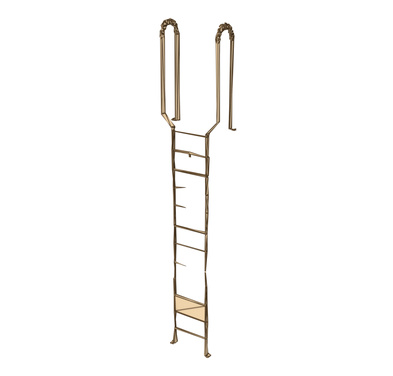} & \includegraphics[width=\qualcellw]{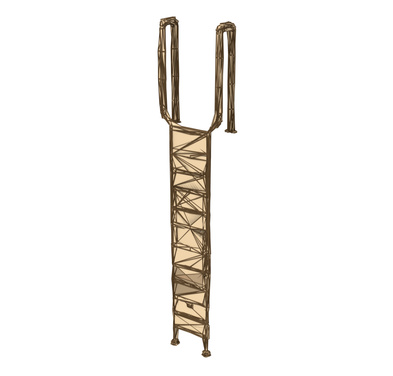} & \includegraphics[width=\qualcellw]{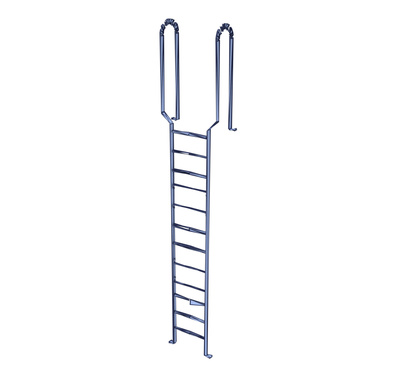} \\[1.5pt]
    \#F = 1896 & \#F = 292 & \#F = 829 & \#F = 1894 & \#F = 991 & \#F = 7186 & \#F = 292 \\[3pt]
    \includegraphics[width=\qualcellw]{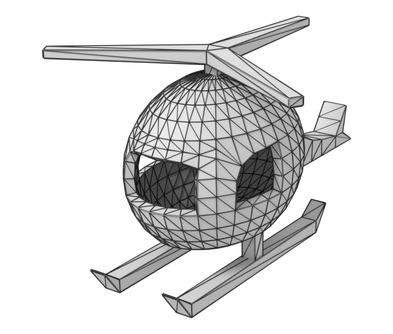} & \includegraphics[width=\qualcellw]{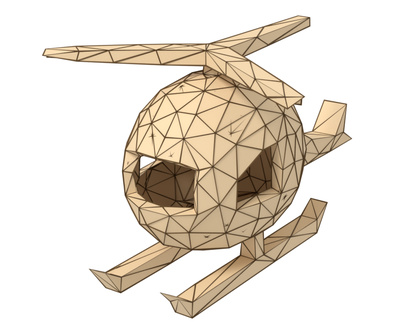} & \includegraphics[width=\qualcellw]{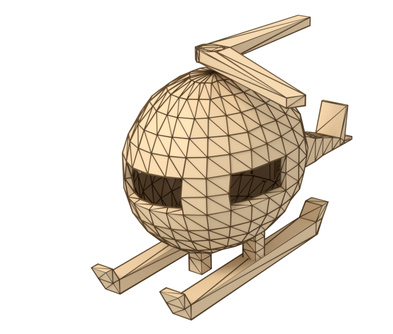} & \includegraphics[width=\qualcellw]{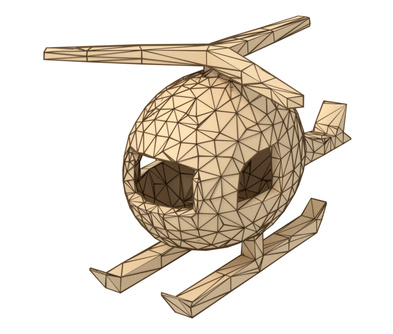} & \includegraphics[width=\qualcellw]{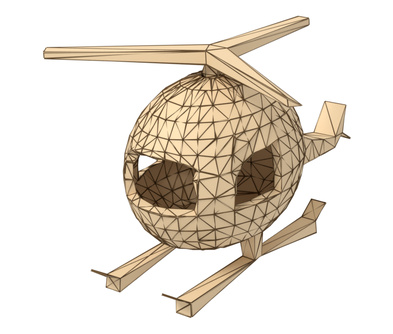} & \includegraphics[width=\qualcellw]{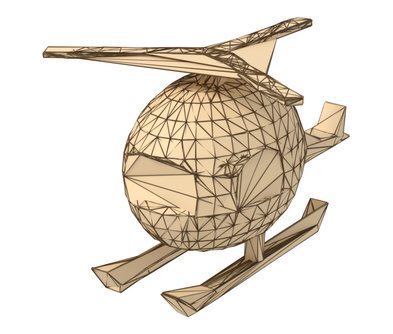} & \includegraphics[width=\qualcellw]{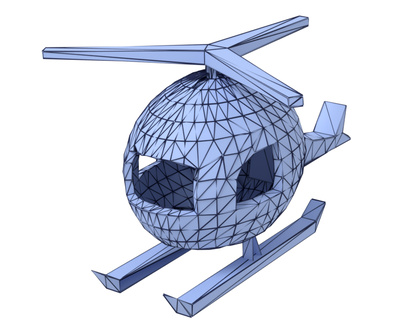} \\[1.5pt]
    \#F = 2120 & \#F = 2154 & \#F = 1776 & \#F = 13031 & \#F = 3262 & \#F = 5193 & \#F = 2154 \\[3pt]
    \includegraphics[width=\qualcellw]{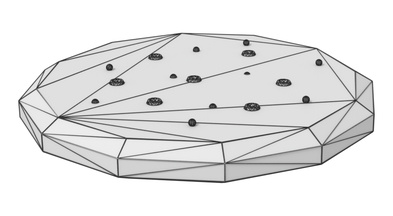} & \includegraphics[width=\qualcellw]{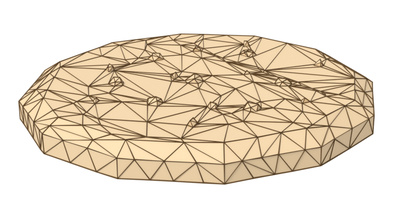} & \includegraphics[width=\qualcellw]{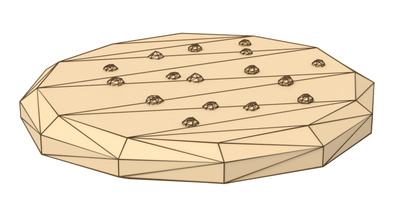} & \includegraphics[width=\qualcellw]{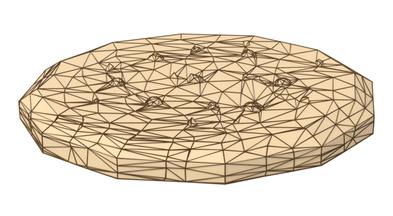} & \includegraphics[width=\qualcellw]{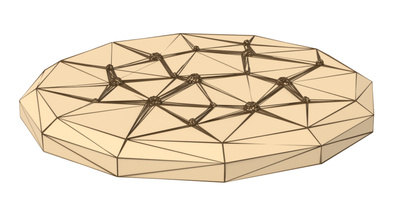} & \includegraphics[width=\qualcellw]{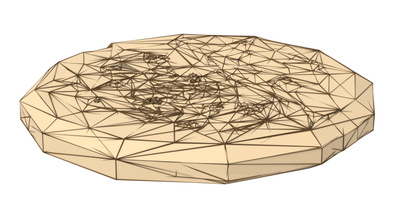} & \includegraphics[width=\qualcellw]{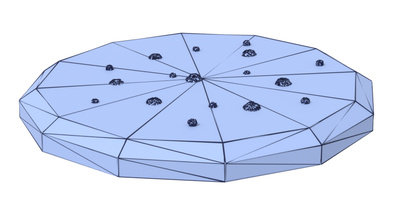} \\[1.5pt]
    \#F = 2404 & \#F = 1692 & \#F = 964 & \#F = 2462 & \#F = 18590 & \#F = 3683 & \#F = 1693 \\[3pt]
    \includegraphics[width=\qualcellw]{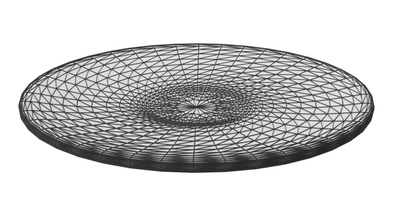} & \includegraphics[width=\qualcellw]{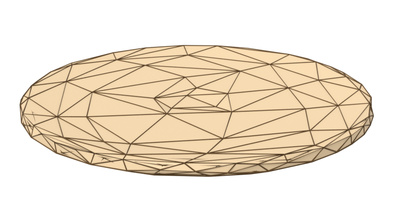} & \includegraphics[width=\qualcellw]{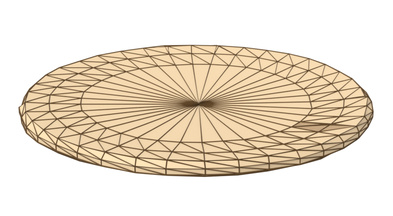} & \includegraphics[width=\qualcellw]{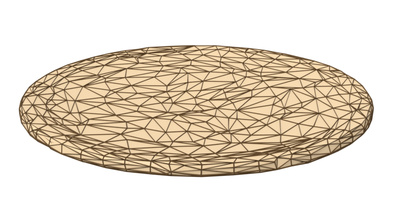} & \includegraphics[width=\qualcellw]{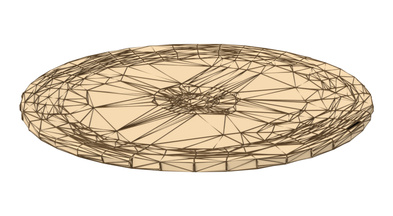} & \includegraphics[width=\qualcellw]{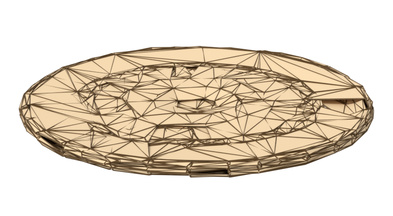} & \includegraphics[width=\qualcellw]{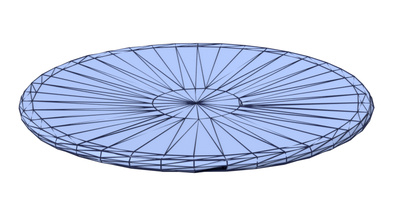} \\[1.5pt]
    \#F = 2720 & \#F = 650 & \#F = 666 & \#F = 2719 & \#F = 3217 & \#F = 4400 & \#F = 650 \\[3pt]
  \end{tabular}
  \caption{\textbf{More qualitative comparisons on Toys4K.} MeshAnything V2, TriFlow, and LATO.2 convert the dense T3lescope mesh into a low-poly mesh, and QEM simplifies it to our face count. MeshBDF and ours generate the mesh from the images. Face counts are noted below each mesh.}
  \label{fig:qual-toys4k-random-2}
\end{figure*}

\begin{figure*}[p]
  \centering
  \scriptsize\sffamily
  \hspace*{8pt}\includegraphics[width=\dimexpr\linewidth-8pt\relax]{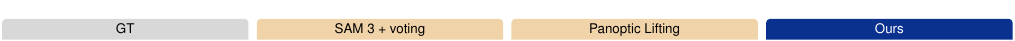}\par\vspace{1.5pt}
  \parbox{\linewidth}{\offinterlineskip
    \parbox[c]{8pt}{\hfill\rotatebox{90}{578511c8a9}\kern1.5pt}%
    \parbox[c]{\dimexpr\linewidth-8pt\relax}{\includegraphics[width=\dimexpr(\linewidth-6pt)/4\relax]{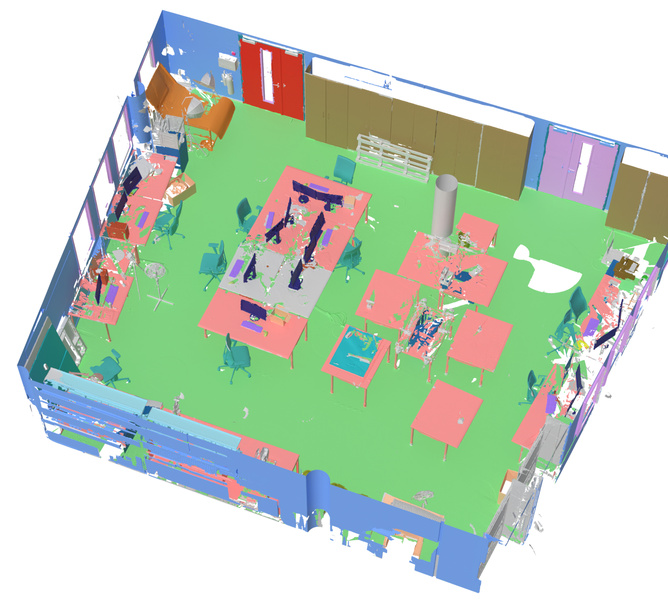}\hspace{2pt}\includegraphics[width=\dimexpr(\linewidth-6pt)/4\relax]{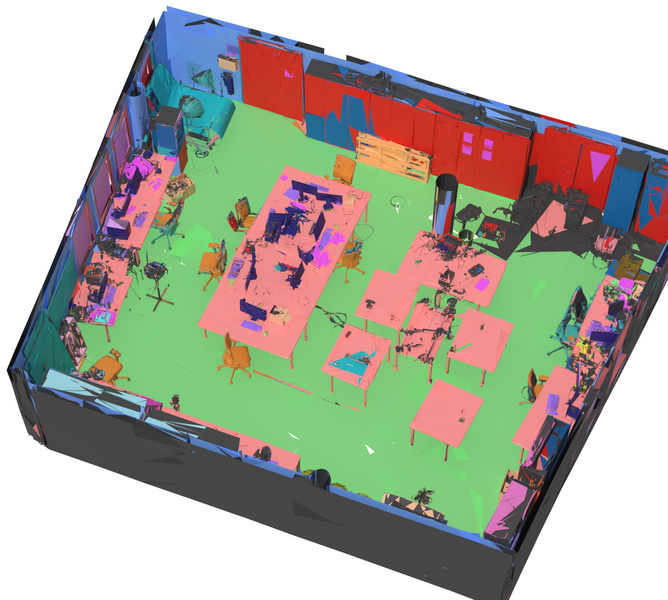}\hspace{2pt}\includegraphics[width=\dimexpr(\linewidth-6pt)/4\relax]{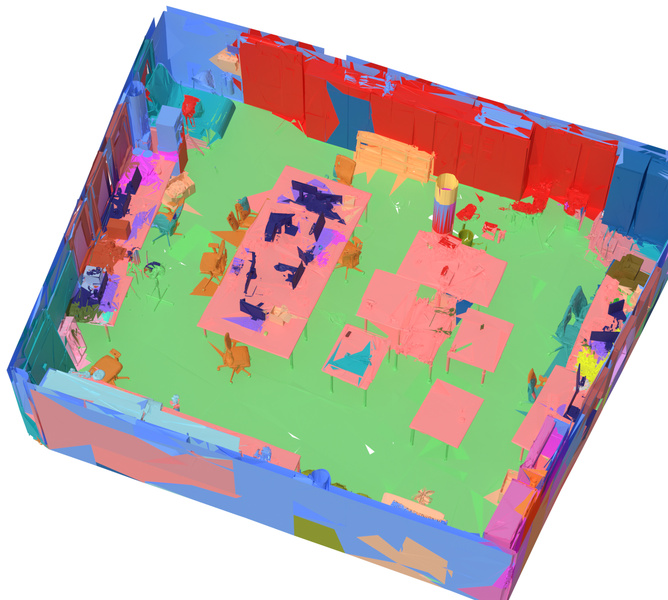}\hspace{2pt}\includegraphics[width=\dimexpr(\linewidth-6pt)/4\relax]{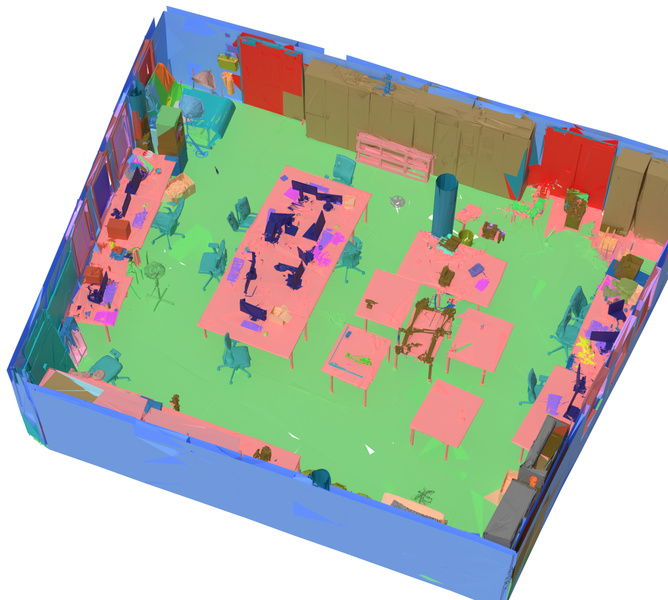}}\par\vspace{2pt}
    \parbox[c]{8pt}{\hfill\rotatebox{90}{bde1e479ad}\kern1.5pt}%
    \parbox[c]{\dimexpr\linewidth-8pt\relax}{\includegraphics[width=\dimexpr(\linewidth-6pt)/4\relax]{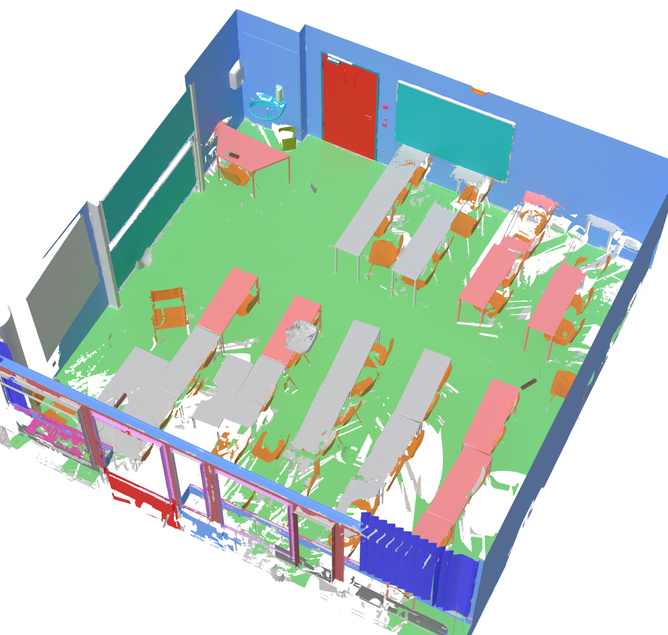}\hspace{2pt}\includegraphics[width=\dimexpr(\linewidth-6pt)/4\relax]{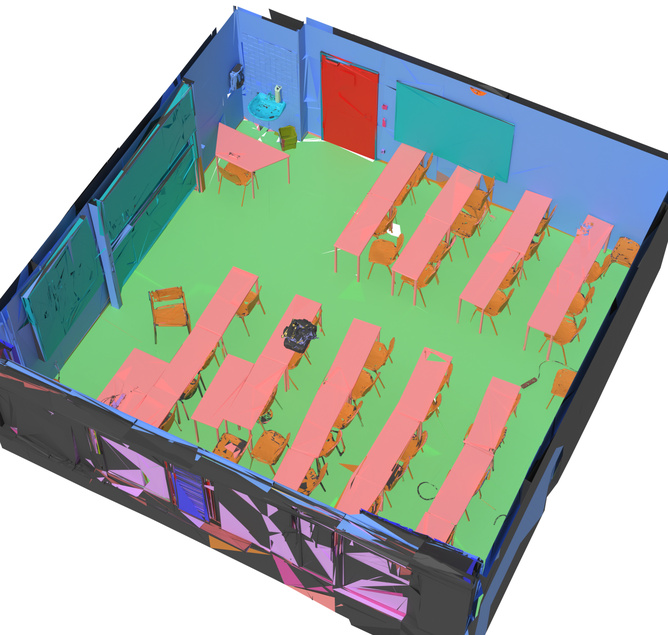}\hspace{2pt}\includegraphics[width=\dimexpr(\linewidth-6pt)/4\relax]{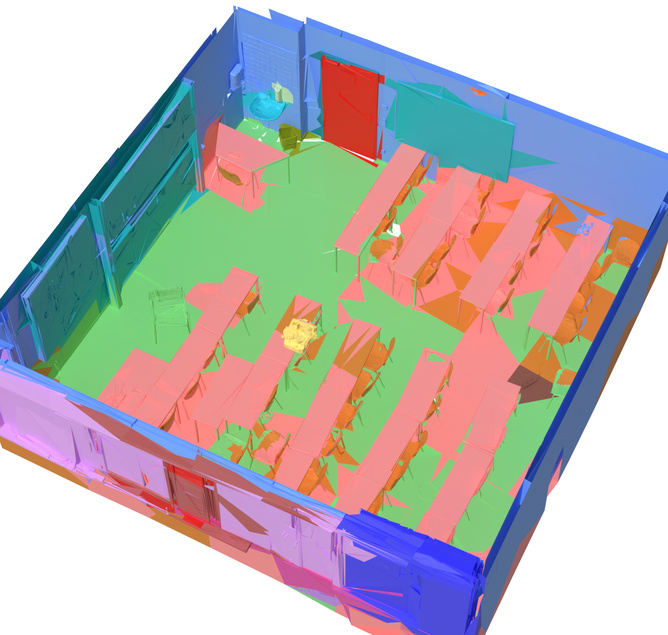}\hspace{2pt}\includegraphics[width=\dimexpr(\linewidth-6pt)/4\relax]{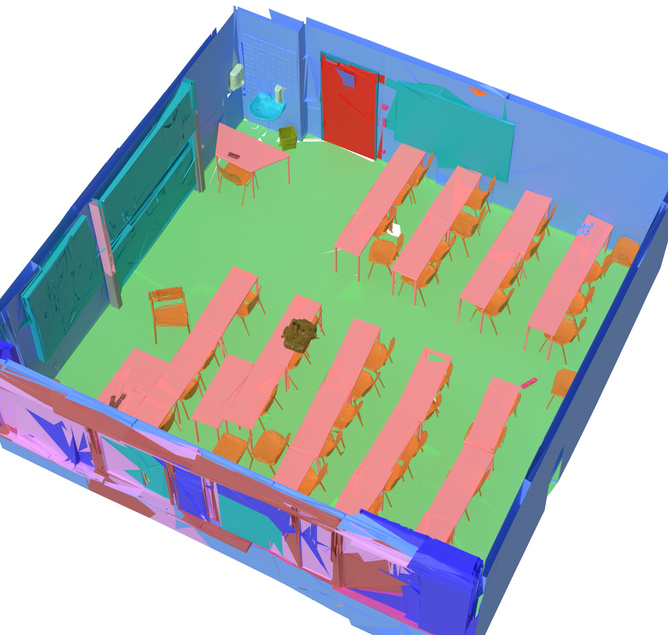}}\par\vspace{2pt}
    \parbox[c]{8pt}{\hfill\rotatebox{90}{c4c04e6d6c}\kern1.5pt}%
    \parbox[c]{\dimexpr\linewidth-8pt\relax}{\includegraphics[width=\dimexpr(\linewidth-6pt)/4\relax]{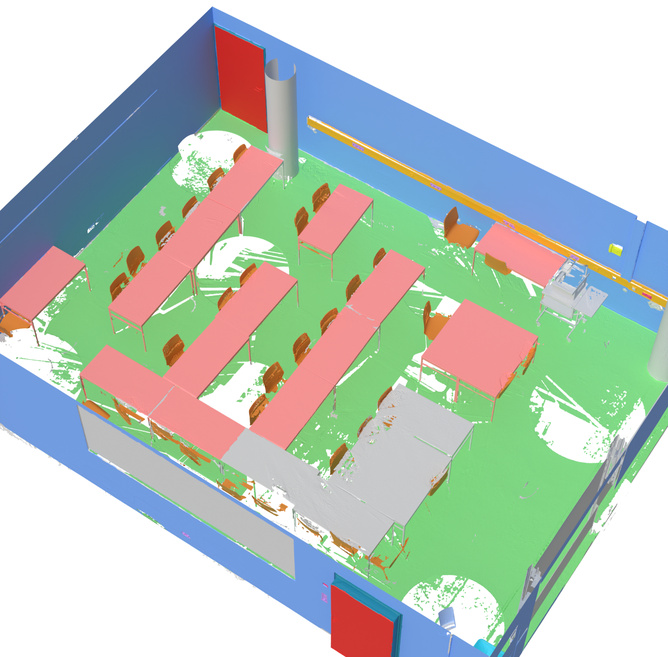}\hspace{2pt}\includegraphics[width=\dimexpr(\linewidth-6pt)/4\relax]{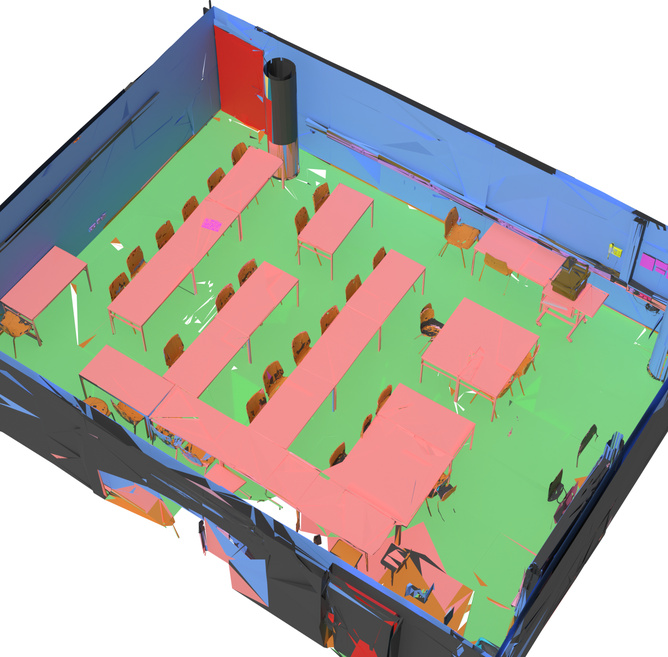}\hspace{2pt}\includegraphics[width=\dimexpr(\linewidth-6pt)/4\relax]{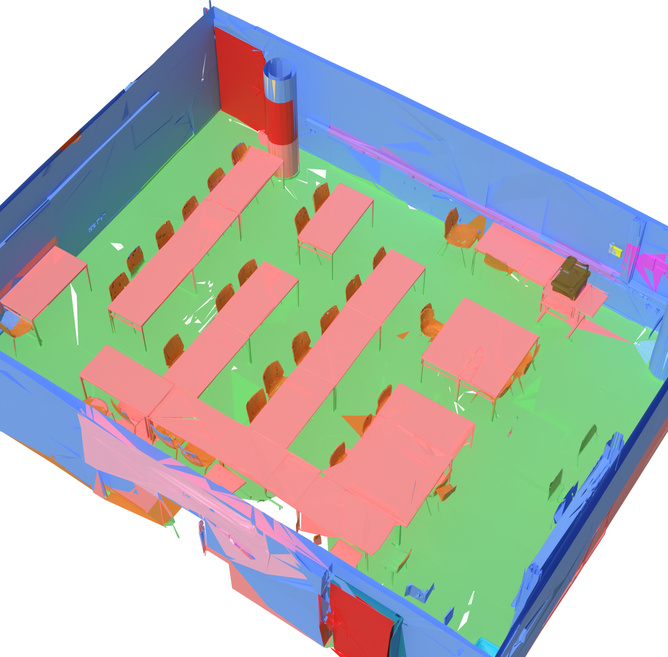}\hspace{2pt}\includegraphics[width=\dimexpr(\linewidth-6pt)/4\relax]{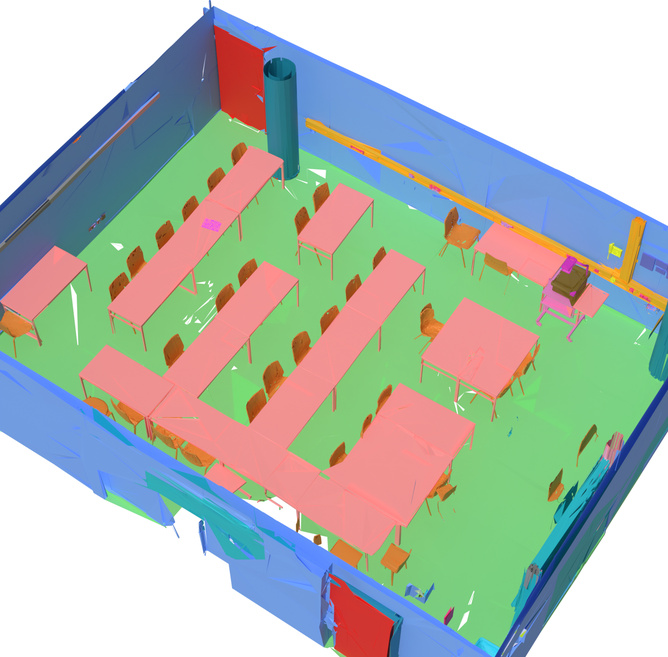}}\par\vspace{2pt}
    \parbox[c]{8pt}{\hfill\rotatebox{90}{09c1414f1b}\kern1.5pt}%
    \parbox[c]{\dimexpr\linewidth-8pt\relax}{\includegraphics[width=\dimexpr(\linewidth-6pt)/4\relax]{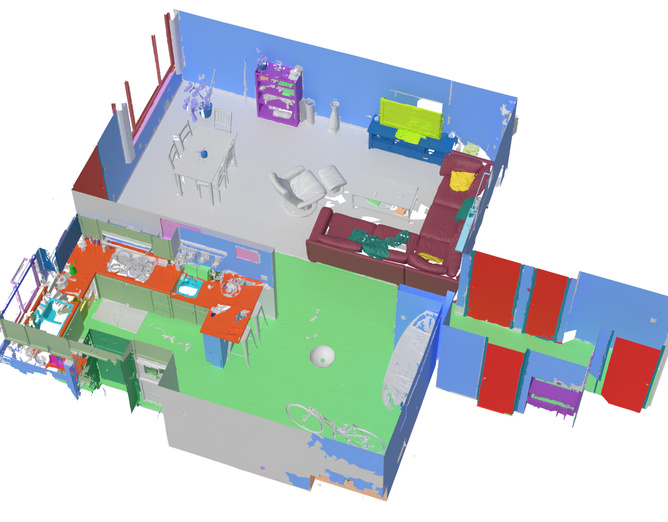}\hspace{2pt}\includegraphics[width=\dimexpr(\linewidth-6pt)/4\relax]{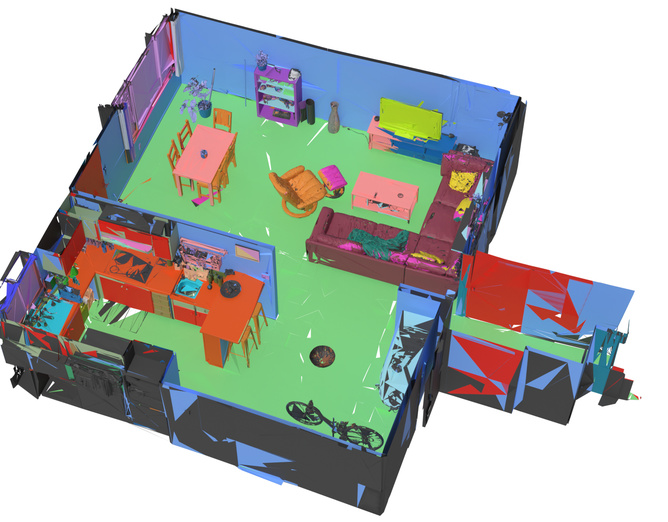}\hspace{2pt}\includegraphics[width=\dimexpr(\linewidth-6pt)/4\relax]{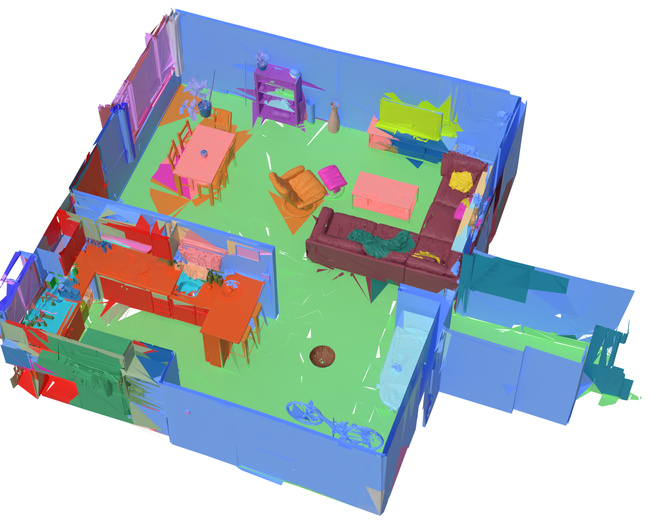}\hspace{2pt}\includegraphics[width=\dimexpr(\linewidth-6pt)/4\relax]{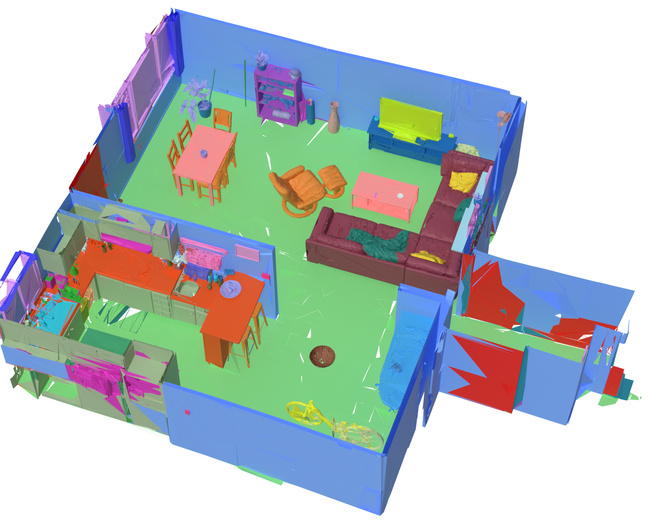}}}\par
  \vspace{4pt}
  {\setlength{\tabcolsep}{0pt}\renewcommand{\arraystretch}{1.0}%
  \begin{tabular}{@{}*{6}{p{1.1458in}}@{}}
    \textcolor[HTML]{82DE84}{\rule{0.6em}{0.6em}}\,floor & \textcolor[HTML]{15BBC5}{\rule{0.6em}{0.6em}}\,whiteboard & \textcolor[HTML]{A2BB95}{\rule{0.6em}{0.6em}}\,kitchen cabinet & \textcolor[HTML]{97A414}{\rule{0.6em}{0.6em}}\,trash can & \textcolor[HTML]{147D70}{\rule{0.6em}{0.6em}}\,blanket & \textcolor[HTML]{7D6314}{\rule{0.6em}{0.6em}}\,printer \\
    \textcolor[HTML]{77AAF9}{\rule{0.6em}{0.6em}}\,wall & \textcolor[HTML]{40AFAA}{\rule{0.6em}{0.6em}}\,office chair & \textcolor[HTML]{F2BE97}{\rule{0.6em}{0.6em}}\,box & \textcolor[HTML]{BE6363}{\rule{0.6em}{0.6em}}\,window frame & \textcolor[HTML]{DADAEB}{\rule{0.6em}{0.6em}}\,curtain & \textcolor[HTML]{D52DBB}{\rule{0.6em}{0.6em}}\,microwave \\
    \textcolor[HTML]{FF9694}{\rule{0.6em}{0.6em}}\,table & \textcolor[HTML]{0769AC}{\rule{0.6em}{0.6em}}\,cabinet & \textcolor[HTML]{A451BE}{\rule{0.6em}{0.6em}}\,bookshelf & \textcolor[HTML]{E6550D}{\rule{0.6em}{0.6em}}\,kitchen counter & \textcolor[HTML]{F2B114}{\rule{0.6em}{0.6em}}\,electrical duct & \textcolor[HTML]{E7969C}{\rule{0.6em}{0.6em}}\,rack \\
    \textcolor[HTML]{DD8830}{\rule{0.6em}{0.6em}}\,chair & \textcolor[HTML]{8D3C4E}{\rule{0.6em}{0.6em}}\,sofa & \textcolor[HTML]{9EDAE5}{\rule{0.6em}{0.6em}}\,shelf & \textcolor[HTML]{C95531}{\rule{0.6em}{0.6em}}\,computer tower & \textcolor[HTML]{7F7F7F}{\rule{0.6em}{0.6em}}\,heater &  \\
    \textcolor[HTML]{E71D11}{\rule{0.6em}{0.6em}}\,door & \textcolor[HTML]{E0A8F1}{\rule{0.6em}{0.6em}}\,window & \textcolor[HTML]{148AA4}{\rule{0.6em}{0.6em}}\,doorframe & \textcolor[HTML]{3CA470}{\rule{0.6em}{0.6em}}\,refrigerator & \textcolor[HTML]{DC55A5}{\rule{0.6em}{0.6em}}\,windowsill &  \\
    \textcolor[HTML]{A48A56}{\rule{0.6em}{0.6em}}\,storage cabinet & \textcolor[HTML]{231F78}{\rule{0.6em}{0.6em}}\,monitor & \textcolor[HTML]{4949F2}{\rule{0.6em}{0.6em}}\,blinds & \textcolor[HTML]{BEE514}{\rule{0.6em}{0.6em}}\,tv & \textcolor[HTML]{CEDB9C}{\rule{0.6em}{0.6em}}\,backpack &  \\
  \end{tabular}}
  \caption{\textbf{Qualitative comparison of semantic segmentation on ScanNet++.} Each scene is seen from above with the ceiling removed. All methods predict labels on our generated mesh. Light grey denotes surfaces unlabeled in the GT and dark grey surfaces without a predicted label.}
  \label{fig:supp-seg-scannetpp}
\end{figure*}

\begin{figure*}[p]
  \centering
  \scriptsize\sffamily
  \parbox[c]{0.1384in}{\mbox{}}\hspace{2pt}%
  \parbox[c]{\dimexpr\linewidth-0.1384in-2pt\relax}{\makebox[\dimexpr(\linewidth-2pt)/2\relax]{578511c8a9}\hspace{2pt}\makebox[\dimexpr(\linewidth-2pt)/2\relax]{bde1e479ad}}\par\vspace{0.5pt}
  \parbox[c]{0.1384in}{\includegraphics{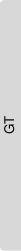}}\hspace{2pt}%
  \parbox[c]{\dimexpr\linewidth-0.1384in-2pt\relax}{\offinterlineskip
    \includegraphics[width=\dimexpr(\linewidth-2pt)/2\relax]{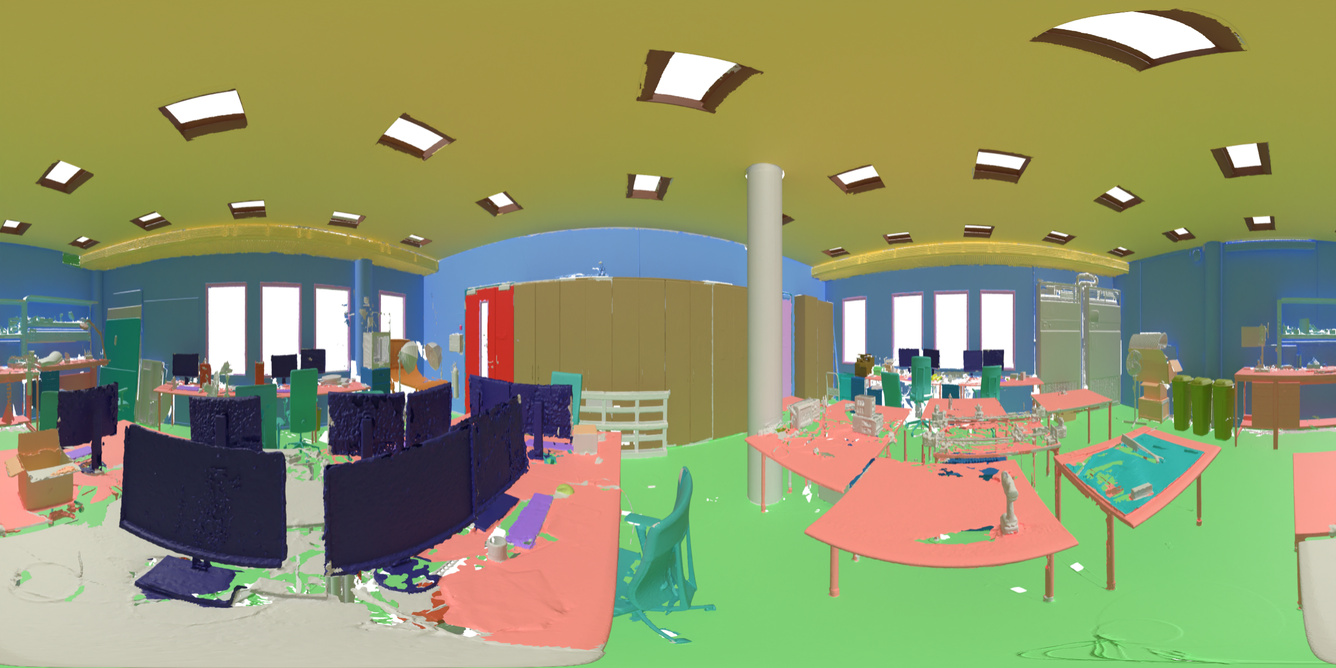}\hspace{2pt}\includegraphics[width=\dimexpr(\linewidth-2pt)/2\relax]{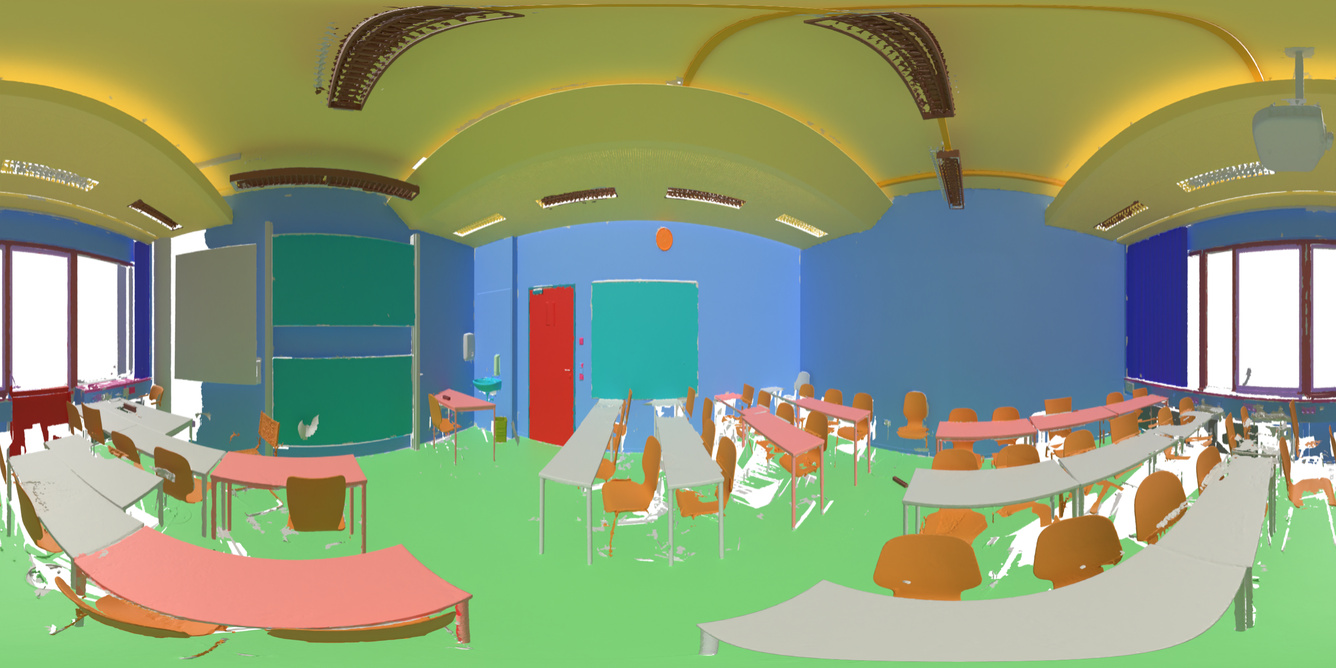}}\par\vspace{2pt}
  \parbox[c]{0.1384in}{\includegraphics{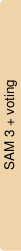}}\hspace{2pt}%
  \parbox[c]{\dimexpr\linewidth-0.1384in-2pt\relax}{\offinterlineskip
    \includegraphics[width=\dimexpr(\linewidth-2pt)/2\relax]{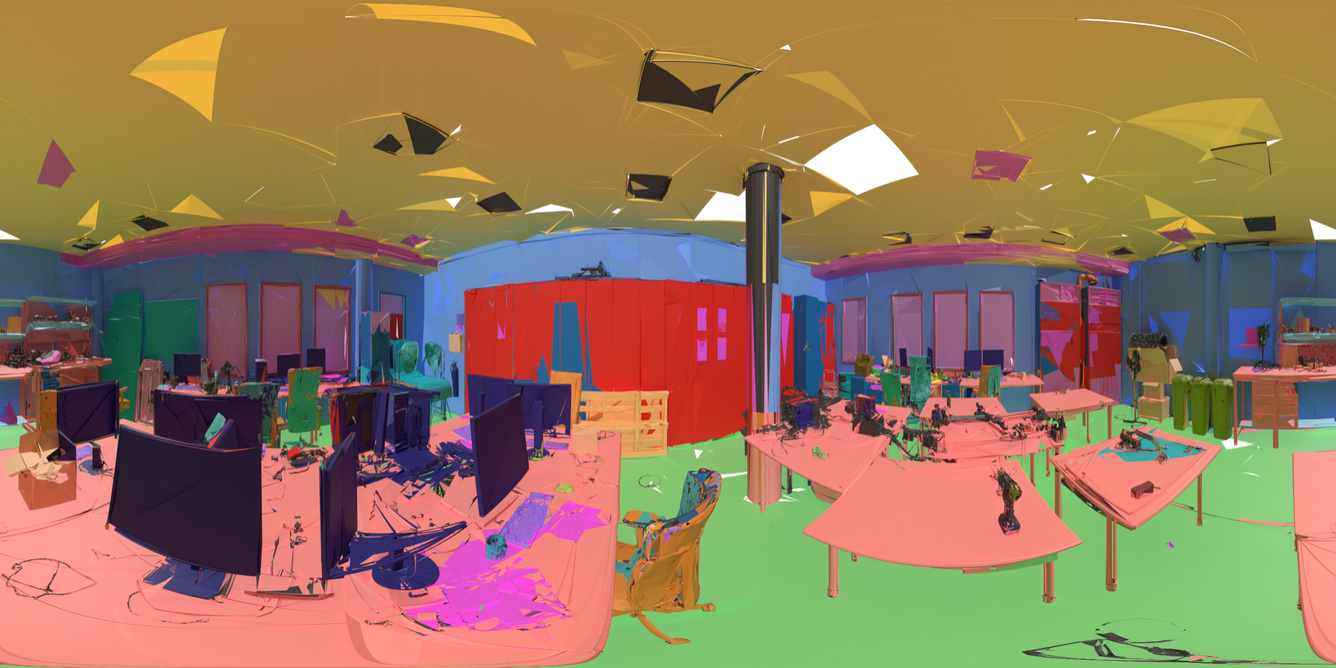}\hspace{2pt}\includegraphics[width=\dimexpr(\linewidth-2pt)/2\relax]{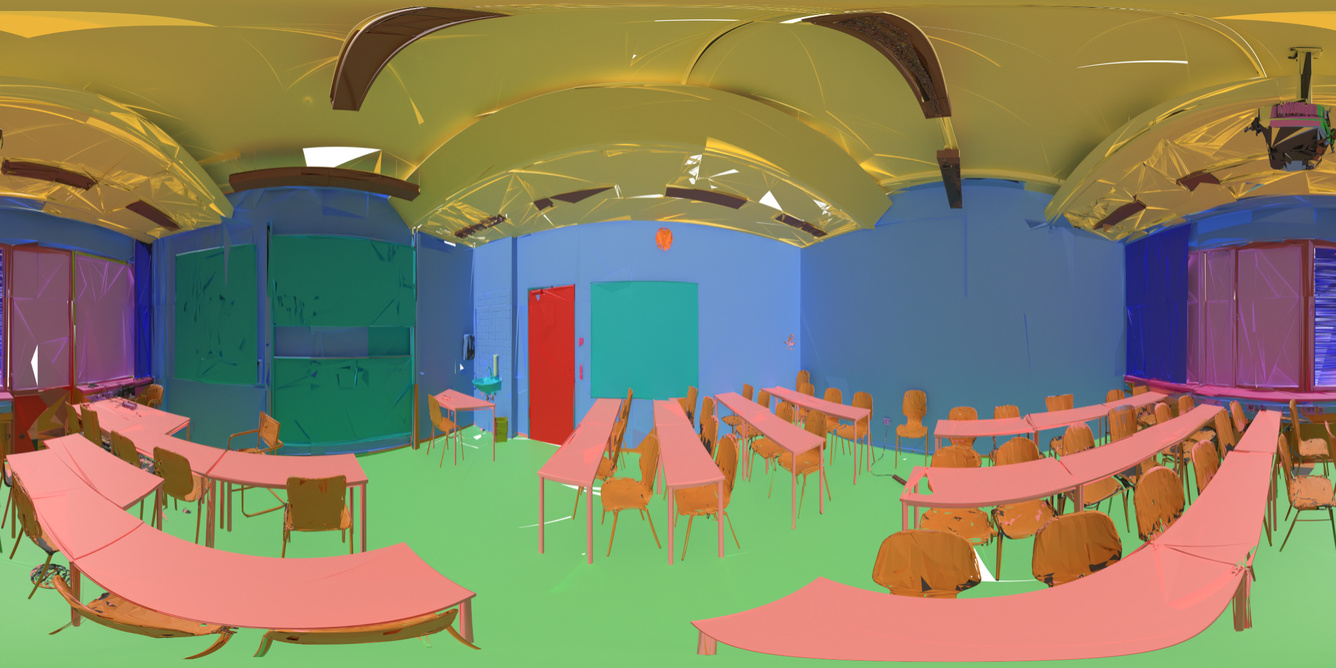}}\par\vspace{2pt}
  \parbox[c]{0.1384in}{\includegraphics{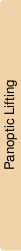}}\hspace{2pt}%
  \parbox[c]{\dimexpr\linewidth-0.1384in-2pt\relax}{\offinterlineskip
    \includegraphics[width=\dimexpr(\linewidth-2pt)/2\relax]{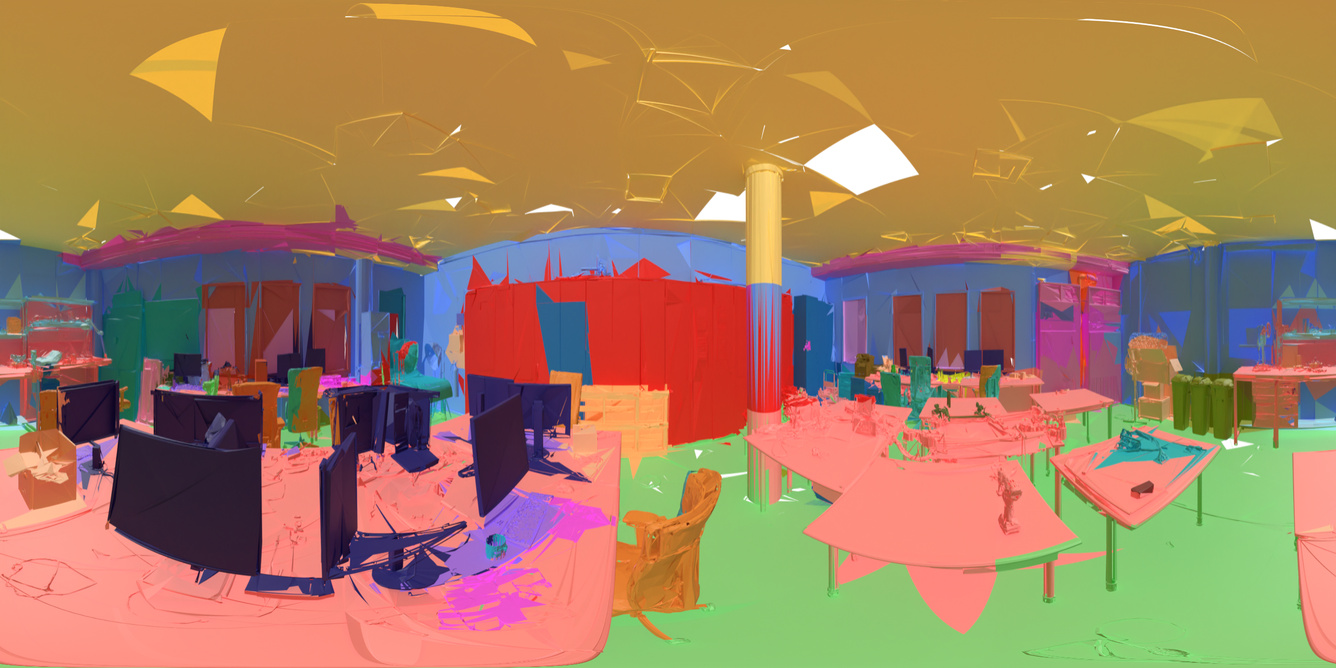}\hspace{2pt}\includegraphics[width=\dimexpr(\linewidth-2pt)/2\relax]{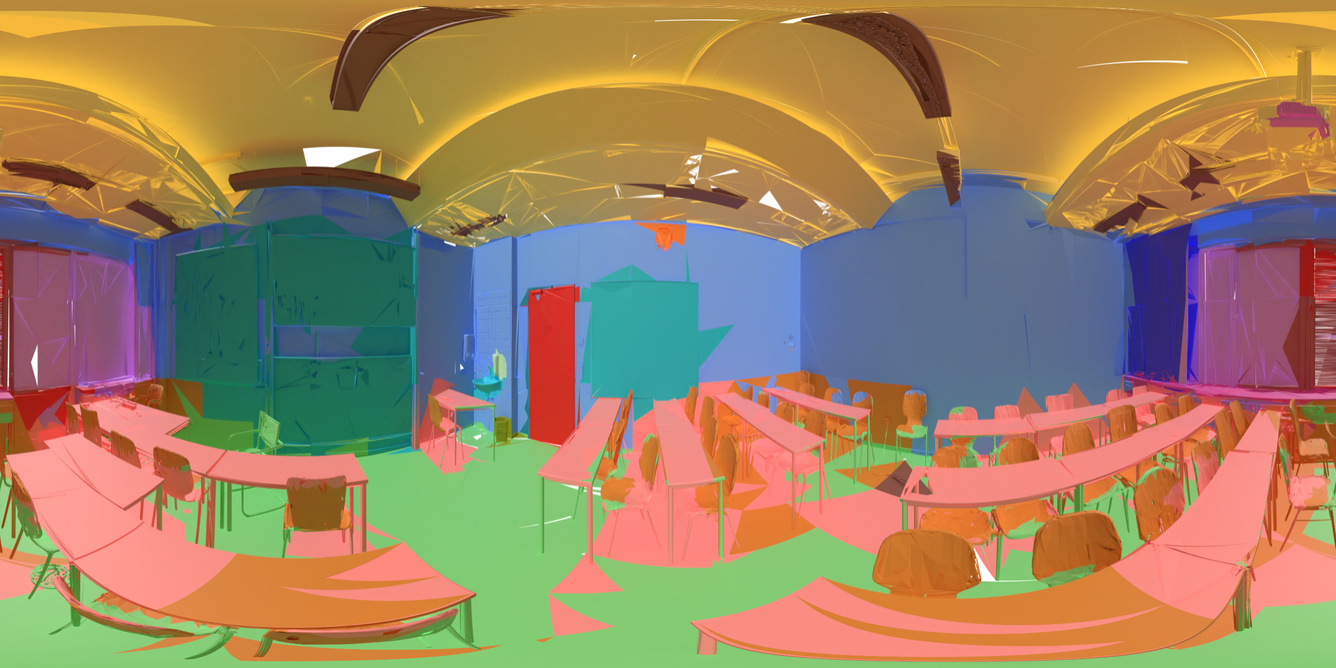}}\par\vspace{2pt}
  \parbox[c]{0.1384in}{\includegraphics{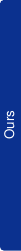}}\hspace{2pt}%
  \parbox[c]{\dimexpr\linewidth-0.1384in-2pt\relax}{\offinterlineskip
    \includegraphics[width=\dimexpr(\linewidth-2pt)/2\relax]{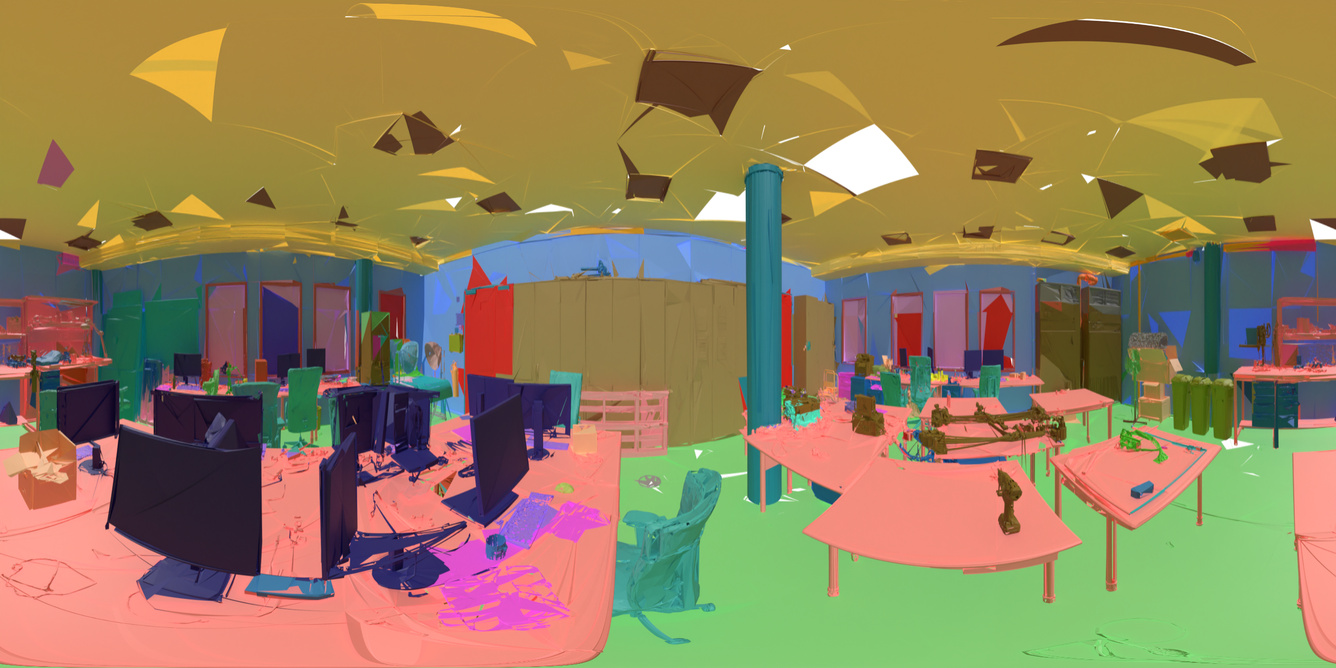}\hspace{2pt}\includegraphics[width=\dimexpr(\linewidth-2pt)/2\relax]{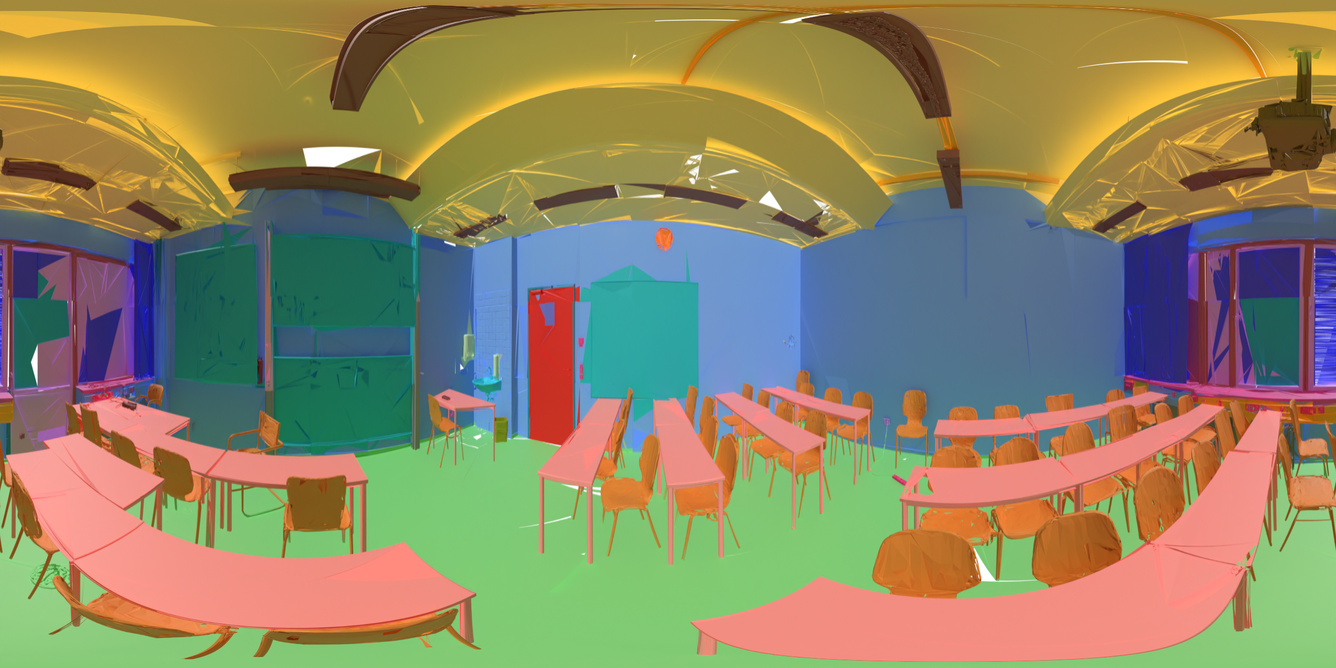}}\par\vspace{2pt}
  \vspace{2pt}
  {\setlength{\tabcolsep}{0pt}\renewcommand{\arraystretch}{1.0}%
  \begin{tabular}{@{}*{6}{p{1.1458in}}@{}}
    \textcolor[HTML]{77AAF9}{\rule{0.6em}{0.6em}}\,wall & \textcolor[HTML]{E71D11}{\rule{0.6em}{0.6em}}\,door & \textcolor[HTML]{E0A8F1}{\rule{0.6em}{0.6em}}\,window & \textcolor[HTML]{148AA4}{\rule{0.6em}{0.6em}}\,doorframe & \textcolor[HTML]{BEE514}{\rule{0.6em}{0.6em}}\,tv & \textcolor[HTML]{D52DBB}{\rule{0.6em}{0.6em}}\,microwave \\
    \textcolor[HTML]{FFE784}{\rule{0.6em}{0.6em}}\,ceiling & \textcolor[HTML]{A48A56}{\rule{0.6em}{0.6em}}\,storage cabinet & \textcolor[HTML]{A2BB95}{\rule{0.6em}{0.6em}}\,kitchen cabinet & \textcolor[HTML]{9EDAE5}{\rule{0.6em}{0.6em}}\,shelf & \textcolor[HTML]{DADAEB}{\rule{0.6em}{0.6em}}\,curtain & \textcolor[HTML]{E7969C}{\rule{0.6em}{0.6em}}\,rack \\
    \textcolor[HTML]{82DE84}{\rule{0.6em}{0.6em}}\,floor & \textcolor[HTML]{15BBC5}{\rule{0.6em}{0.6em}}\,whiteboard & \textcolor[HTML]{231F78}{\rule{0.6em}{0.6em}}\,monitor & \textcolor[HTML]{BE6363}{\rule{0.6em}{0.6em}}\,window frame & \textcolor[HTML]{147D70}{\rule{0.6em}{0.6em}}\,blanket &  \\
    \textcolor[HTML]{FF9694}{\rule{0.6em}{0.6em}}\,table & \textcolor[HTML]{0769AC}{\rule{0.6em}{0.6em}}\,cabinet & \textcolor[HTML]{F2BE97}{\rule{0.6em}{0.6em}}\,box & \textcolor[HTML]{E6550D}{\rule{0.6em}{0.6em}}\,kitchen counter & \textcolor[HTML]{7F7F7F}{\rule{0.6em}{0.6em}}\,heater &  \\
    \textcolor[HTML]{DD8830}{\rule{0.6em}{0.6em}}\,chair & \textcolor[HTML]{40AFAA}{\rule{0.6em}{0.6em}}\,office chair & \textcolor[HTML]{A451BE}{\rule{0.6em}{0.6em}}\,bookshelf & \textcolor[HTML]{3CA470}{\rule{0.6em}{0.6em}}\,refrigerator & \textcolor[HTML]{CEDB9C}{\rule{0.6em}{0.6em}}\,backpack &  \\
    \textcolor[HTML]{8A563C}{\rule{0.6em}{0.6em}}\,ceiling lamp & \textcolor[HTML]{8D3C4E}{\rule{0.6em}{0.6em}}\,sofa & \textcolor[HTML]{4949F2}{\rule{0.6em}{0.6em}}\,blinds & \textcolor[HTML]{F2B114}{\rule{0.6em}{0.6em}}\,electrical duct & \textcolor[HTML]{7D6314}{\rule{0.6em}{0.6em}}\,printer &  \\
  \end{tabular}}
  \caption{\textbf{Qualitative comparison of semantic segmentation on ScanNet++ from inside the rooms.} Each scene is seen in a panorama from the middle of the room, mapped by the cylindrical equal-area projection so that the eye level takes more of the height. All methods predict labels on our generated mesh. Light grey denotes surfaces unlabeled in the GT and dark grey surfaces without a predicted label.}
  \label{fig:supp-seg-scannetpp-pano-1}
\end{figure*}

\begin{figure*}[p]
  \centering
  \scriptsize\sffamily
  \parbox[c]{0.1384in}{\mbox{}}\hspace{2pt}%
  \parbox[c]{\dimexpr\linewidth-0.1384in-2pt\relax}{\makebox[\dimexpr(\linewidth-2pt)/2\relax]{c4c04e6d6c}\hspace{2pt}\makebox[\dimexpr(\linewidth-2pt)/2\relax]{09c1414f1b}}\par\vspace{0.5pt}
  \parbox[c]{0.1384in}{\includegraphics{imgs/supp_seg_scannetpp_pano/tag_gt.pdf}}\hspace{2pt}%
  \parbox[c]{\dimexpr\linewidth-0.1384in-2pt\relax}{\offinterlineskip
    \includegraphics[width=\dimexpr(\linewidth-2pt)/2\relax]{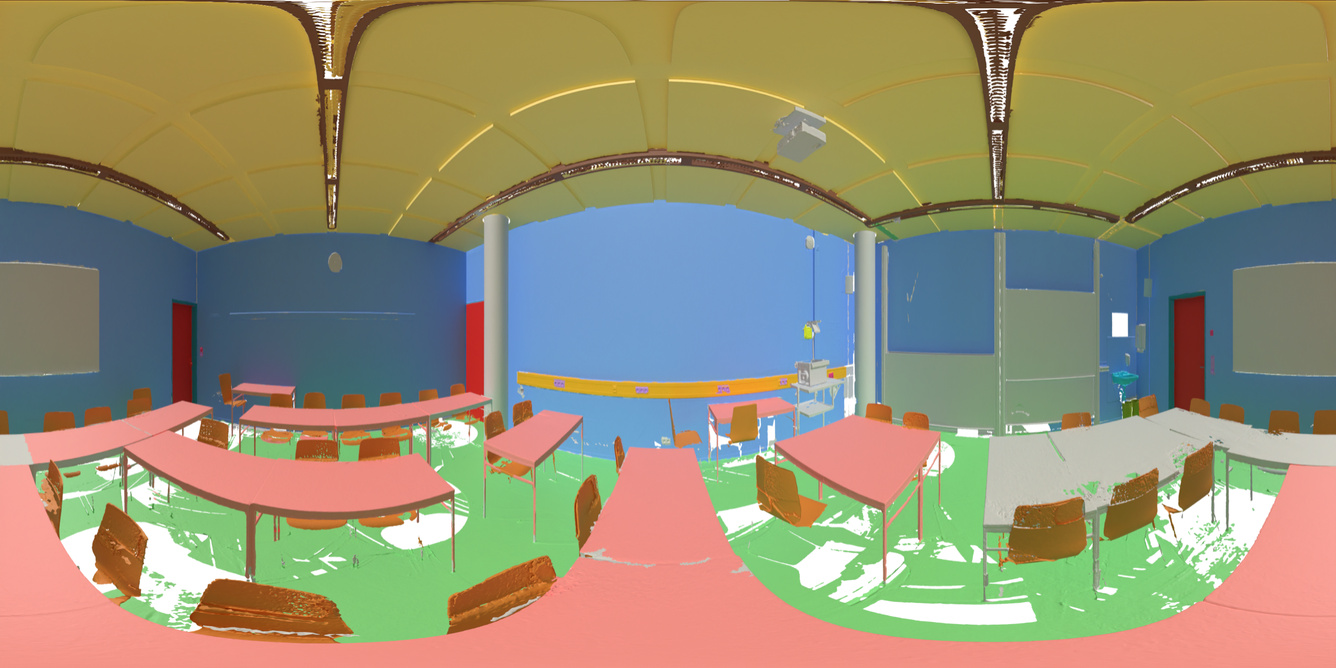}\hspace{2pt}\includegraphics[width=\dimexpr(\linewidth-2pt)/2\relax]{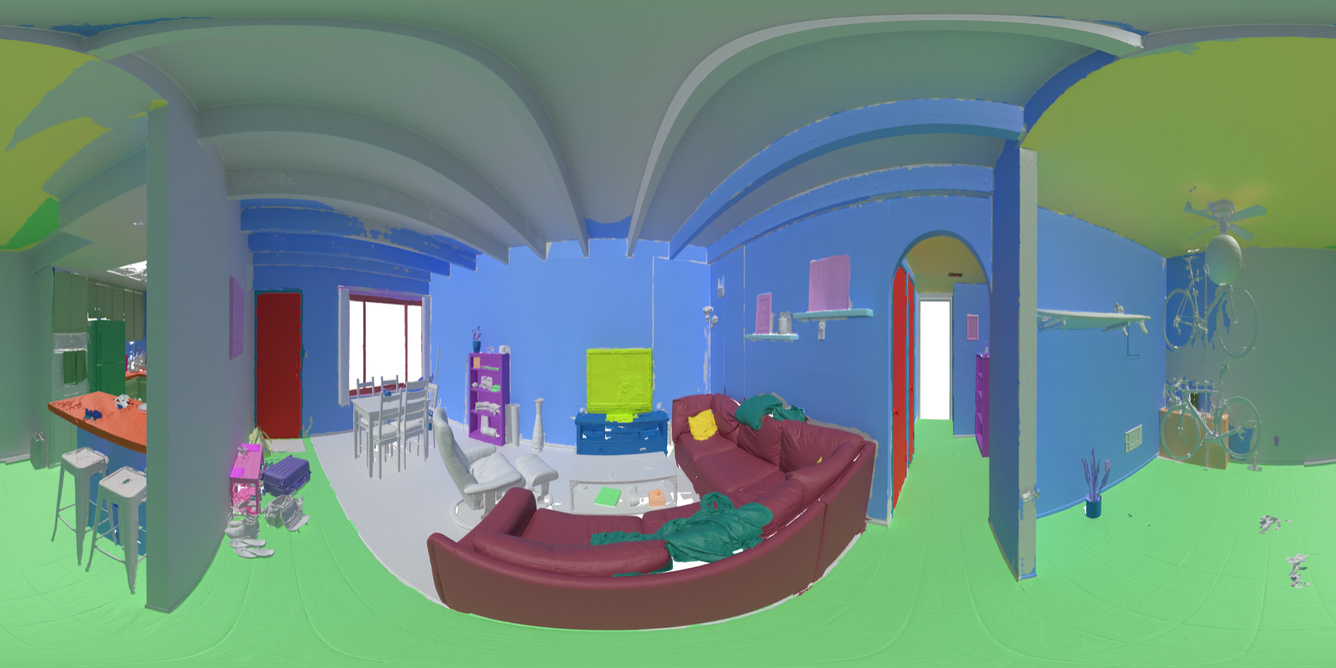}}\par\vspace{2pt}
  \parbox[c]{0.1384in}{\includegraphics{imgs/supp_seg_scannetpp_pano/tag_sam3vote.pdf}}\hspace{2pt}%
  \parbox[c]{\dimexpr\linewidth-0.1384in-2pt\relax}{\offinterlineskip
    \includegraphics[width=\dimexpr(\linewidth-2pt)/2\relax]{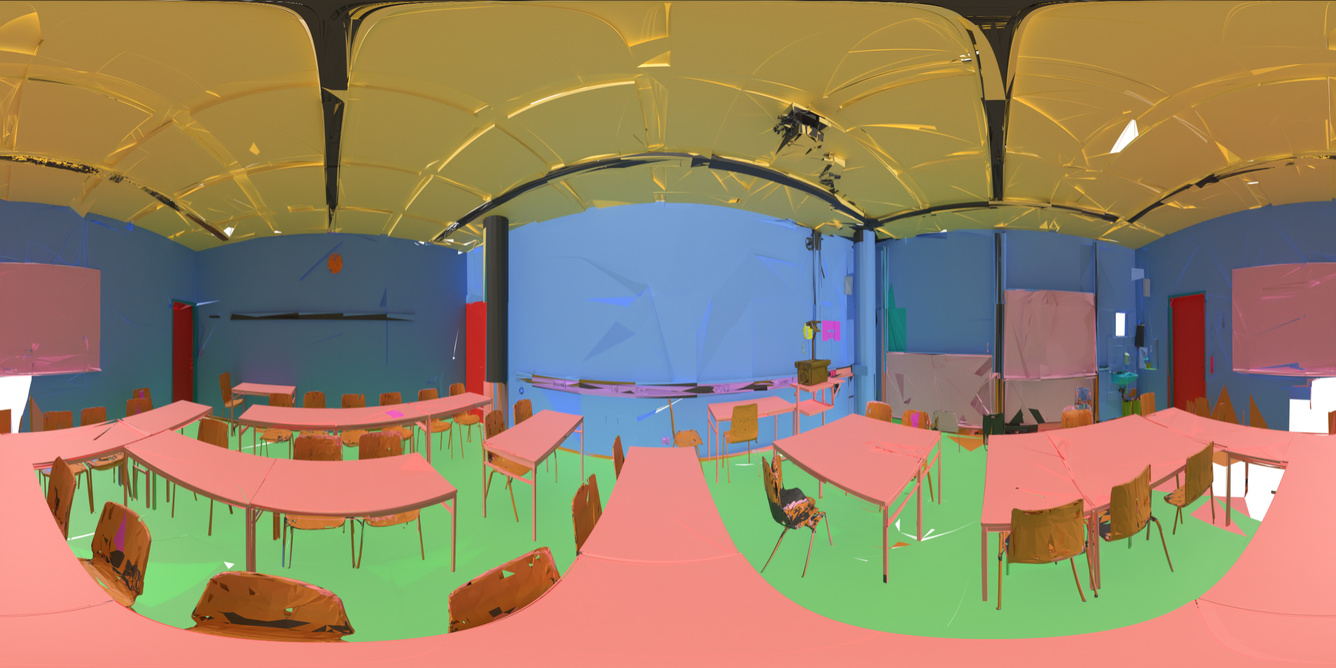}\hspace{2pt}\includegraphics[width=\dimexpr(\linewidth-2pt)/2\relax]{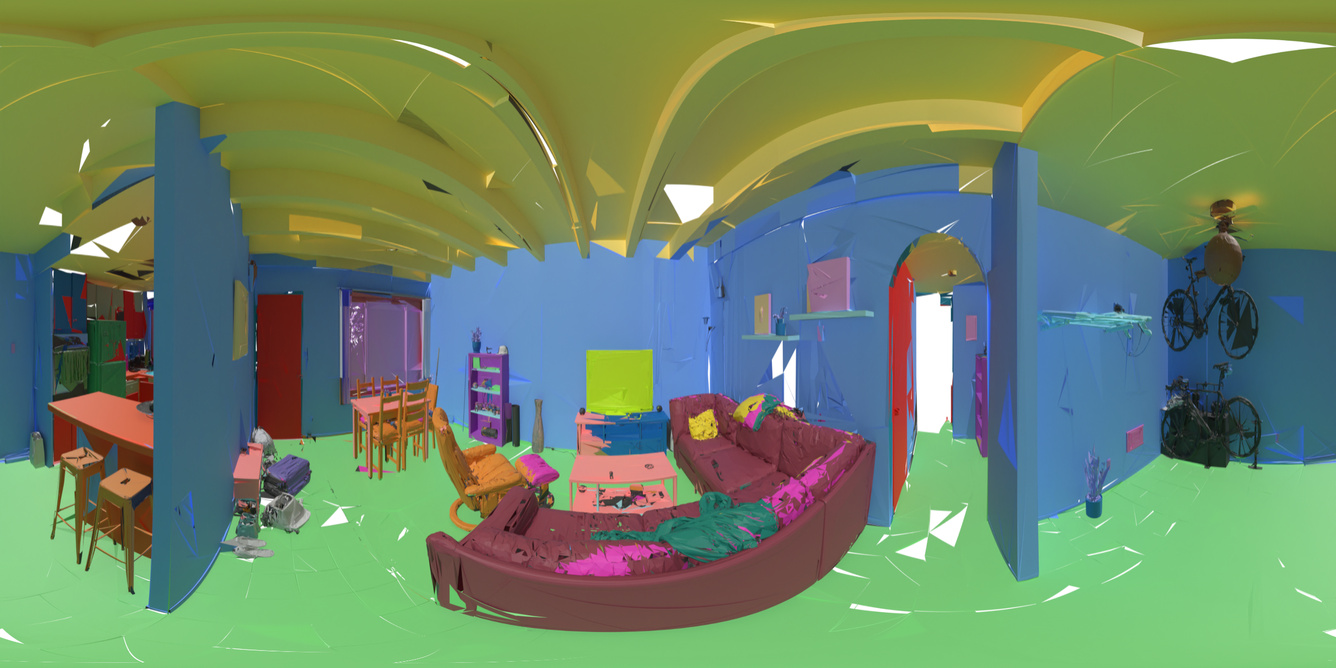}}\par\vspace{2pt}
  \parbox[c]{0.1384in}{\includegraphics{imgs/supp_seg_scannetpp_pano/tag_panlift.pdf}}\hspace{2pt}%
  \parbox[c]{\dimexpr\linewidth-0.1384in-2pt\relax}{\offinterlineskip
    \includegraphics[width=\dimexpr(\linewidth-2pt)/2\relax]{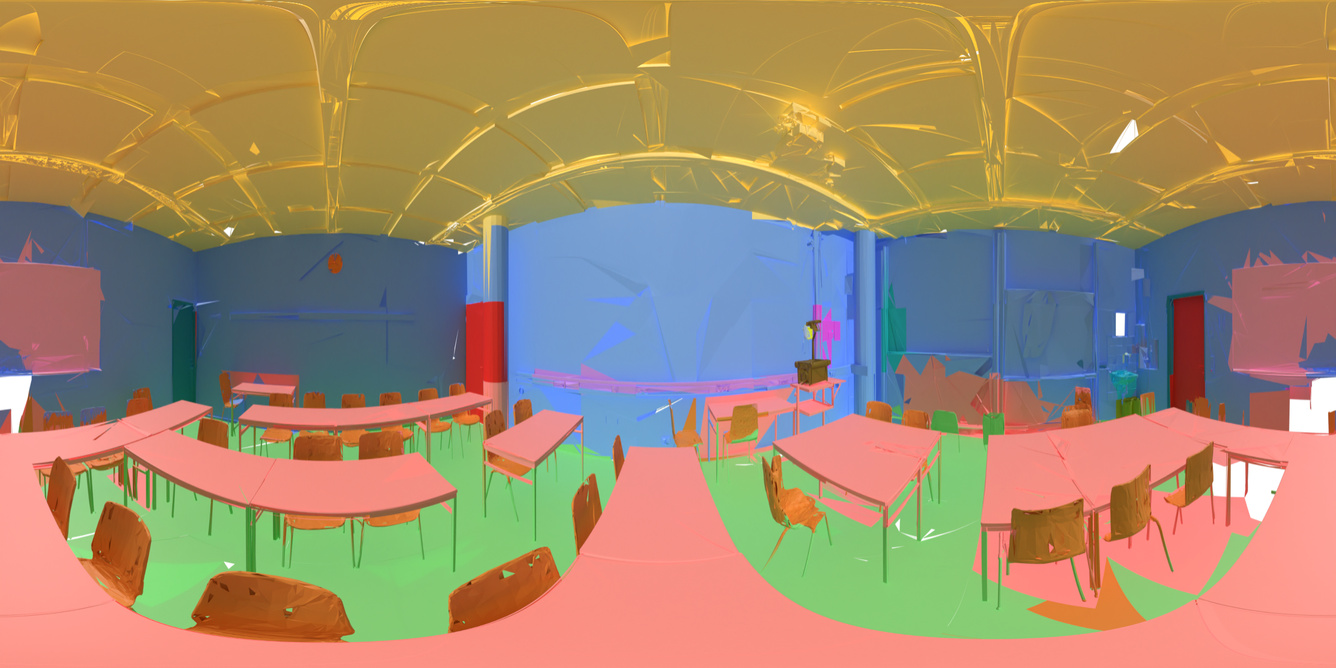}\hspace{2pt}\includegraphics[width=\dimexpr(\linewidth-2pt)/2\relax]{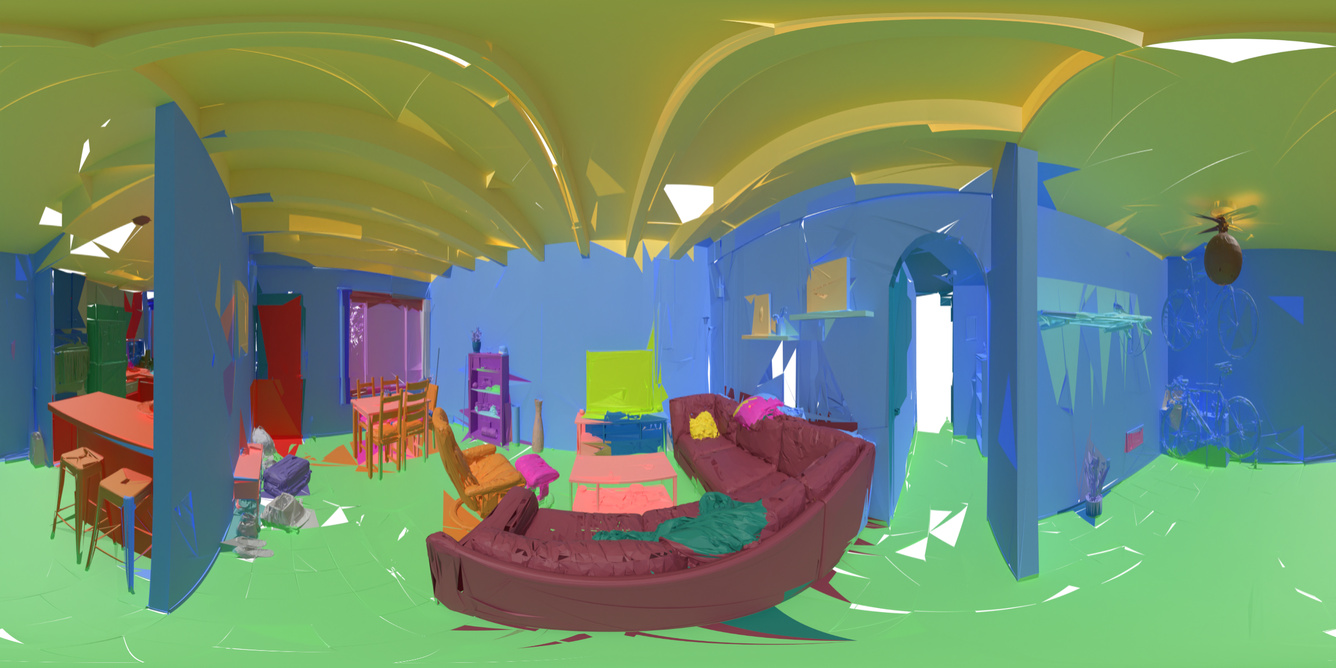}}\par\vspace{2pt}
  \parbox[c]{0.1384in}{\includegraphics{imgs/supp_seg_scannetpp_pano/tag_ours.pdf}}\hspace{2pt}%
  \parbox[c]{\dimexpr\linewidth-0.1384in-2pt\relax}{\offinterlineskip
    \includegraphics[width=\dimexpr(\linewidth-2pt)/2\relax]{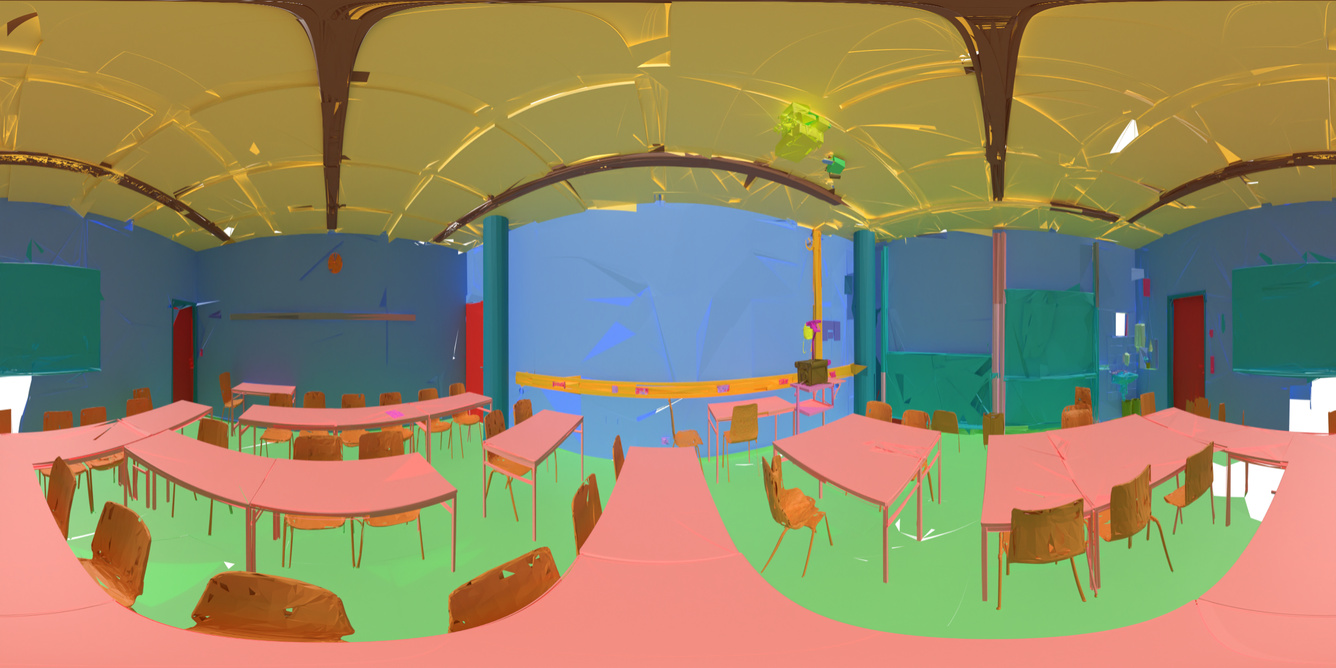}\hspace{2pt}\includegraphics[width=\dimexpr(\linewidth-2pt)/2\relax]{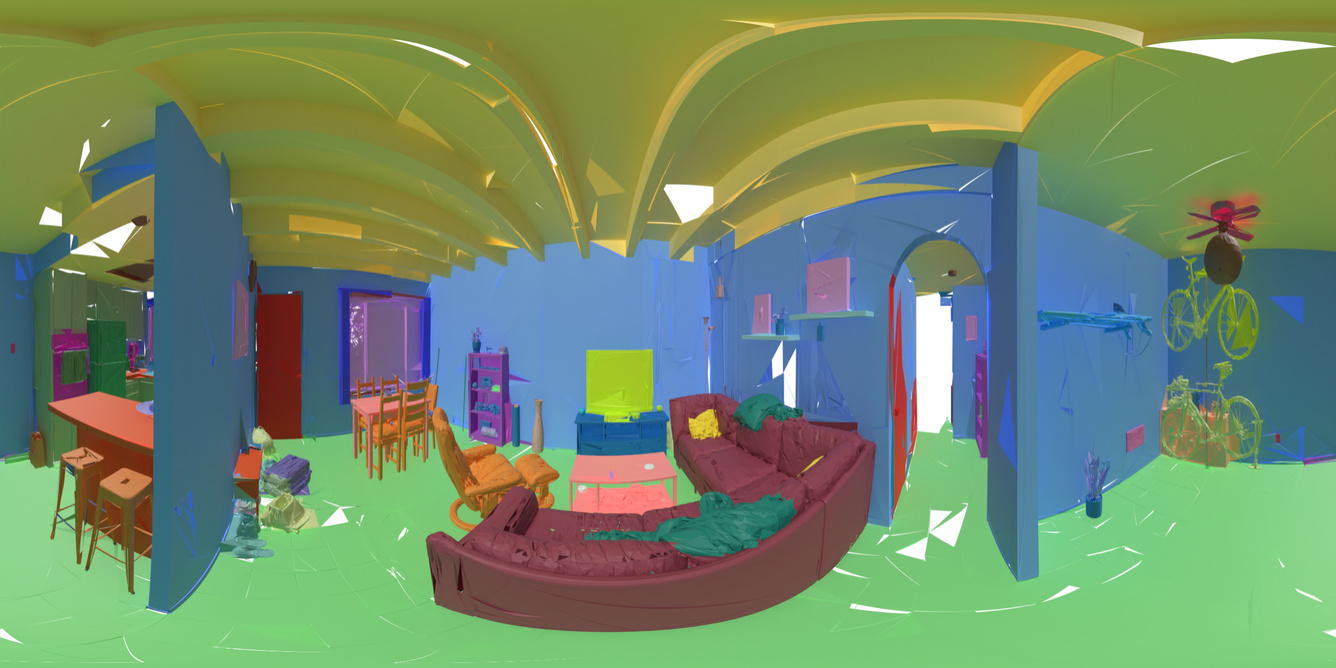}}\par\vspace{2pt}
  \vspace{2pt}
  {\setlength{\tabcolsep}{0pt}\renewcommand{\arraystretch}{1.0}%
  \begin{tabular}{@{}*{6}{p{1.1458in}}@{}}
    \textcolor[HTML]{77AAF9}{\rule{0.6em}{0.6em}}\,wall & \textcolor[HTML]{E71D11}{\rule{0.6em}{0.6em}}\,door & \textcolor[HTML]{E0A8F1}{\rule{0.6em}{0.6em}}\,window & \textcolor[HTML]{148AA4}{\rule{0.6em}{0.6em}}\,doorframe & \textcolor[HTML]{BEE514}{\rule{0.6em}{0.6em}}\,tv & \textcolor[HTML]{D52DBB}{\rule{0.6em}{0.6em}}\,microwave \\
    \textcolor[HTML]{FFE784}{\rule{0.6em}{0.6em}}\,ceiling & \textcolor[HTML]{A48A56}{\rule{0.6em}{0.6em}}\,storage cabinet & \textcolor[HTML]{A2BB95}{\rule{0.6em}{0.6em}}\,kitchen cabinet & \textcolor[HTML]{9EDAE5}{\rule{0.6em}{0.6em}}\,shelf & \textcolor[HTML]{DADAEB}{\rule{0.6em}{0.6em}}\,curtain & \textcolor[HTML]{E7969C}{\rule{0.6em}{0.6em}}\,rack \\
    \textcolor[HTML]{82DE84}{\rule{0.6em}{0.6em}}\,floor & \textcolor[HTML]{15BBC5}{\rule{0.6em}{0.6em}}\,whiteboard & \textcolor[HTML]{231F78}{\rule{0.6em}{0.6em}}\,monitor & \textcolor[HTML]{BE6363}{\rule{0.6em}{0.6em}}\,window frame & \textcolor[HTML]{147D70}{\rule{0.6em}{0.6em}}\,blanket &  \\
    \textcolor[HTML]{FF9694}{\rule{0.6em}{0.6em}}\,table & \textcolor[HTML]{0769AC}{\rule{0.6em}{0.6em}}\,cabinet & \textcolor[HTML]{F2BE97}{\rule{0.6em}{0.6em}}\,box & \textcolor[HTML]{E6550D}{\rule{0.6em}{0.6em}}\,kitchen counter & \textcolor[HTML]{7F7F7F}{\rule{0.6em}{0.6em}}\,heater &  \\
    \textcolor[HTML]{DD8830}{\rule{0.6em}{0.6em}}\,chair & \textcolor[HTML]{40AFAA}{\rule{0.6em}{0.6em}}\,office chair & \textcolor[HTML]{A451BE}{\rule{0.6em}{0.6em}}\,bookshelf & \textcolor[HTML]{3CA470}{\rule{0.6em}{0.6em}}\,refrigerator & \textcolor[HTML]{CEDB9C}{\rule{0.6em}{0.6em}}\,backpack &  \\
    \textcolor[HTML]{8A563C}{\rule{0.6em}{0.6em}}\,ceiling lamp & \textcolor[HTML]{8D3C4E}{\rule{0.6em}{0.6em}}\,sofa & \textcolor[HTML]{4949F2}{\rule{0.6em}{0.6em}}\,blinds & \textcolor[HTML]{F2B114}{\rule{0.6em}{0.6em}}\,electrical duct & \textcolor[HTML]{7D6314}{\rule{0.6em}{0.6em}}\,printer &  \\
  \end{tabular}}
  \caption{\textbf{Qualitative comparison of semantic segmentation on ScanNet++ from inside the rooms.} Each scene is seen in a panorama from the middle of the room, mapped by the cylindrical equal-area projection so that the eye level takes more of the height. All methods predict labels on our generated mesh. Light grey denotes surfaces unlabeled in the GT and dark grey surfaces without a predicted label.}
  \label{fig:supp-seg-scannetpp-pano-2}
\end{figure*}

\begin{figure*}[p]
  \centering
  \scriptsize\sffamily
  \parbox[c]{0.1384in}{\includegraphics{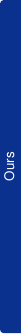}}\hspace{2pt}%
  \parbox[c]{\dimexpr\linewidth-0.1384in-2pt\relax}{\offinterlineskip
    \includegraphics[width=1.6565in]{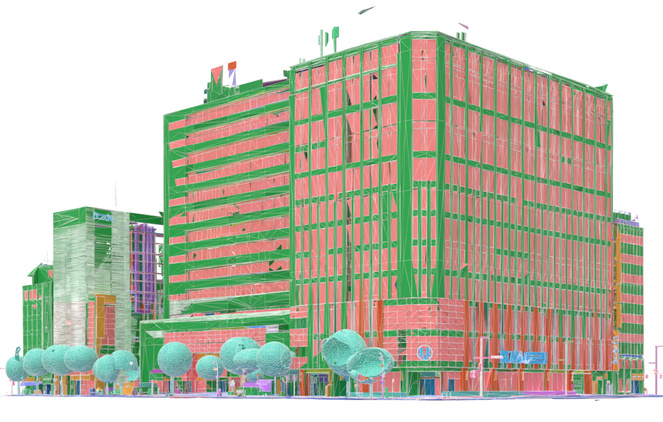}\hspace{2pt}\includegraphics[width=1.6565in]{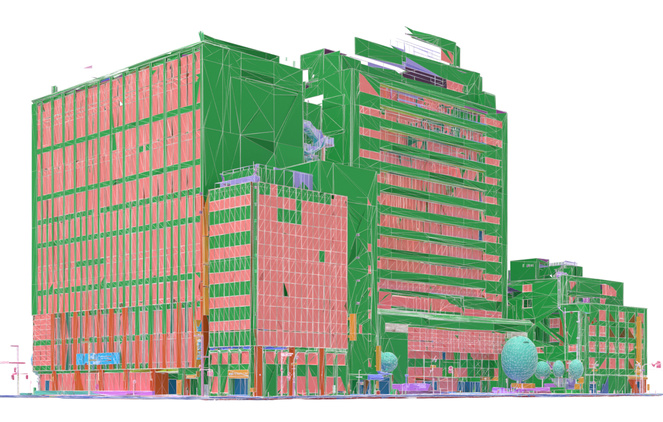}\hspace{2pt}\includegraphics[width=1.6565in]{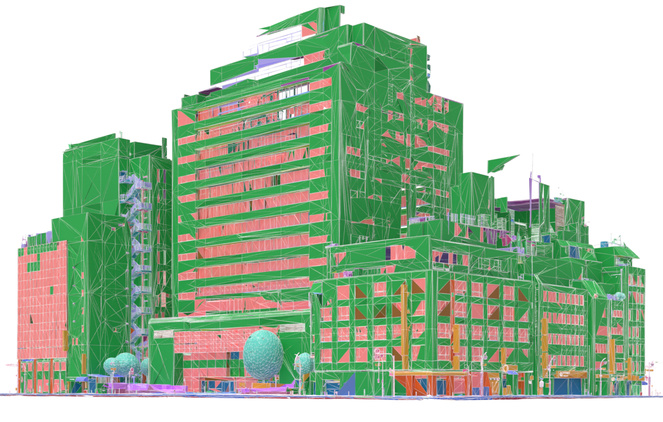}\hspace{2pt}\includegraphics[width=1.6565in]{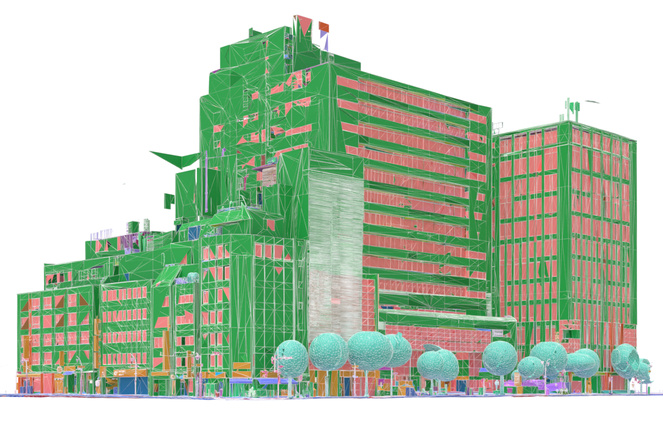}\par\vspace{2pt}
    \includegraphics[width=1.6565in]{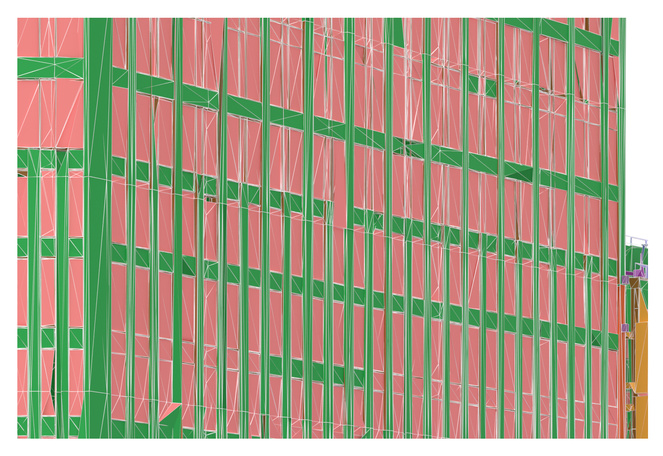}\hspace{2pt}\includegraphics[width=1.6565in]{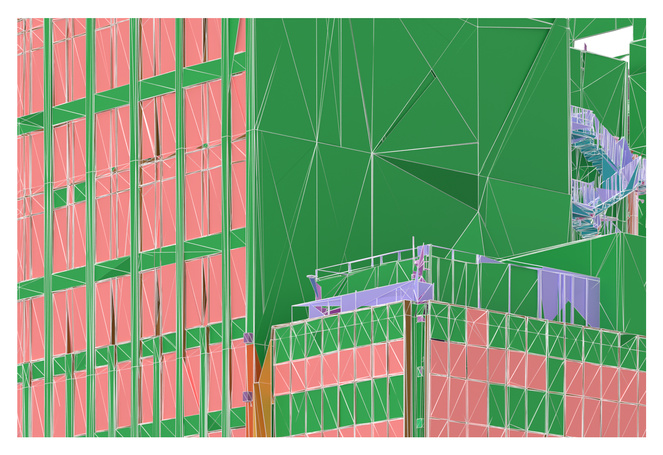}\hspace{2pt}\includegraphics[width=1.6565in]{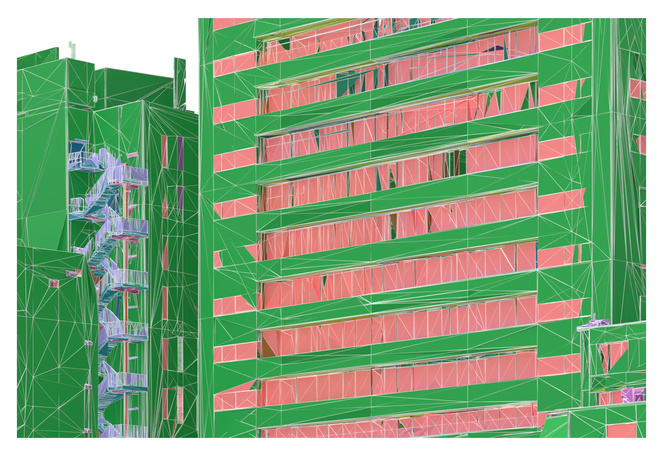}\hspace{2pt}\includegraphics[width=1.6565in]{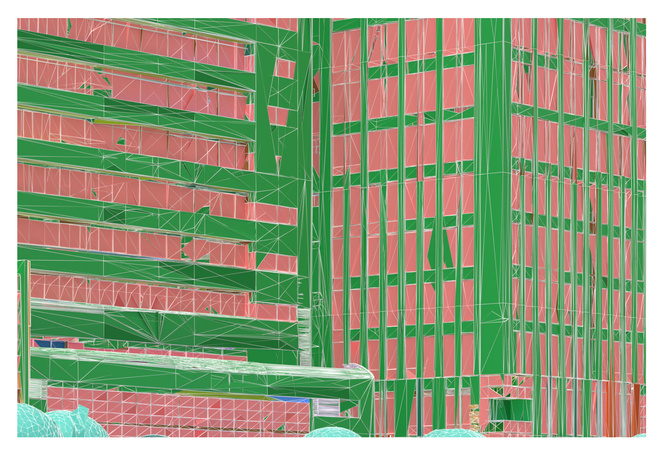}}
  \par\vspace{6pt}
  \parbox[c]{0.1384in}{\includegraphics{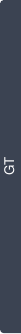}}\hspace{2pt}%
  \parbox[c]{\dimexpr\linewidth-0.1384in-2pt\relax}{\offinterlineskip
    \includegraphics[width=1.6565in]{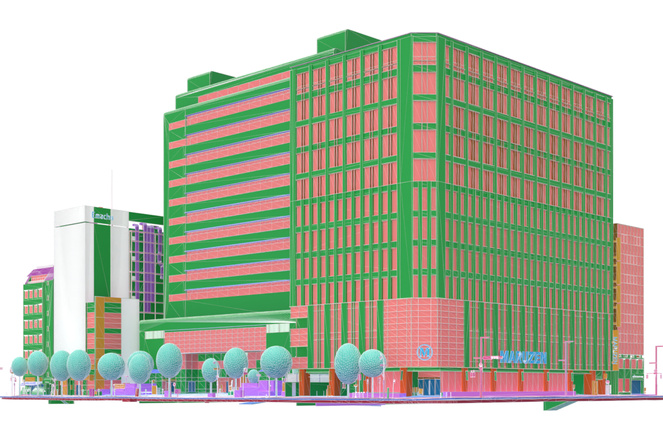}\hspace{2pt}\includegraphics[width=1.6565in]{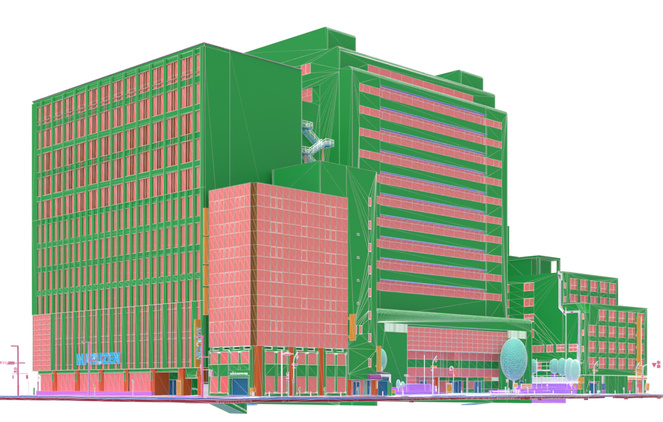}\hspace{2pt}\includegraphics[width=1.6565in]{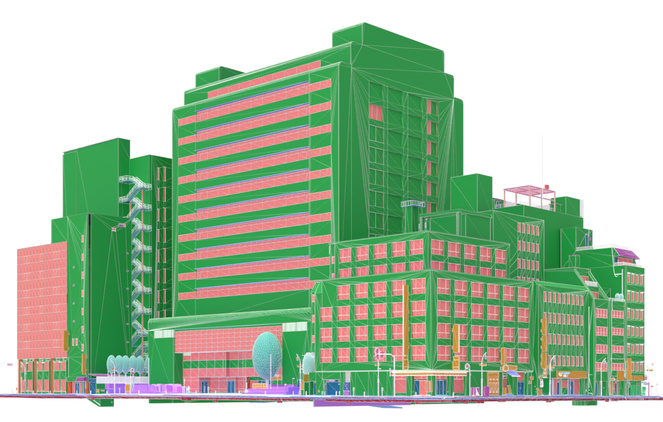}\hspace{2pt}\includegraphics[width=1.6565in]{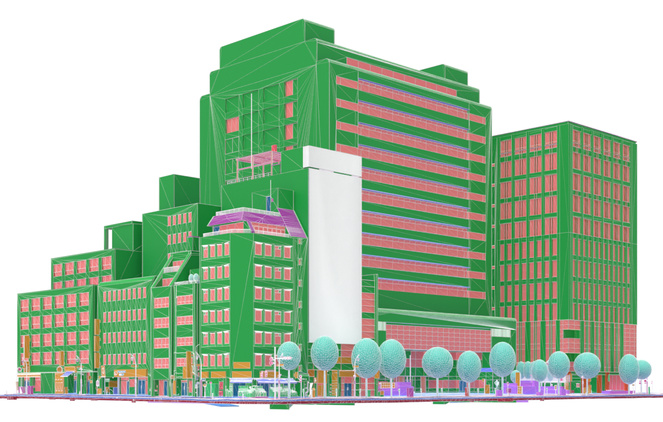}\par\vspace{2pt}
    \includegraphics[width=1.6565in]{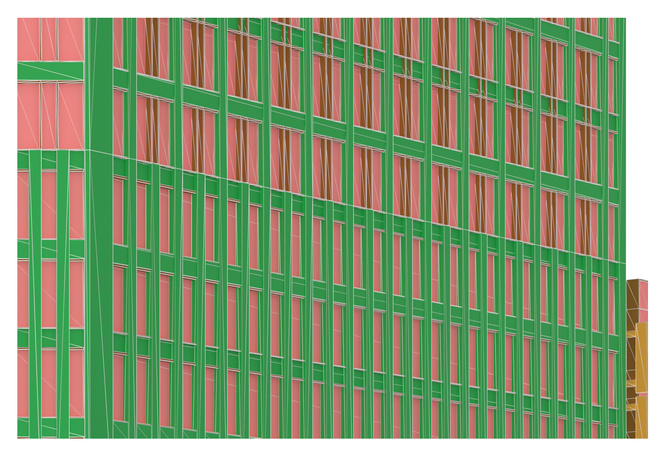}\hspace{2pt}\includegraphics[width=1.6565in]{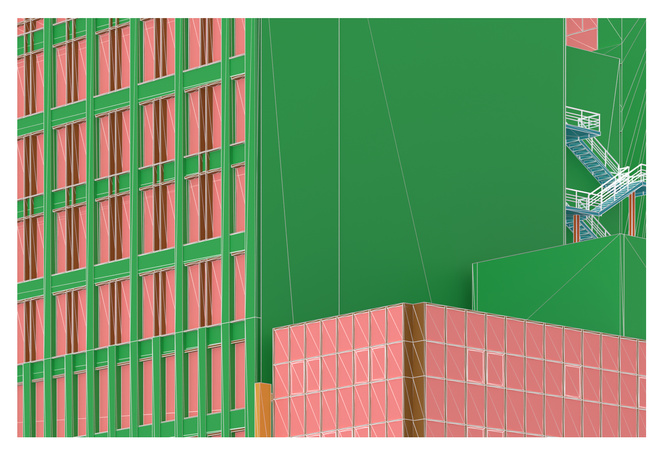}\hspace{2pt}\includegraphics[width=1.6565in]{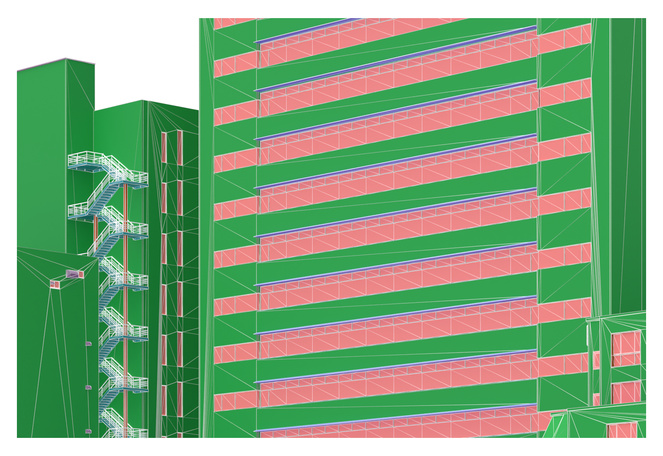}\hspace{2pt}\includegraphics[width=1.6565in]{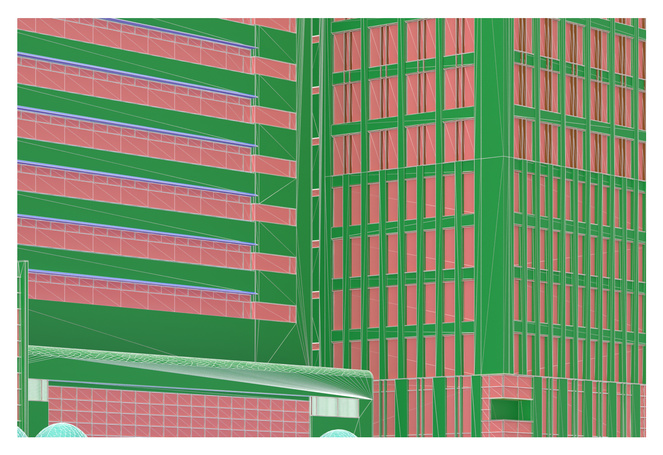}}
  \par\vspace{4pt}
  {\setlength{\tabcolsep}{0pt}\renewcommand{\arraystretch}{1.0}%
  \begin{tabular}{@{}*{5}{p{1.3750in}}@{}}
    \textcolor[HTML]{14A846}{\rule{0.6em}{0.6em}}\,wall & \textcolor[HTML]{189EA9}{\rule{0.6em}{0.6em}}\,stair & \textcolor[HTML]{E15E12}{\rule{0.6em}{0.6em}}\,column & \textcolor[HTML]{47ACCF}{\rule{0.6em}{0.6em}}\,equipment & \textcolor[HTML]{805FDA}{\rule{0.6em}{0.6em}}\,guardrail \\
    \textcolor[HTML]{FF8A88}{\rule{0.6em}{0.6em}}\,window & \textcolor[HTML]{56C7B8}{\rule{0.6em}{0.6em}}\,tree & \textcolor[HTML]{78AF72}{\rule{0.6em}{0.6em}}\,road marking & \textcolor[HTML]{CB7DCE}{\rule{0.6em}{0.6em}}\,equipment base & \textcolor[HTML]{C77609}{\rule{0.6em}{0.6em}}\,mailbox \\
    \textcolor[HTML]{9C379C}{\rule{0.6em}{0.6em}}\,roof & \textcolor[HTML]{DD89FD}{\rule{0.6em}{0.6em}}\,planting & \textcolor[HTML]{C44085}{\rule{0.6em}{0.6em}}\,steel frame & \textcolor[HTML]{02C3F4}{\rule{0.6em}{0.6em}}\,building sign & \textcolor[HTML]{D68292}{\rule{0.6em}{0.6em}}\,bollard \\
    \textcolor[HTML]{905C16}{\rule{0.6em}{0.6em}}\,mullion & \textcolor[HTML]{B92844}{\rule{0.6em}{0.6em}}\,gutter & \textcolor[HTML]{44A07B}{\rule{0.6em}{0.6em}}\,hatch & \textcolor[HTML]{E45366}{\rule{0.6em}{0.6em}}\,outdoor air conditioner unit & \textcolor[HTML]{FA7ED5}{\rule{0.6em}{0.6em}}\,chair \\
    \textcolor[HTML]{5BA1F5}{\rule{0.6em}{0.6em}}\,floor & \textcolor[HTML]{A3C003}{\rule{0.6em}{0.6em}}\,ceiling & \textcolor[HTML]{DE97C6}{\rule{0.6em}{0.6em}}\,lighting & \textcolor[HTML]{577AB8}{\rule{0.6em}{0.6em}}\,electrical equipment & \textcolor[HTML]{618917}{\rule{0.6em}{0.6em}}\,planter \\
    \textcolor[HTML]{315FCF}{\rule{0.6em}{0.6em}}\,roadway & \textcolor[HTML]{6D7EF7}{\rule{0.6em}{0.6em}}\,canopy & \textcolor[HTML]{B06154}{\rule{0.6em}{0.6em}}\,drain grating & \textcolor[HTML]{D38B61}{\rule{0.6em}{0.6em}}\,tactile paving & \textcolor[HTML]{9590F3}{\rule{0.6em}{0.6em}}\,camera \\
    \textcolor[HTML]{017C5D}{\rule{0.6em}{0.6em}}\,facade panel & \textcolor[HTML]{E4A334}{\rule{0.6em}{0.6em}}\,signboard & \textcolor[HTML]{8E80C7}{\rule{0.6em}{0.6em}}\,fence & \textcolor[HTML]{6B6E18}{\rule{0.6em}{0.6em}}\,traffic cone & \textcolor[HTML]{4F93C7}{\rule{0.6em}{0.6em}}\,table \\
    \textcolor[HTML]{2CD17A}{\rule{0.6em}{0.6em}}\,building element & \textcolor[HTML]{AEA6F0}{\rule{0.6em}{0.6em}}\,handrail & \textcolor[HTML]{F167A2}{\rule{0.6em}{0.6em}}\,traffic sign & \textcolor[HTML]{FA6A57}{\rule{0.6em}{0.6em}}\,ramp & \textcolor[HTML]{8045BB}{\rule{0.6em}{0.6em}}\,overhead wire \\
    \textcolor[HTML]{BA719A}{\rule{0.6em}{0.6em}}\,sidewalk & \textcolor[HTML]{6F5B9E}{\rule{0.6em}{0.6em}}\,curb & \textcolor[HTML]{97649F}{\rule{0.6em}{0.6em}}\,vent & \textcolor[HTML]{B5B765}{\rule{0.6em}{0.6em}}\,utility pole & \textcolor[HTML]{048FF4}{\rule{0.6em}{0.6em}}\,emergency access window \\
    \textcolor[HTML]{9B8D3A}{\rule{0.6em}{0.6em}}\,eaves & \textcolor[HTML]{AD67DC}{\rule{0.6em}{0.6em}}\,pipe & \textcolor[HTML]{6CB52E}{\rule{0.6em}{0.6em}}\,beam & \textcolor[HTML]{CF4232}{\rule{0.6em}{0.6em}}\,trash bin & \textcolor[HTML]{BE9A04}{\rule{0.6em}{0.6em}}\,support bracket \\
    \textcolor[HTML]{04729B}{\rule{0.6em}{0.6em}}\,door & \textcolor[HTML]{964D6F}{\rule{0.6em}{0.6em}}\,ground & \textcolor[HTML]{CC5AB5}{\rule{0.6em}{0.6em}}\,post box & \textcolor[HTML]{AA4423}{\rule{0.6em}{0.6em}}\,fire water inlet &  \\
  \end{tabular}}
  \caption{\textbf{Qualitative comparison of semantic segmentation on a test block of City blocks.} Our generated mesh (top) is colored by the predicted class of each face, and the GT (bottom) shows the ground-truth classes. The first row shows the whole block from four positions around it, and the second row a closer view from each position.}
  \label{fig:supp-seg-bim-1}
\end{figure*}

\begin{figure*}[p]
  \centering
  \scriptsize\sffamily
  \parbox[c]{0.1384in}{\includegraphics{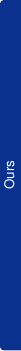}}\hspace{2pt}%
  \parbox[c]{\dimexpr\linewidth-0.1384in-2pt\relax}{\offinterlineskip
    \includegraphics[width=1.6565in]{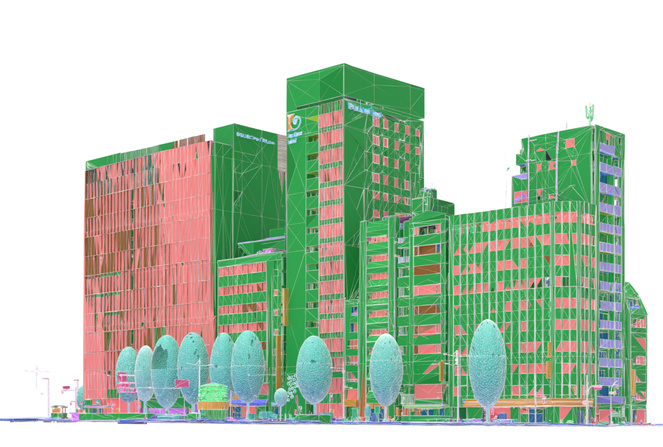}\hspace{2pt}\includegraphics[width=1.6565in]{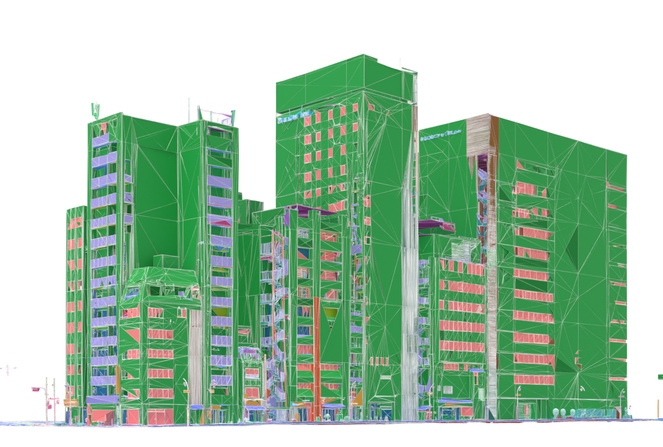}\hspace{2pt}\includegraphics[width=1.6565in]{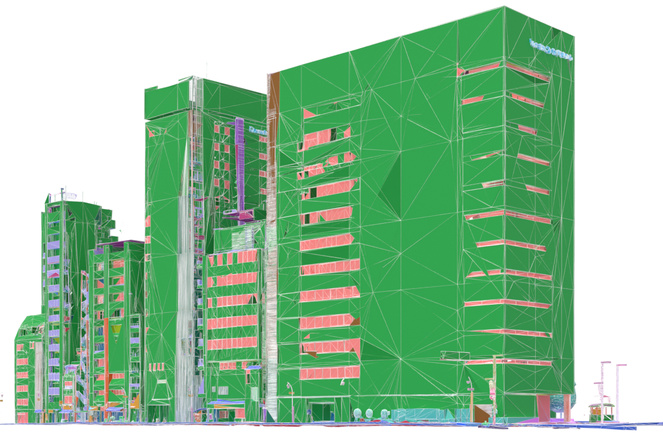}\hspace{2pt}\includegraphics[width=1.6565in]{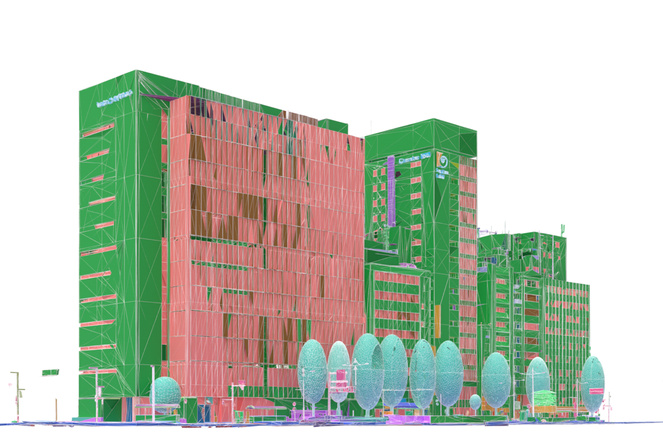}\par\vspace{2pt}
    \includegraphics[width=1.6565in]{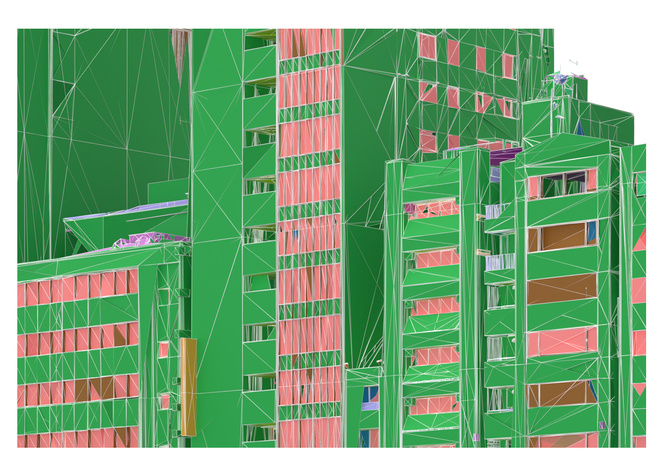}\hspace{2pt}\includegraphics[width=1.6565in]{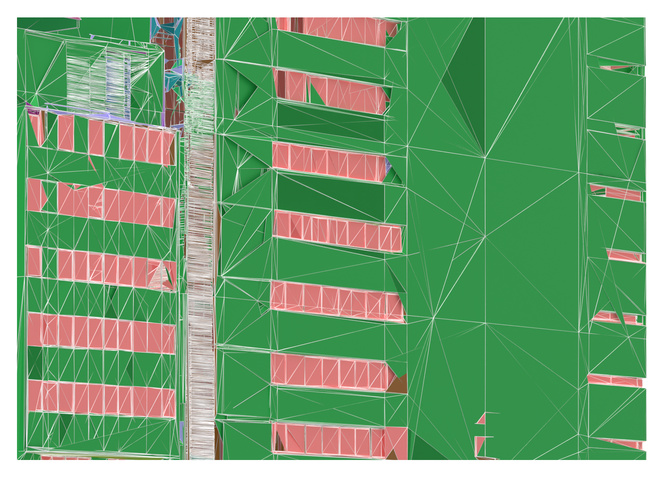}\hspace{2pt}\includegraphics[width=1.6565in]{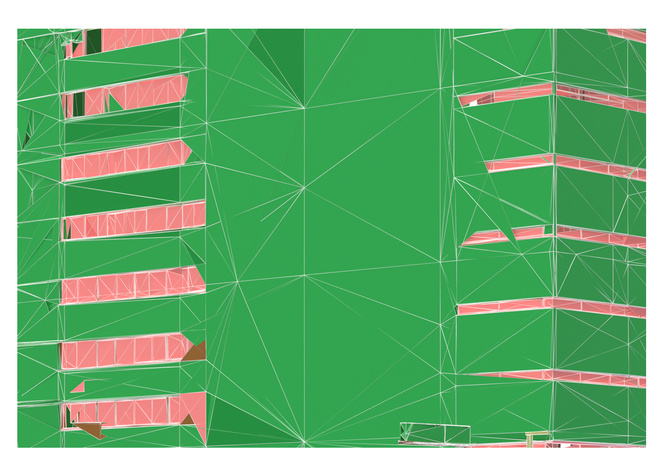}\hspace{2pt}\includegraphics[width=1.6565in]{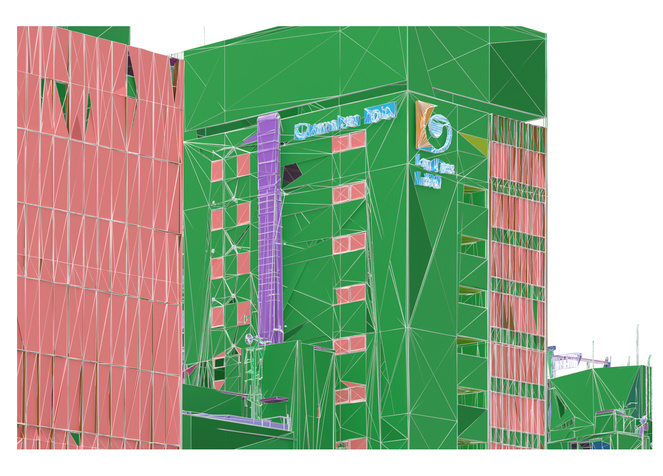}}
  \par\vspace{6pt}
  \parbox[c]{0.1384in}{\includegraphics{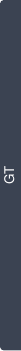}}\hspace{2pt}%
  \parbox[c]{\dimexpr\linewidth-0.1384in-2pt\relax}{\offinterlineskip
    \includegraphics[width=1.6565in]{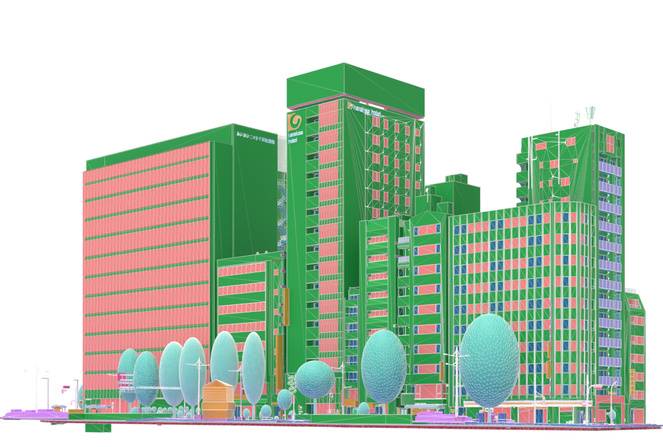}\hspace{2pt}\includegraphics[width=1.6565in]{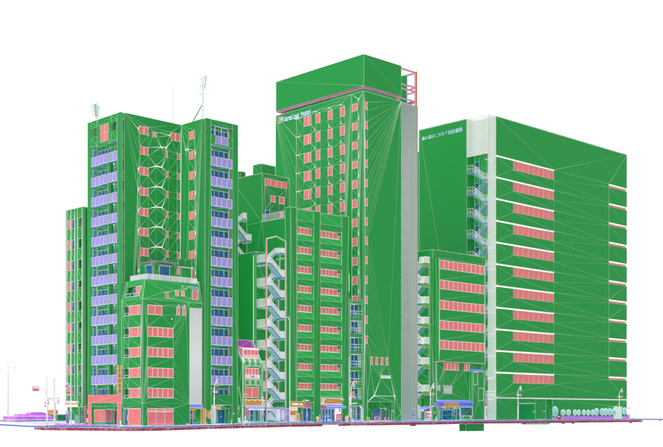}\hspace{2pt}\includegraphics[width=1.6565in]{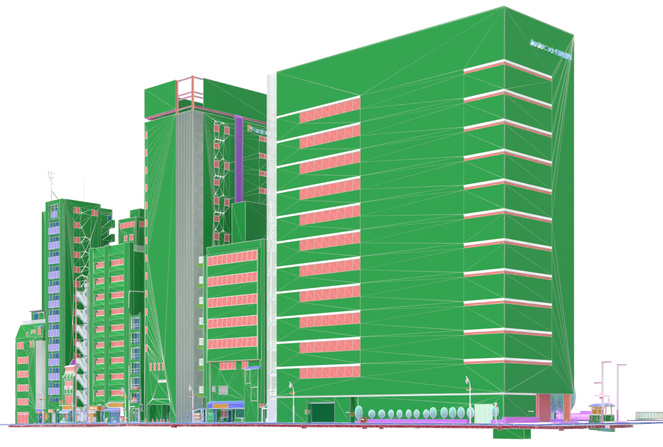}\hspace{2pt}\includegraphics[width=1.6565in]{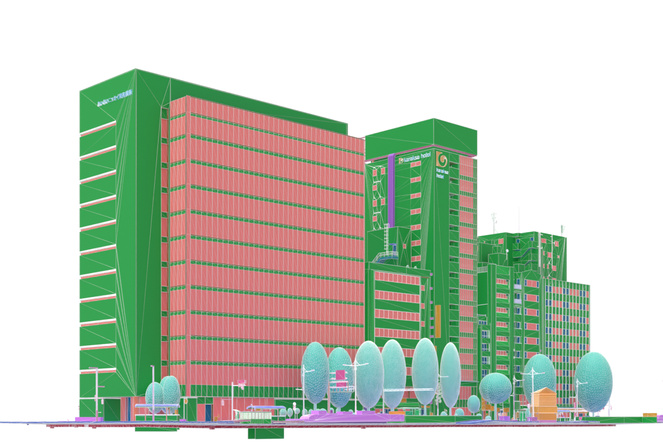}\par\vspace{2pt}
    \includegraphics[width=1.6565in]{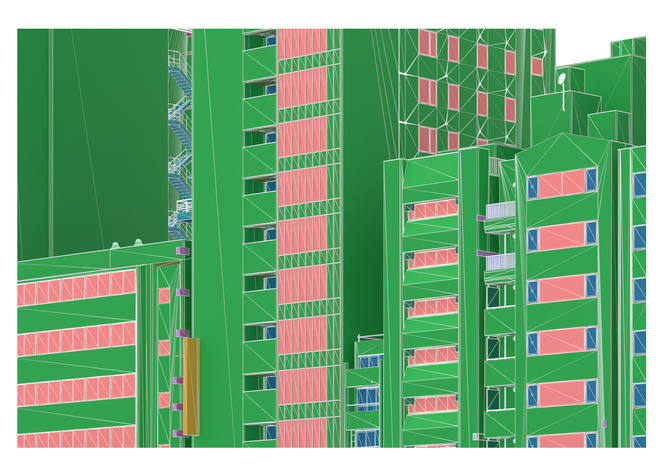}\hspace{2pt}\includegraphics[width=1.6565in]{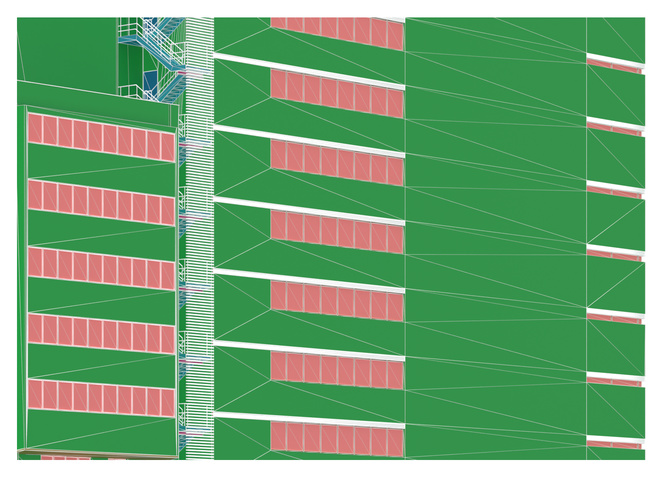}\hspace{2pt}\includegraphics[width=1.6565in]{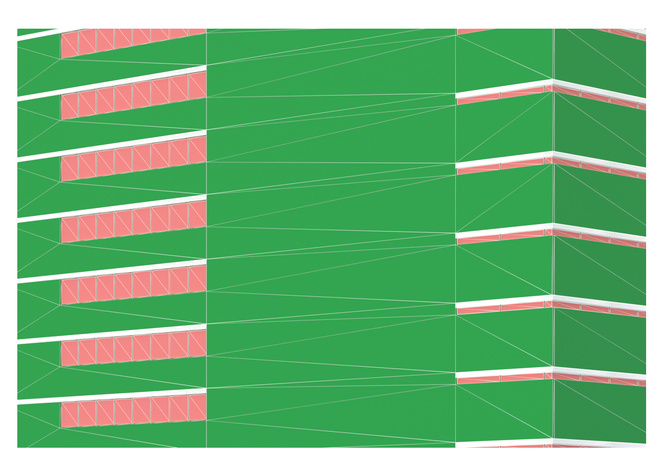}\hspace{2pt}\includegraphics[width=1.6565in]{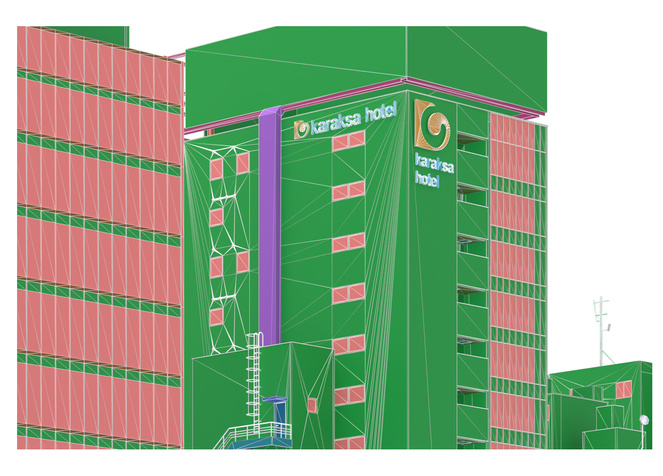}}
  \par\vspace{4pt}
  {\setlength{\tabcolsep}{0pt}\renewcommand{\arraystretch}{1.0}%
  \begin{tabular}{@{}*{5}{p{1.3750in}}@{}}
    \textcolor[HTML]{14A846}{\rule{0.6em}{0.6em}}\,wall & \textcolor[HTML]{189EA9}{\rule{0.6em}{0.6em}}\,stair & \textcolor[HTML]{E15E12}{\rule{0.6em}{0.6em}}\,column & \textcolor[HTML]{47ACCF}{\rule{0.6em}{0.6em}}\,equipment & \textcolor[HTML]{805FDA}{\rule{0.6em}{0.6em}}\,guardrail \\
    \textcolor[HTML]{FF8A88}{\rule{0.6em}{0.6em}}\,window & \textcolor[HTML]{56C7B8}{\rule{0.6em}{0.6em}}\,tree & \textcolor[HTML]{78AF72}{\rule{0.6em}{0.6em}}\,road marking & \textcolor[HTML]{CB7DCE}{\rule{0.6em}{0.6em}}\,equipment base & \textcolor[HTML]{C77609}{\rule{0.6em}{0.6em}}\,mailbox \\
    \textcolor[HTML]{9C379C}{\rule{0.6em}{0.6em}}\,roof & \textcolor[HTML]{DD89FD}{\rule{0.6em}{0.6em}}\,planting & \textcolor[HTML]{C44085}{\rule{0.6em}{0.6em}}\,steel frame & \textcolor[HTML]{02C3F4}{\rule{0.6em}{0.6em}}\,building sign & \textcolor[HTML]{D68292}{\rule{0.6em}{0.6em}}\,bollard \\
    \textcolor[HTML]{905C16}{\rule{0.6em}{0.6em}}\,mullion & \textcolor[HTML]{B92844}{\rule{0.6em}{0.6em}}\,gutter & \textcolor[HTML]{44A07B}{\rule{0.6em}{0.6em}}\,hatch & \textcolor[HTML]{E45366}{\rule{0.6em}{0.6em}}\,outdoor air conditioner unit & \textcolor[HTML]{FA7ED5}{\rule{0.6em}{0.6em}}\,chair \\
    \textcolor[HTML]{5BA1F5}{\rule{0.6em}{0.6em}}\,floor & \textcolor[HTML]{A3C003}{\rule{0.6em}{0.6em}}\,ceiling & \textcolor[HTML]{DE97C6}{\rule{0.6em}{0.6em}}\,lighting & \textcolor[HTML]{577AB8}{\rule{0.6em}{0.6em}}\,electrical equipment & \textcolor[HTML]{618917}{\rule{0.6em}{0.6em}}\,planter \\
    \textcolor[HTML]{315FCF}{\rule{0.6em}{0.6em}}\,roadway & \textcolor[HTML]{6D7EF7}{\rule{0.6em}{0.6em}}\,canopy & \textcolor[HTML]{B06154}{\rule{0.6em}{0.6em}}\,drain grating & \textcolor[HTML]{D38B61}{\rule{0.6em}{0.6em}}\,tactile paving & \textcolor[HTML]{9590F3}{\rule{0.6em}{0.6em}}\,camera \\
    \textcolor[HTML]{017C5D}{\rule{0.6em}{0.6em}}\,facade panel & \textcolor[HTML]{E4A334}{\rule{0.6em}{0.6em}}\,signboard & \textcolor[HTML]{8E80C7}{\rule{0.6em}{0.6em}}\,fence & \textcolor[HTML]{6B6E18}{\rule{0.6em}{0.6em}}\,traffic cone & \textcolor[HTML]{4F93C7}{\rule{0.6em}{0.6em}}\,table \\
    \textcolor[HTML]{2CD17A}{\rule{0.6em}{0.6em}}\,building element & \textcolor[HTML]{AEA6F0}{\rule{0.6em}{0.6em}}\,handrail & \textcolor[HTML]{F167A2}{\rule{0.6em}{0.6em}}\,traffic sign & \textcolor[HTML]{FA6A57}{\rule{0.6em}{0.6em}}\,ramp & \textcolor[HTML]{8045BB}{\rule{0.6em}{0.6em}}\,overhead wire \\
    \textcolor[HTML]{BA719A}{\rule{0.6em}{0.6em}}\,sidewalk & \textcolor[HTML]{6F5B9E}{\rule{0.6em}{0.6em}}\,curb & \textcolor[HTML]{97649F}{\rule{0.6em}{0.6em}}\,vent & \textcolor[HTML]{B5B765}{\rule{0.6em}{0.6em}}\,utility pole & \textcolor[HTML]{048FF4}{\rule{0.6em}{0.6em}}\,emergency access window \\
    \textcolor[HTML]{9B8D3A}{\rule{0.6em}{0.6em}}\,eaves & \textcolor[HTML]{AD67DC}{\rule{0.6em}{0.6em}}\,pipe & \textcolor[HTML]{6CB52E}{\rule{0.6em}{0.6em}}\,beam & \textcolor[HTML]{CF4232}{\rule{0.6em}{0.6em}}\,trash bin & \textcolor[HTML]{BE9A04}{\rule{0.6em}{0.6em}}\,support bracket \\
    \textcolor[HTML]{04729B}{\rule{0.6em}{0.6em}}\,door & \textcolor[HTML]{964D6F}{\rule{0.6em}{0.6em}}\,ground & \textcolor[HTML]{CC5AB5}{\rule{0.6em}{0.6em}}\,post box & \textcolor[HTML]{AA4423}{\rule{0.6em}{0.6em}}\,fire water inlet &  \\
  \end{tabular}}
  \caption{\textbf{Qualitative comparison of semantic segmentation on a test block of City blocks.} Our generated mesh (top) is colored by the predicted class of each face, and the GT (bottom) shows the ground-truth classes. The first row shows the whole block from four positions around it, and the second row a closer view from each position.}
  \label{fig:supp-seg-bim-2}
\end{figure*}

\begin{figure*}[p]
  \centering
  \scriptsize\sffamily
  \parbox[c]{0.1384in}{\includegraphics{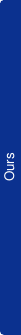}}\hspace{2pt}%
  \parbox[c]{\dimexpr\linewidth-0.1384in-2pt\relax}{\offinterlineskip
    \includegraphics[width=1.6565in]{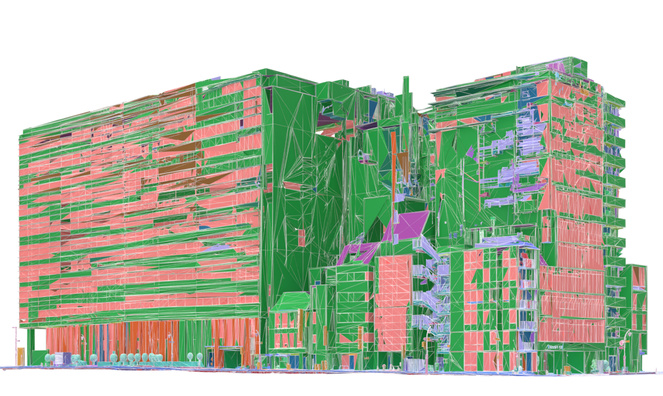}\hspace{2pt}\includegraphics[width=1.6565in]{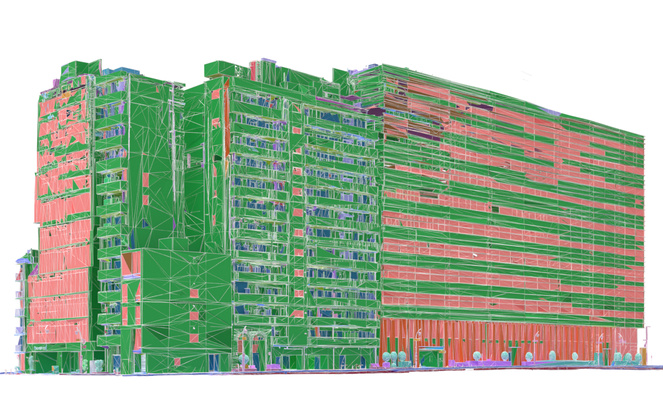}\hspace{2pt}\includegraphics[width=1.6565in]{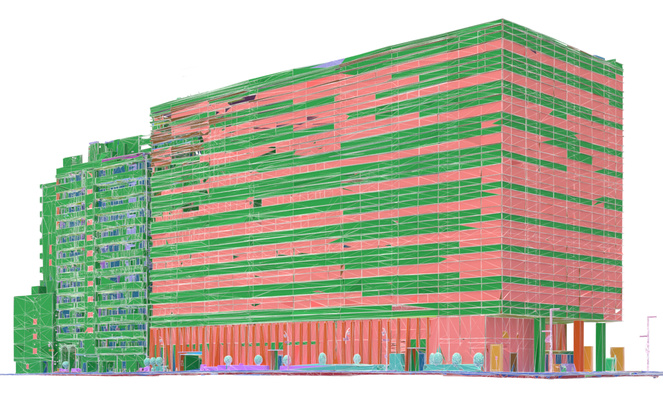}\hspace{2pt}\includegraphics[width=1.6565in]{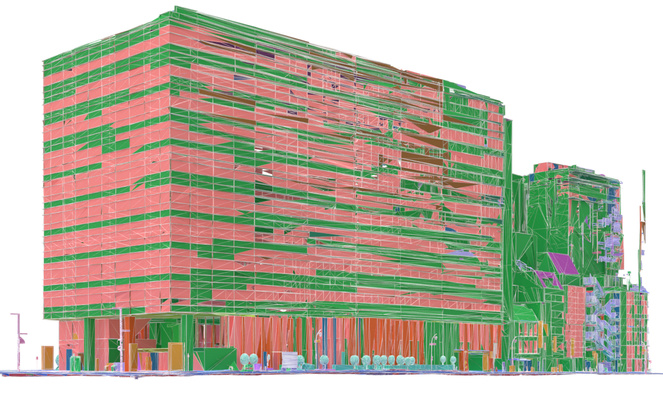}\par\vspace{2pt}
    \includegraphics[width=1.6565in]{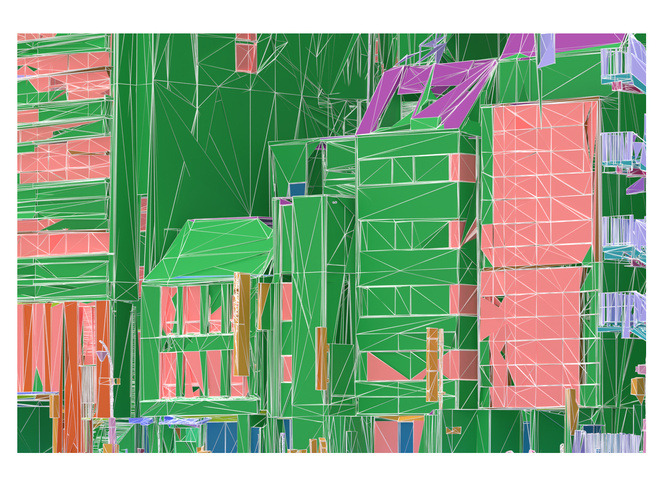}\hspace{2pt}\includegraphics[width=1.6565in]{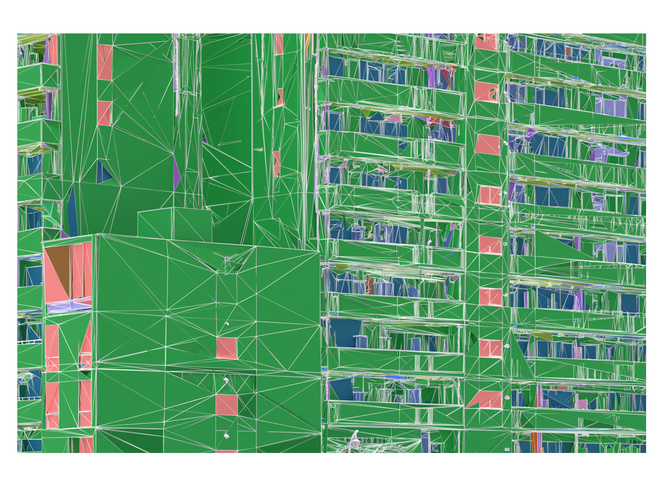}\hspace{2pt}\includegraphics[width=1.6565in]{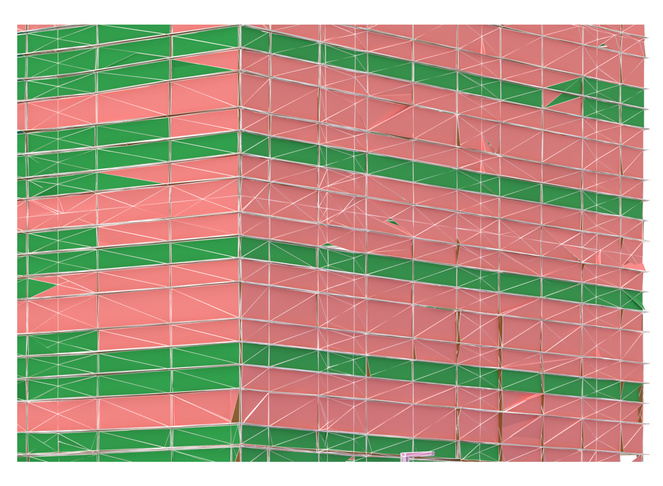}\hspace{2pt}\includegraphics[width=1.6565in]{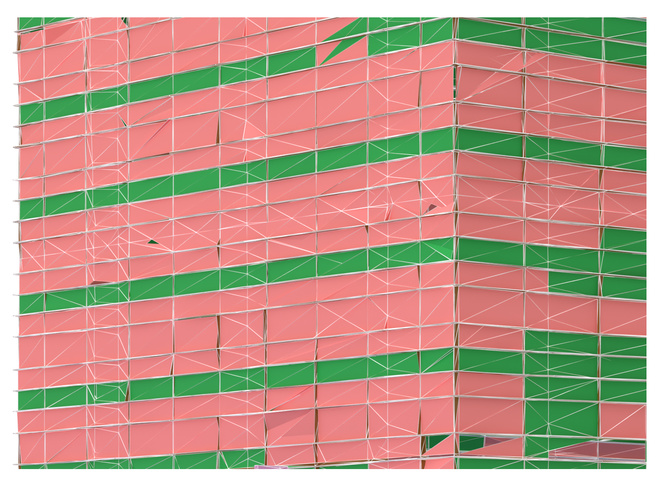}}
  \par\vspace{6pt}
  \parbox[c]{0.1384in}{\includegraphics{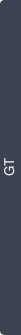}}\hspace{2pt}%
  \parbox[c]{\dimexpr\linewidth-0.1384in-2pt\relax}{\offinterlineskip
    \includegraphics[width=1.6565in]{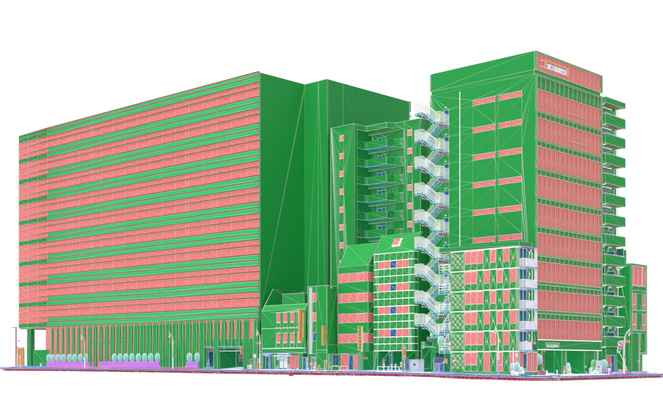}\hspace{2pt}\includegraphics[width=1.6565in]{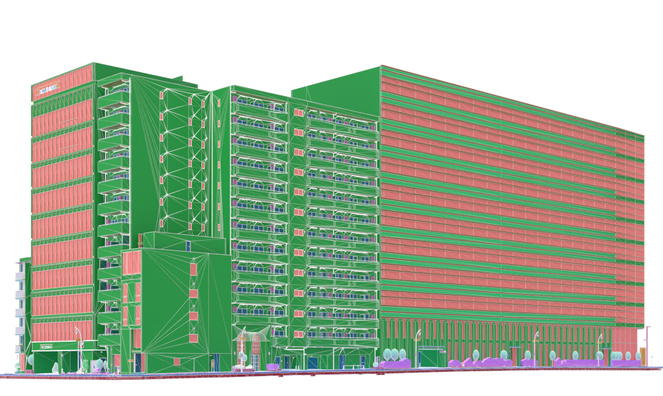}\hspace{2pt}\includegraphics[width=1.6565in]{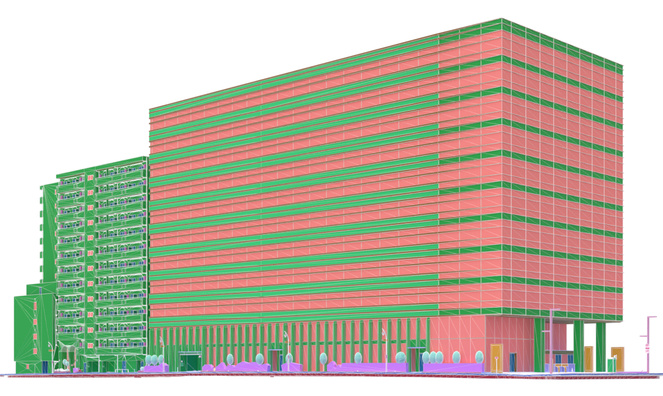}\hspace{2pt}\includegraphics[width=1.6565in]{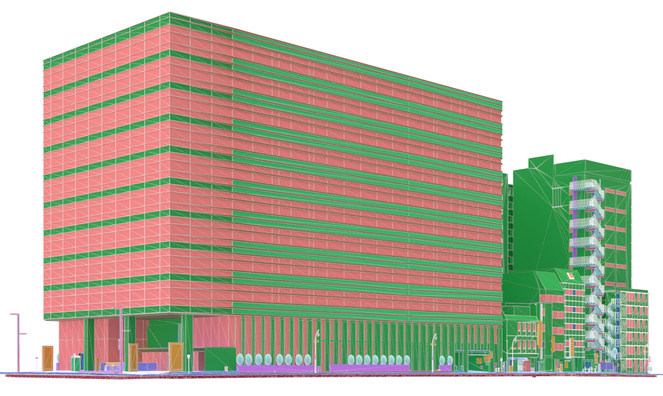}\par\vspace{2pt}
    \includegraphics[width=1.6565in]{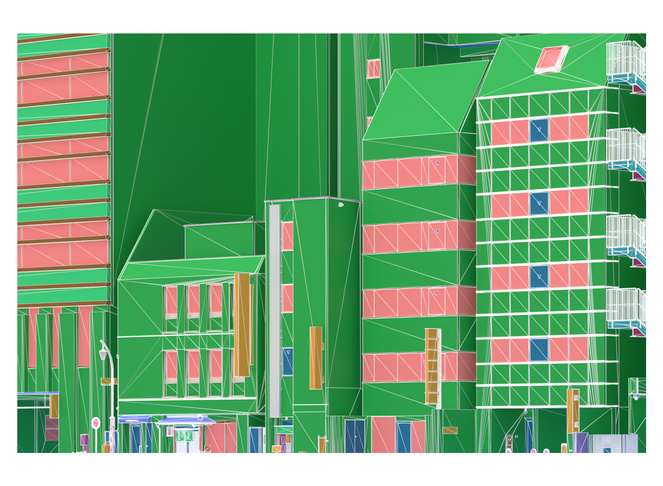}\hspace{2pt}\includegraphics[width=1.6565in]{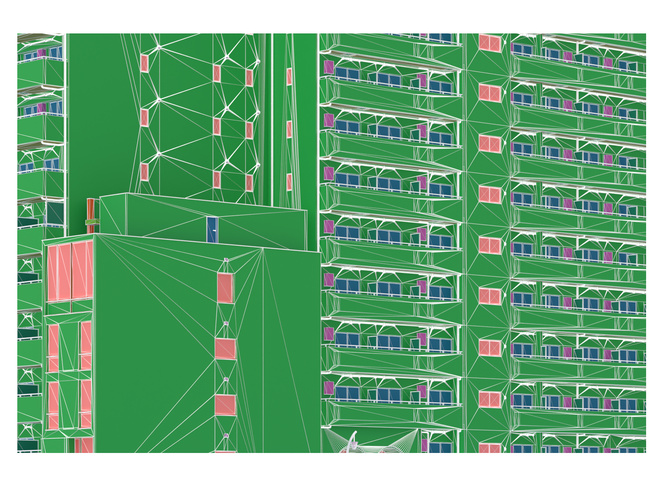}\hspace{2pt}\includegraphics[width=1.6565in]{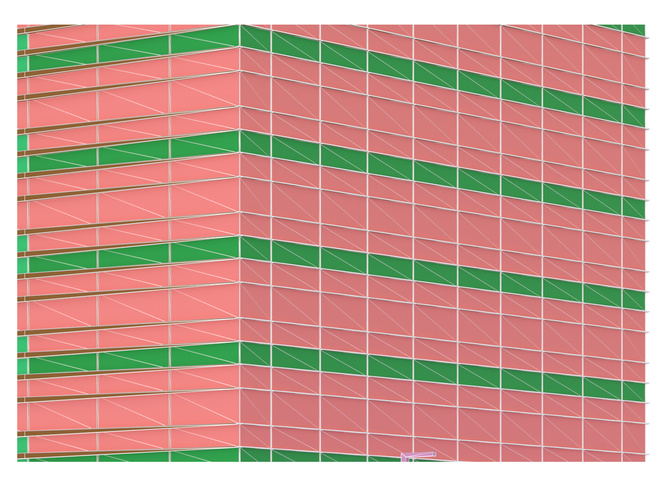}\hspace{2pt}\includegraphics[width=1.6565in]{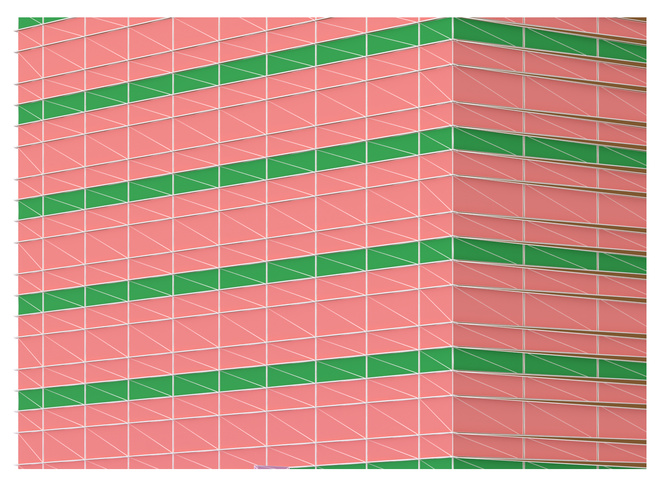}}
  \par\vspace{4pt}
  {\setlength{\tabcolsep}{0pt}\renewcommand{\arraystretch}{1.0}%
  \begin{tabular}{@{}*{5}{p{1.3750in}}@{}}
    \textcolor[HTML]{14A846}{\rule{0.6em}{0.6em}}\,wall & \textcolor[HTML]{189EA9}{\rule{0.6em}{0.6em}}\,stair & \textcolor[HTML]{E15E12}{\rule{0.6em}{0.6em}}\,column & \textcolor[HTML]{47ACCF}{\rule{0.6em}{0.6em}}\,equipment & \textcolor[HTML]{805FDA}{\rule{0.6em}{0.6em}}\,guardrail \\
    \textcolor[HTML]{FF8A88}{\rule{0.6em}{0.6em}}\,window & \textcolor[HTML]{56C7B8}{\rule{0.6em}{0.6em}}\,tree & \textcolor[HTML]{78AF72}{\rule{0.6em}{0.6em}}\,road marking & \textcolor[HTML]{CB7DCE}{\rule{0.6em}{0.6em}}\,equipment base & \textcolor[HTML]{C77609}{\rule{0.6em}{0.6em}}\,mailbox \\
    \textcolor[HTML]{9C379C}{\rule{0.6em}{0.6em}}\,roof & \textcolor[HTML]{DD89FD}{\rule{0.6em}{0.6em}}\,planting & \textcolor[HTML]{C44085}{\rule{0.6em}{0.6em}}\,steel frame & \textcolor[HTML]{02C3F4}{\rule{0.6em}{0.6em}}\,building sign & \textcolor[HTML]{D68292}{\rule{0.6em}{0.6em}}\,bollard \\
    \textcolor[HTML]{905C16}{\rule{0.6em}{0.6em}}\,mullion & \textcolor[HTML]{B92844}{\rule{0.6em}{0.6em}}\,gutter & \textcolor[HTML]{44A07B}{\rule{0.6em}{0.6em}}\,hatch & \textcolor[HTML]{E45366}{\rule{0.6em}{0.6em}}\,outdoor air conditioner unit & \textcolor[HTML]{FA7ED5}{\rule{0.6em}{0.6em}}\,chair \\
    \textcolor[HTML]{5BA1F5}{\rule{0.6em}{0.6em}}\,floor & \textcolor[HTML]{A3C003}{\rule{0.6em}{0.6em}}\,ceiling & \textcolor[HTML]{DE97C6}{\rule{0.6em}{0.6em}}\,lighting & \textcolor[HTML]{577AB8}{\rule{0.6em}{0.6em}}\,electrical equipment & \textcolor[HTML]{618917}{\rule{0.6em}{0.6em}}\,planter \\
    \textcolor[HTML]{315FCF}{\rule{0.6em}{0.6em}}\,roadway & \textcolor[HTML]{6D7EF7}{\rule{0.6em}{0.6em}}\,canopy & \textcolor[HTML]{B06154}{\rule{0.6em}{0.6em}}\,drain grating & \textcolor[HTML]{D38B61}{\rule{0.6em}{0.6em}}\,tactile paving & \textcolor[HTML]{9590F3}{\rule{0.6em}{0.6em}}\,camera \\
    \textcolor[HTML]{017C5D}{\rule{0.6em}{0.6em}}\,facade panel & \textcolor[HTML]{E4A334}{\rule{0.6em}{0.6em}}\,signboard & \textcolor[HTML]{8E80C7}{\rule{0.6em}{0.6em}}\,fence & \textcolor[HTML]{6B6E18}{\rule{0.6em}{0.6em}}\,traffic cone & \textcolor[HTML]{4F93C7}{\rule{0.6em}{0.6em}}\,table \\
    \textcolor[HTML]{2CD17A}{\rule{0.6em}{0.6em}}\,building element & \textcolor[HTML]{AEA6F0}{\rule{0.6em}{0.6em}}\,handrail & \textcolor[HTML]{F167A2}{\rule{0.6em}{0.6em}}\,traffic sign & \textcolor[HTML]{FA6A57}{\rule{0.6em}{0.6em}}\,ramp & \textcolor[HTML]{8045BB}{\rule{0.6em}{0.6em}}\,overhead wire \\
    \textcolor[HTML]{BA719A}{\rule{0.6em}{0.6em}}\,sidewalk & \textcolor[HTML]{6F5B9E}{\rule{0.6em}{0.6em}}\,curb & \textcolor[HTML]{97649F}{\rule{0.6em}{0.6em}}\,vent & \textcolor[HTML]{B5B765}{\rule{0.6em}{0.6em}}\,utility pole & \textcolor[HTML]{048FF4}{\rule{0.6em}{0.6em}}\,emergency access window \\
    \textcolor[HTML]{9B8D3A}{\rule{0.6em}{0.6em}}\,eaves & \textcolor[HTML]{AD67DC}{\rule{0.6em}{0.6em}}\,pipe & \textcolor[HTML]{6CB52E}{\rule{0.6em}{0.6em}}\,beam & \textcolor[HTML]{CF4232}{\rule{0.6em}{0.6em}}\,trash bin & \textcolor[HTML]{BE9A04}{\rule{0.6em}{0.6em}}\,support bracket \\
    \textcolor[HTML]{04729B}{\rule{0.6em}{0.6em}}\,door & \textcolor[HTML]{964D6F}{\rule{0.6em}{0.6em}}\,ground & \textcolor[HTML]{CC5AB5}{\rule{0.6em}{0.6em}}\,post box & \textcolor[HTML]{AA4423}{\rule{0.6em}{0.6em}}\,fire water inlet &  \\
  \end{tabular}}
  \caption{\textbf{Qualitative comparison of semantic segmentation on a test block of City blocks.} Our generated mesh (top) is colored by the predicted class of each face, and the GT (bottom) shows the ground-truth classes. The first row shows the whole block from four positions around it, and the second row a closer view from each position.}
  \label{fig:supp-seg-bim-3}
\end{figure*}

\section{Dataset details}
\label{sec:suppl-data}
\subsection{Toys4K}
We use Toys4K~\cite{stojanov2021toys4k} to evaluate low-poly mesh generation at the object level. Of the 3,229 Toys4K objects used by TRELLIS~\cite{xiang2025trellis}, 1,837 have fewer than 5,000 vertices. We exclude objects with alpha-masked textures, since parts of their meshes are invisible in the images. We draw 500 of the rest at random with a fixed seed. The 500 objects cover 100 categories, with a median of 772 vertices and 1,498 faces. The ground truth of each object is its artist mesh, triangulated and scaled so that its longest side spans $[-0.5,0.5]$. Each object is rendered at $512\times512$ from 16 views in directions spread over the sphere. Each view has a random field of view between $10^\circ$ and $100^\circ$, a camera distance at which the object roughly fills the image, and a random roll of up to 1 radian. T3lescope, MeshBDF, and our method take these views. The other methods take the dense mesh that T3lescope reconstructs from the same views, and MeshBDF on the dense mesh takes both the views and the dense mesh.

\subsection{ScanNet++}
We use ScanNet++~\cite{yeshwanth2023scannetpp} to evaluate low-poly mesh generation and semantic segmentation at the scene level. The 10 scenes are 09c1414f1b, 21d970d8de, 27dd4da69e, 3db0a1c8f3, 578511c8a9, 5f99900f09, a8bf42d646, ac48a9b736, bde1e479ad, and c4c04e6d6c. They are the 10 of the 50 validation scenes with the largest bounding-box volume of the ground-truth scan, from 239 to 754\,m$^3$. As in T3lescope~\cite{noguchi2026t3lescope}, the 32 input images of a scene are chosen by farthest point sampling on the camera centers.

\subsection{City blocks}
We use City blocks~\cite{noguchi2026t3lescope} to evaluate low-poly mesh generation and semantic segmentation on large outdoor scenes. We use the three test blocks of T3lescope. The 256 street-level images of a block are chosen by farthest point sampling on the horizontal positions of the camera centers. The 54 classes are mapped from the names of the BIM elements and include objects other than buildings, such as street trees and utility poles. None of our models, including the VAEs, is trained on the three test blocks.

\subsection{Scene evaluation}
We follow the protocol of T3lescope~\cite{noguchi2026t3lescope}. On ScanNet++~\cite{yeshwanth2023scannetpp}, the ground truth and the prediction are compared through a virtual scan from the held-out views. On City blocks~\cite{noguchi2026t3lescope}, the BIM model covers only part of the area seen in the images, so we drop the predicted faces whose centroid lies outside the footprint of the ground truth. The footprint is a 1\,m raster of the ground truth projected onto the ground. On both datasets, NC compares the normals of each sampled point and its nearest point on the other mesh, and a pair farther apart than 20\,cm scores 0.

\section{Ablation details}
\label{sec:suppl-ablation}
\begin{table}[t]
  \centering
  \scriptsize
  \setlength{\tabcolsep}{3pt}
  \newsavebox{\ablationsuppa}
\sbox{\ablationsuppa}{\begin{tabular}{llccccc}
    \toprule
    \multicolumn{2}{l}{\textbf{(a) Cell seams}} & \multicolumn{2}{c}{Gap (vox.) $\downarrow$} & Open $\downarrow$ & \multicolumn{2}{c}{Normal dev. ($^\circ$) $\downarrow$} \\
    \cmidrule(lr){3-4}\cmidrule(lr){6-7}
     & & mean & p95 & (\%) & mean & p95 \\
    \midrule
    ScanNet++ & w/o MultiDiffusion & 0.355 & 2.23 & 16.4 & 8.53 & 48.5 \\
     & w/o stitch vertices & 0.574 & 2.60 & 21.5 & 25.0 & 79.3 \\
     & Ours & \textbf{0.273} & \textbf{1.89} & \textbf{10.7} & \textbf{6.39} & \textbf{37.0} \\
    \midrule
    City blocks & w/o MultiDiffusion & 0.320 & 2.21 & 17.2 & 9.79 & 55.9 \\
     & w/o stitch vertices & 0.674 & 2.99 & 41.3 & 24.4 & 85.9 \\
     & Ours & \textbf{0.230} & \textbf{1.76} & \textbf{11.0} & \textbf{6.24} & \textbf{30.8} \\
    \bottomrule
  \end{tabular}}%
  \usebox{\ablationsuppa}\\[3pt]
  \begin{tabular*}{\wd\ablationsuppa}{@{\extracolsep{\fill}}llcccc}
    \toprule
    \multicolumn{2}{l}{\textbf{(b) Edge field}} & \multicolumn{2}{c}{Stitch F1 $\uparrow$} & \multicolumn{2}{c}{Mesh F1 $\uparrow$} \\
    \cmidrule(lr){3-4}\cmidrule(lr){5-6}
     & & vertex & edge & vertex & edge \\
    \midrule
    3D-FRONT & w/o edge field & 0.532 & 0.247 & 0.480 & 0.254 \\
     & Ours & \textbf{0.544} & \textbf{0.277} & \textbf{0.488} & \textbf{0.275} \\
    \midrule
    City blocks & w/o edge field & 0.492 & 0.231 & 0.631 & \textbf{0.399} \\
     & Ours & \textbf{0.520} & \textbf{0.259} & \textbf{0.637} & 0.395 \\
    \bottomrule
  \end{tabular*}\\[3pt]
  \begin{tabular*}{\wd\ablationsuppa}{@{\extracolsep{\fill}}llccc}
    \toprule
    \multicolumn{2}{l}{\textbf{(c) Segmentation}} & Flow & \multicolumn{2}{c}{VAE} \\
    \cmidrule(lr){3-3}\cmidrule(lr){4-5}
     & & Gen. geom. & GT geom. & Gen. geom. \\
    \midrule
    City blocks & w/ shape latent & 12.2 & -- & -- \\
     & face queries & -- & 83.1 & 33.5 \\
     & Ours & \textbf{15.3} & \textbf{84.3} & \textbf{41.3} \\
    \bottomrule
  \end{tabular*}
  \caption{\textbf{Additional ablations.} (a) Seams on the cell faces: gap to the other side, fraction of points with no counterpart within 4 vertex voxels (Open), and normal deviation across the face. (b) VAE reconstruction of 32 held-out samples per source. (c) mIoU (\%) on City blocks. Flow: labels generated by the semantic flow; VAE: ground-truth labels encoded and decoded by the VAE. This ablation uses shorter training of the semantic flow (40k steps) and a slightly different training split, which also excludes the three test blocks.}
  \label{tab:ablation-supp}
\end{table}

We ablate four components. MultiDiffusion (\cref{sec:suppl-abl-md}) and the stitch vertices (\cref{sec:suppl-abl-novv}) are compared by the seams between cells, and the edge field (\cref{sec:suppl-abl-edge}) by the reconstruction of the VAE. For the segmentation (\cref{sec:suppl-abl-seg}), we compare two choices of the semantic flow and the semantic decoder by the mIoU. \Cref{tab:ablation-supp} shows the results, and \cref{tab:ablation}~(a) also includes the variant without stitch vertices.
\subsection{MultiDiffusion}
\label{sec:suppl-abl-md}
To test whether MultiDiffusion is effective for scene-level low-poly mesh generation, we compare the seams between cells generated with and without it (\cref{tab:ablation-supp}~(a)). Without MultiDiffusion~\cite{bartal2023multidiffusion}, the flow generates each cell independently without overlap, and we decode the cells with the stitch vertices as in the full model. We measure the seams on all cell faces of the 10 ScanNet++ scenes and the three City blocks of \cref{sec:exp-setup}.

We cut the mesh of each cell at the cell faces and measure how much the two sides of each cell face disagree. Along the cut line of each cell, we place sample points at intervals of a quarter of a vertex voxel. For each sample point, we find the nearest point on the cut line of the other cell. When this point lies within 4 vertex voxels, both sides have a mesh there, and Gap is their distance. Otherwise, the mesh of the other side is missing, and Open is the fraction of such sample points. Normal deviation is the angle between the normals of the two meshes at a sample point. For Gap and Normal deviation, we report the mean and the 95th percentile. MultiDiffusion reduces all three metrics on both datasets.

\subsection{Edge field}
\label{sec:suppl-abl-edge}
To test whether the edge field helps the decoder locate the edges (\cref{sec:method-vae}), we train the VAE without it, with a field encoder that takes only the BDF.
This VAE and the VAE with the edge field (Ours in \cref{tab:ablation-supp}~(b)) are trained for 20k steps, a shorter schedule than that of our final VAE.
We reconstruct 32 held-out samples from each of 3D-FRONT~\cite{fu20213dfront} and City blocks~\cite{noguchi2026t3lescope}.
A predicted vertex matches a ground-truth vertex if both lie in the same vertex voxel, and a predicted edge matches a ground-truth edge if both of its ends match.
Stitch F1 is computed on the stitch vertices and the edges that end at them, and Mesh F1 on the other vertices and edges.
Both are averaged over the samples.
The edge field raises Stitch F1 on both datasets.
For Mesh F1, it raises the scores on 3D-FRONT, and on City blocks the two VAEs differ by less than 0.01.

\subsection{Without stitch vertices}
\label{sec:suppl-abl-novv}
Instead of joining the cells at stitch vertices, the variant without stitch vertices in \cref{tab:ablation}~(a) and \cref{tab:ablation-supp}~(a) decodes each extended cell separately and merges the duplicate vertices and faces where adjacent extended cells overlap.
Its encoder is the frozen encoder of our VAE, so its latent is the same as the one our flow generates.
Only the decoder is trained again, on extended cells.
From the ground-truth mesh of an extended cell, we keep the edges and faces whose vertices all lie inside the extended cell, without cutting the mesh at the cell faces.
The decoder thus learns to output only the vertices inside the extended cell and the edges and faces among them.

At inference, this variant decodes in two passes as our method does.
In the first pass, we decode each extended cell and convert the coordinates of its vertices from the extended cell to the scene.
Adjacent extended cells overlap by 32 vertex voxels, so both can predict a vertex in the same voxel.
We merge such vertices into one, keeping the higher score, and then apply NMS with a radius of 1 vertex voxel to all vertices.
In the second pass, each cell receives the merged vertices inside its extended cell and predicts only the edges and faces among them.
We keep the faces whose vertices all lie inside the extended cell, take the union of the faces of all cells, and merge identical faces from overlapping extended cells.
We then apply the same post-processing as for our method (\cref{sec:suppl-postproc}).
Since each cell outputs only the faces inside its extended cell, a large face that spans several extended cells, such as one on a wall, is left as a hole.

Without stitch vertices, the seams between cells open more often, and Open rises from 10.7\% to 21.5\% on ScanNet++ and from 11.0\% to 41.3\% on City blocks (\cref{tab:ablation-supp}~(a)).
Where both sides have a mesh, the two sides also agree less, and the mean normal deviation rises from 6.39$^\circ$ to 25.0$^\circ$ on ScanNet++ and from 6.24$^\circ$ to 24.4$^\circ$ on City blocks.
The whole scene is less accurate as well, with a CD of 12.20 versus 2.40 on ScanNet++ and 0.621 versus 0.550 on City blocks (\cref{tab:ablation}~(a)).

\subsection{Segmentation}
\label{sec:suppl-abl-seg}
\Cref{tab:ablation-supp}~(c) ablates two choices of \cref{sec:method-seg} on City blocks.

\paragraph{Shape-latent condition.}
In this variant, following the texture flow of TRELLIS.2, the semantic flow is also conditioned on the TRELLIS.2 shape latent of the mesh. This lowers the mIoU, likely because the shape latent is computed from the ground-truth meshes in training but from our generated meshes at inference, which lie outside the training distribution. Without this condition, the semantic flow needs neither $\mathbf{z}_{\mathrm{lp}}$ nor a TRELLIS.2 shape latent, so it is trained separately from the shape and needs no extra encoding of the generated mesh.

\paragraph{Point and face queries.}
We replace the point queries of $\mathcal{D}_{\mathrm{seg}}$ with face queries: like the edge head of $\mathcal{D}_{\mathrm{lp}}$, the decoder predicts the feature of each face from its three vertices, independent of their order. To compare the decoders alone, we encode the ground-truth labels and decode them on a mesh. The two decoders are on par on the ground-truth mesh, but on our generated mesh, the point queries score higher (41.3 vs.\ 33.5 mIoU). The face queries are computed from the vertices of each face and thus depend on how the surface is triangulated, which differs between the generated and the ground-truth meshes. The point queries depend only on the surface itself, through the position and normal of each point.

\section{More results}
\label{sec:suppl-qualitative}
\subsection{More qualitative results}
\cref{fig:qual-toys4k-random,fig:qual-toys4k-random-2} compare the methods of \cref{fig:qual-toys4k} on 16 more Toys4K objects, together with QEM simplified to our face count. QEM spans flat regions with thin triangles, since its error has no term for the shape of the triangles. TriFlow and LATO.2 tend to split flat regions into many small triangles, whereas ours covers them with a few large faces, and MeshAnything V2 and MeshBDF sometimes miss or break thin parts.

\cref{fig:supp-seg-scannetpp} shows the semantic segmentation of four ScanNet++ scenes from above with the ceiling removed, and \cref{fig:supp-seg-scannetpp-pano-1,fig:supp-seg-scannetpp-pano-2} show the same scenes from inside, in a panorama from the middle of each room. \cref{fig:supp-seg-bim-1,fig:supp-seg-bim-2,fig:supp-seg-bim-3} show the three test blocks of City blocks from four positions around each block, with a closer view from each position. More interactive results for objects and scenes are on the \href{https://pfnet-research.github.io/t3ssera/}{project page}.

\subsection{VAE reconstruction}
\begin{table}[t]
  \centering
  \scriptsize
  \setlength{\tabcolsep}{3pt}
  \definecolor{rank1}{HTML}{FFB3B3}
  \definecolor{rank2}{HTML}{FFD9B3}
  \definecolor{rank3}{HTML}{FFFFB3}
  \resizebox{\linewidth}{!}{%
  \begin{tabular}{lccc!{\hspace{0.6em}}c!{\hspace{0.6em}}c!{\hspace{0.6em}}ccc}
    \toprule
    Method & \multicolumn{3}{c}{F1@$\tau$ (\%) $\uparrow$} & CD-$\ell_1$ $\downarrow$ & Dec.\ time (s) $\downarrow$ & \multicolumn{3}{c}{Latent-to-mesh time (s) $\downarrow$} \\
     & Vertex & Edge & Surface & {\scriptsize ($\times 10^{3}$)} & Med. & Med. & P95 & Max \\
    \midrule
    MeshFlow & \phantom{0}6.0 & \phantom{0}1.4 & 43.5 & 5.15 & \textbf{0.01} & 1.14 & \phantom{0}5.94 & 28.2 \\
    LATO.2$^\dagger$ & 50.2 & --- & --- & --- & 0.13 & --- & --- & --- \\
    TriFlow$^\ddagger$ & 74.6 & 57.5 & \textbf{99.5} & \textbf{2.98} & 0.06 & 5.80 & 17.9 & 88.3 \\
    MeshBDF$^\S$ & \textbf{95.0} & 67.6 & 82.9 & 4.57 & 0.02 & 2.71 & \phantom{0}6.86 & 12.4 \\
    \textbf{Ours} & 93.9 & \textbf{82.3} & 98.3 & 3.06 & 0.15 & \textbf{0.21} & \phantom{0}\textbf{0.28} & \phantom{0}\textbf{2.21} \\
    \bottomrule
  \end{tabular}%
  }
  \caption{\textbf{VAE reconstruction on 500 Toys4K objects.} Each VAE encodes and decodes the GT artist mesh, and the decoded output goes through the mesh extraction of the method. F1 uses $\tau = 1/512$ of the longest side of the GT bounding box. F1 and CD-$\ell_1$ are means over successful outputs. MeshFlow's VAE accepts at most 4,096 vertices and a vertex degree of 50, so it skips 29 objects. For LATO.2, only the vertex VAE is scored, by vertex F1. Times are per object on one H100 GPU. Dec.\ is the median time of the decoder, which runs twice for ours (\cref{sec:suppl-postproc}). Latent-to-mesh is the time from the latent to the final mesh, including the decoder, given as the median (Med.), the 95th percentile (P95), and the maximum (Max). The best value in each column is in bold. $^\dagger$Toys4K in training data. $^\ddagger$Given the GT face count. $^\S$Our re-implementation.}
  \label{tab:vae_recon}
\end{table}

To evaluate the VAEs apart from their generative models, we encode the ground-truth mesh of each of the 500 Toys4K objects with the VAE of each of five methods and decode the posterior mean of the latent (\cref{tab:vae_recon}). The decoded output goes through the mesh extraction that the method applies after generation: our post-processing, the flood fill of MeshBDF, the clustering and simplification of TriFlow to the ground-truth face count, and the mesh extraction of MeshFlow. The BDF is a field on the surface, so the VAE of MeshBDF takes the surface as given and decodes the BDF on the dual grid of the ground-truth mesh. LATO.2 has a vertex VAE and a topology VAE. Its topology VAE holds one latent for each ground-truth vertex and thus needs the ground-truth vertices. We therefore report only the vertex F1 of its vertex VAE.

The F1 scores compare the output with the ground truth at a tolerance $\tau$ of 1/512 of the longest side of the ground truth. For vertices, the precision is the fraction of predicted vertices within $\tau$ of a ground-truth vertex, and the recall is the fraction of ground-truth vertices within $\tau$ of a predicted vertex. For edges, we match each end of a predicted edge to the nearest ground-truth vertex within $\tau$. A predicted edge is correct if its two ends are matched to two different ground-truth vertices that form a ground-truth edge. The precision is the fraction of correct predicted edges, and the recall is the fraction of ground-truth edges that a correct predicted edge matches. The surface F1 samples 50,000 points on each mesh and measures their distances to the other mesh.

Our VAE has the highest edge F1, and its vertex and surface F1 are within 1.2 points of the best. MeshBDF reconstructs the vertices as accurately as ours but the surface less accurately (surface F1 of 82.9 versus 98.3). TriFlow reconstructs the surface slightly more accurately than ours but not the vertices and edges (vertex and edge F1 of 74.6 and 57.5 versus 93.9 and 82.3). MeshFlow and the vertex VAE of LATO.2 reach vertex F1 scores of only 6.0 and 50.2.

We measure the times in a separate run on one H100 GPU with one object at a time. The VAEs decode the latents of the ground-truth meshes here, whereas \cref{tab:main-toys4k} times the meshes from generated latents, so the times differ. Our VAE turns the latent into the final mesh in 0.21\,s in the median, 5 to 28 times faster than the other VAEs (1.14 to 5.80\,s). Its maximum time is 2.21\,s, whereas the maximum times of the other VAEs are 12.4 to 88.3\,s. The other methods spend most of this time in the mesh extraction after their decoders. Our decoder alone is slower than theirs, 0.15\,s versus 0.01 to 0.13\,s, since it runs twice (\cref{sec:suppl-postproc}).

\subsection{Runtime analysis}
\begin{table}[t]
  \centering
  \footnotesize
  \setlength{\tabcolsep}{4pt}
  \definecolor{rank1}{HTML}{FFB3B3}
  \definecolor{rank2}{HTML}{FFD9B3}
  \definecolor{rank3}{HTML}{FFFFB3}
  \resizebox{\linewidth}{!}{%
  \begin{tabular}{lcccccc}
    \toprule
    Method & \multicolumn{6}{c}{Time per block (min)} \\
     & T3lescope & Preproc. & Gen. & Dec. & Extract. & Total \\
    \midrule
    \rowcolor[HTML]{EBEBEB}\multicolumn{7}{l}{\textbf{Dense mesh $\rightarrow$ low-poly}} \\
    Mesh Silksong & 51.1 & \phantom{00}2.4 & 186.9 & --- & \phantom{00}2.8 & 243.3 \\
    MeshBDF$^\S$ & 51.1 & \phantom{00}9.0 & \phantom{00}5.2 & 0.3 & \phantom{0}28.6 & \phantom{0}94.2 \\
    LATO.2 & 51.1 & \phantom{00}4.0 & \phantom{0}19.3 & 4.8 & \phantom{00}0.3 & \phantom{0}79.5 \\
    TriFlow$^\dagger$ & 51.1 & 158.0 & \phantom{00}5.8 & 0.5 & 106.1 & 321.6 \\
    \midrule
    \rowcolor[HTML]{EBEBEB}\multicolumn{7}{l}{\textbf{Images $\rightarrow$ low-poly}} \\
    MeshBDF$^\S$ & 51.1 & --- & \phantom{00}5.3 & 0.5 & \phantom{0}28.1 & \phantom{0}85.1 \\
    \textbf{Ours} & 51.1 & --- & \phantom{0}12.6\rlap{$^\P$} & 2.3 & \phantom{00}2.8 & \phantom{0}68.8 \\
    \bottomrule
  \end{tabular}%
  }
  \caption{\textbf{Inference time on City blocks.} Minutes per block, averaged over the three blocks. Times are on one H100 GPU and 8 CPU cores and exclude model loading and kernel compilation. Mesh Silksong, LATO.2, and TriFlow generate several cells in one batch. Preproc.: preprocessing. Gen.: generation. Dec.: decoding. Extract.: extraction of the mesh from the decoded output, including post-processing. MeshBDF from images and ours share the preprocessing of the images with T3lescope, so their preprocessing time is included in the T3lescope column. $^\dagger$Given its default 4,000 faces per cell. $^\S$Our re-implementation. $^\P$Our flow runs with MultiDiffusion over the whole scene, whereas the baselines run cell by cell.}
  \label{tab:timing_bim}
\end{table}

\cref{tab:timing_bim} gives the inference time of each stage, averaged over the three City blocks.
We run each baseline with its released code, except MeshBDF, which we re-implemented.
All methods run on one H100 GPU with 8 CPU cores, and the times exclude model loading and kernel compilation.

Each baseline runs after the full pipeline of T3lescope.
The baselines in the upper part of the table convert the dense mesh of T3lescope into a low-poly mesh.
MeshBDF in the lower part generates its latent from the latent of T3lescope.
The autoregressive Mesh Silksong generates the mesh token by token.
This generation takes 187\,min per block, 3.7 times as long as T3lescope.
In contrast, the field-based methods (TriFlow and MeshBDF) generate their latents in less than 6\,min but take long to extract the mesh.
TriFlow decodes in 0.5\,min, but its mesh extraction takes 106\,min.
MeshBDF decodes in 0.5\,min or less, but its mesh extraction takes 28.1 to 28.6\,min.
LATO.2 generates the vertices and then the edges with two flows, which take 19.3\,min, and its decoding and mesh extraction take 5.1\,min.

Our method generates $\mathbf{z}_{\mathrm{lp}}$ on the sparse structure $\mathcal{S}$ of T3lescope and uses the latent $\mathbf{z}_{\mathrm{dense}}$ of T3lescope to fill holes (\cref{sec:suppl-scene-recon}).
We therefore count the full time of T3lescope for our method. Its total time is 68.8\,min, the shortest among the methods in \cref{tab:timing_bim}.
Our shape flow takes 12.6\,min, longer than the flows of TriFlow and MeshBDF, because it runs MultiDiffusion over the whole scene.
Our decoding takes 2.3\,min, including the decoding of the dense surface, and the mesh extraction takes 2.8\,min, including the hole filling.
Our decoding and mesh extraction take 5.1\,min in total, compared with 28.6 to 28.9\,min for MeshBDF and 106.6\,min for TriFlow.
The flows of T3lescope and ours sample in multiple steps, and guidance and step distillation~\cite{meng2023guided,zhou2026mdtdist} can reduce their time.
The decoding and the mesh extraction run once regardless of the number of steps, so our fast decoding and mesh extraction would become more beneficial after such distillation.

\end{document}